\documentclass{article}

\usepackage{microtype}
\usepackage{graphicx}
\usepackage{booktabs}
\usepackage{hyperref}

\usepackage[preprint]{icml2027}   %

\usepackage{amsmath}
\usepackage{amssymb}
\usepackage{mathtools}
\usepackage{multirow}
\usepackage{xcolor}
\usepackage{float}
\usepackage{pgfplots}
\pgfplotsset{compat=1.16}

\usepackage{tikz}
\usetikzlibrary{positioning,arrows.meta,fit,calc,backgrounds,decorations.pathreplacing,shapes.geometric}
\usepackage{array}
\usepackage{colortbl}

\definecolor{tolMagenta}{HTML}{EE3377}
\definecolor{tolBlue}{HTML}{0077BB}
\definecolor{tolOrange}{HTML}{EE7733}
\definecolor{tolCyan}{HTML}{33BBEE}
\definecolor{tolGrey}{HTML}{BBBBBB}

\colorlet{bpOurs}{tolMagenta}       %
\definecolor{bpPrior}{HTML}{55AA33}   %
\definecolor{bpNoise}{HTML}{EE7733}   %
\colorlet{bpData}{tolCyan}          %
\colorlet{bpAccent}{tolBlue}        %
\definecolor{bpPlain}{HTML}{3B3B5C}   %
\definecolor{bpGray}{HTML}{666666}  %
\definecolor{bpInk}{HTML}{333333}   %
\definecolor{bpLight}{HTML}{F2F2F2} %
\colorlet{bpOursFill}{bpOurs!16}
\colorlet{bpPriorFill}{bpPrior!16}
\colorlet{bpPlainFill}{bpPlain!18}

\definecolor{gradPlainA}{HTML}{D4D4EE}\definecolor{gradPlainB}{HTML}{3B3B5C}  %
\definecolor{gradNoiseA}{HTML}{DDAA33}\definecolor{gradNoiseB}{HTML}{CC3311}  %
\definecolor{gradRofbA}{HTML}{DDEE99}\definecolor{gradRofbB}{HTML}{55AA33}   %
\definecolor{gradPushA}{HTML}{33BBEE}\definecolor{gradPushB}{HTML}{EE3377}   %
\colorlet{bpDataFill}{bpLight}
\colorlet{bpOursTint}{bpOurs!8}     %

\hypersetup{linkcolor=bpAccent, citecolor=bpAccent, urlcolor=bpAccent, filecolor=bpAccent}

\newcommand{\swatch}[1]{\textcolor{#1}{\rule[0.05ex]{0.9ex}{0.9ex}}}

\newcolumntype{P}{>{\columncolor{bpOursTint}}c}
\newcommand{\pushrow}{\rowcolor{bpOursTint}}

\tikzset{
  bp/base/.style   ={draw=bpInk!75, line width=0.5pt, rounded corners=2pt, align=center,
                     font=\scriptsize, minimum height=0.6cm, inner sep=3pt},
  bp/module/.style ={bp/base, fill=white},
  bp/frozen/.style ={bp/base, fill=bpPlainFill, draw=bpPlain, text=black!85},
  bp/ours/.style   ={bp/base, fill=bpOursFill, draw=bpOurs, line width=0.7pt},
  bp/prior/.style  ={bp/base, fill=bpPriorFill, draw=bpPrior},
  bp/data/.style   ={bp/base, fill=bpDataFill, draw=bpData},
  bp/flow/.style   ={-{Latex[length=1.6mm]}, line width=0.6pt, bpInk!80},
  bp/note/.style   ={font=\tiny, text=bpGray, align=center},
  bp/panel/.style  ={font=\footnotesize\bfseries, anchor=west},
  bp/frame/.style  ={draw=bpInk!75, fill=white, line width=0.4pt},
}

\pgfplotsset{
  bp plain bar/.style ={fill=bpPlain!55, draw=bpPlain},
  bp noise bar/.style ={fill=bpNoise, draw=bpNoise},
  bp prior bar/.style ={fill=bpPrior!85, draw=bpPrior},
  bp ours bar/.style  ={fill=bpOurs, draw=bpOurs},
  bp plain line/.style={bpPlain, thick},
  bp noise line/.style={bpNoise, thick, dashed},
  bp prior line/.style={bpPrior, thick},
  bp ours line/.style ={bpOurs, very thick},
}

\icmltitlerunning{Unleashing the Intuition Potential of Looped Reasoning Models}

\begin{document}

\twocolumn[
\icmltitle{Unleashing the Intuition Potential of Looped Reasoning Models with Memory-Based Steering}

\begin{icmlauthorlist}
\icmlauthor{Yourong Zang}{uw}
\icmlauthor{Jean-Luc Thiffeault}{uw}
\end{icmlauthorlist}

\icmlaffiliation{uw}{Department of Mathematics, University of Wisconsin--Madison, Madison, WI, USA}

\icmlcorrespondingauthor{Yourong Zang}{yzang27@wisc.edu}

\icmlkeywords{Machine Learning}

\vskip 0.3in
]

\printAffiliationsAndNotice{}

\newcommand{\R}{\mathbb R}

\begin{abstract}
Looped reasoning models refine a full answer by applying one compact network repeatedly to a latent state, yet a failing attempt often stops refining. Its answer keeps showing the same wrong tokens while its latent state either wanders with local stretching or contracts onto a wrong state. Guided by the escape theory of open dynamical systems, we introduce the \emph{push}, a training-free, label-free, memory-based steering method that moves each attempt away from its recent answers, thus repairing many failed attempts. In a latent space of more than $10^4$ dimensions, steering away from past answers leaves almost every direction open, so why does the push not scramble the answer? The model knows where it is wrong before it knows how to be right. Even at checkpoints that solve almost no puzzles, its logit margin is larger on right tokens than on wrong ones, a separation we call the \emph{intuition potential} that lets the push flip wrong tokens first. Across 45 checkpoints of three looped architectures on Sudoku-Extreme and Maze-Unique, a single pushed attempt beats the same push in a random direction on 42 of them and RoFB on 33 of the 36 where RoFB applies. It ties with both on the other three and gains up to 41 points early in training. It also improves vanilla looped transformers on English logic-grid puzzles.
\end{abstract}
\section{Introduction}
\label{sec:intro}

\begin{figure*}[t]
\centering
\includegraphics[width=\textwidth]{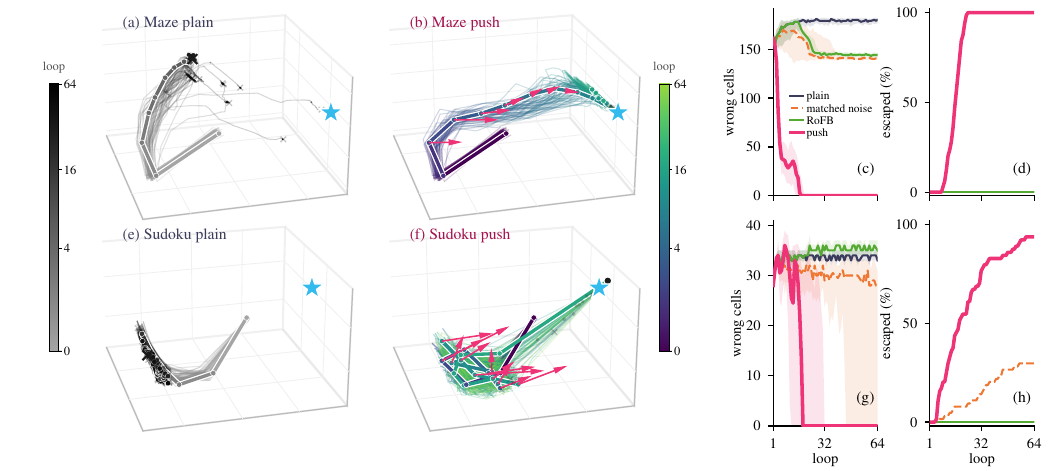}
\caption{\textbf{The push escapes as designed.} Latent trajectories of 64 EqR attempts from the same initial states on a test maze (top) and a Sudoku-Extreme puzzle (bottom), projected onto the first three principal components and colored by loop. (a, e) Without the push, no attempt reaches the right board. (b, f) With the push, 62 and 59 attempts reach the right board (star). Bold: trajectory of one typical attempt. Magenta arrows~\swatch{bpOurs}: projections of several of the bold attempt's first pushes. (c, g) Wrong positions, median and quartiles. (d, h) Share of attempts that escaped. Examples were selected as demonstrations from test cases where the push succeeds.}

\label{fig:example}
\end{figure*}

Looped reasoning models apply a single compact network recurrently to a latent state instead of stacking additional layers \citep{wang2025hrm,jolicoeur2025trm,huang2026eqr,movahedi2026fprm,chen2026ebr}. Every reasoning attempt is therefore a trajectory of a learned dynamical system. When a nontrivial attempt fails, the model often still has the capacity to solve the problem, and the trajectory is simply trapped. Its latent state either wanders inside a bounded region with local stretching, so that nearby states move apart, or contracts onto a false fixed point \citep{ren2026guessing}. In either case, the decoded answer keeps showing the same wrong tokens loop after loop. Rather than seeking a repair for the trapped attempts, the strongest inference-time methods turn to breadth, running many randomly initialized or perturbed attempts and selecting among them \citep{huang2026eqr,corbett2026bigr,anon2026lts}, at a cost that grows linearly with the number of attempts.

We take a dynamical view and instead help the trapped trajectory escape in a single attempt, a much cheaper alternative. In the escape theory of open dynamical systems, the set of solved states forms a small exit, and a failing attempt is a trajectory that has not yet found it \citep{kantz1985repellers,demers2006escape,altmann2013leaking}. Search and statistical physics address slow escape with memory. Tabu search, metadynamics, and self-repellent random walks record where the search has struggled and move away from those regions \citep{glover1989tabu,laio2002escaping,doshi2023self}. Restarts and injected noise keep no such record \citep{luby1993optimal,gomes2000heavy}. Read-out feedback (RoFB) \citep{kamiya2026rofb}, the closest prior method, also steers a single attempt through its read-out, but it couples positions through the distances between their current read-out probabilities and keeps no record of earlier reads. We equip looped models with this missing memory mechanism through a minimal inference-time intervention, \textbf{the push}. The push records the tokens each answer position has recently shown and moves that position's latent state away from the read-out directions of those tokens, leaving the weights, update dynamics, and halting rule unchanged (Figure~\ref{fig:teaser}h). Pushed attempts escape as the theory predicts. For instance, on a test maze where an early EqR checkpoint fails from all 64 random initializations, the pushed trajectories leave the region that traps them, and 62 of the 64 reach the exact solution (Figure~\ref{fig:example}).

Escape theory explains why a trajectory leaves its trap. But why does the push not scramble the answer? It provides no positive guidance. It tells a position only what not to repeat, never what to show instead. A puzzle has one solution and vastly more wrong answers, so a trajectory pushed out of one trap could just as easily fall into another. Yet most failing attempts reach the solution once pushed (Appendix~\ref{app:escape}). We show that the key lies in the anatomy of a trapped answer: it is rarely wrong everywhere. Some positions already show the right token while a core of positions keeps repeating the same wrong tokens, and the read-out of the model tells the two apart. The margin between the top two logits at a position tends to be smaller on wrong tokens than on right ones, even at checkpoints that solve almost no puzzles (Figure~\ref{fig:teaser}a, Section~\ref{sec:potential}). We call this separation the \textbf{intuition potential (IP)} of the model. The model knows where it is wrong before it knows how to be right. Because wrong positions hold their tokens by smaller margins, a push of suitable strength flips them before right ones. The push's memory moves the attempt out of its trap, while the model's intuition potential decides which tokens give way to new ones.

We evaluate the push on equilibrium (EqR), energy-based (EBR), and fixed-point (FPRM) reasoners, three looped architectures that differ substantially in how they update, halt, and train. We select all hyperparameters on validation puzzles. On Sudoku-Extreme and direction-labeled Maze-Unique, a single pushed attempt outperforms RoFB on 33 of the 36 checkpoints where RoFB applies and matched-norm noise (the same push in a random direction) on 42 of 45. On the remaining three, it ties with both. It also improves a vanilla looped transformer on English logic-grid puzzles at every checkpoint (Figure~\ref{fig:main}). Gains are largest early in training, where the margin AUROC runs furthest ahead of solve rate. At the first checkpoints we train for EqR, EBR, and FPRM, the push adds 17 to 21 points, whereas RoFB adds 8.2 points on EqR Sudoku and at most 3.0 points elsewhere. Early checkpoints can therefore solve far more than their plain accuracy suggests. As models improve, absolute gains shrink, while those of RoFB nearly vanish (Figure~\ref{fig:main}). Our contributions are:
\begin{itemize}
\item \textbf{Memory-based escape.} We introduce the push, an inference-time intervention that frees a trapped attempt by moving each answer position away from the tokens it has recently shown. It leaves the model unchanged and uses no labels at inference time.
\item \textbf{Intuition potential.} We identify the intuition potential, the separation of right from wrong tokens by logit margin that looped models often acquire before they solve any puzzle, and show that it lets the push flip wrong tokens before right ones.
\item \textbf{Single-attempt gains.} Across three looped architectures, the push outperforms RoFB and the same step in a random direction on all but three checkpoints, where it ties with both. Its gains are largest early in training, and it raises the escape rate in every test.
\item \textbf{A dynamical account of failure and repair.} We characterize failing attempts as trapped trajectories, either stretching or contracting, and use escape rates and ablations to show how the push's memory and the model's intuition potential free them.
\end{itemize}

\section{Related work}

\paragraph{Looped reasoners.} Iteratively applying a single model to refine a solution is a longstanding paradigm \citep{dehghani2019universal,graves2016adaptive,bai2019deep}. Recent compact looped models such as the hierarchical reasoning model (HRM), the tiny recursive model (TRM), EqR, FPRM, and EBR solve hard puzzles \citep{wang2025hrm,jolicoeur2025trm,huang2026eqr,sghaier2026ptrm,movahedi2026fprm,chen2026ebr,suleymanzade2026looped,helbling2026flow}, while looped language models apply the same principle at scale \citep{geiping2025huginn,zhu2025ouro,prairie2026parcae}. Training-time improvements \citep{huang2026eqr,sghaier2026ptrm,gram2026,suleymanzade2026looped,helbling2026flow} are complementary to our method, which leaves training untouched. At inference time, the strongest results rely on generating many attempts and selecting among them \citep{huang2026eqr,ren2026guessing,kubo2026cvoting,li2026infiloop,corbett2026bigr,anon2026lts,anon2026unsettled,efstathiou2026attractor}. Several of these methods perturb attempts in random directions and differ mainly in when they apply perturbations \citep{anon2026lts,corbett2026bigr,anon2026unsettled,efstathiou2026attractor}. By contrast, RoFB \citep{kamiya2026rofb} steers a single attempt and is the closest prior method to ours. It introduces an entropy-gated force between tokens of the current read that repels a trajectory from unsolved states and helps maintain a solution once found. That repulsive force acts on pairs of tokens within a single read and keeps no history. Our push instead acts on each position independently and remembers what that position has shown over recent loops. From the same state, the two steps are nearly orthogonal or partly opposed, and the two methods rescue largely different failures (Appendix~\ref{app:rofb-angle}).

\paragraph{Dynamics.} Random recurrent networks become chaotic above a gain threshold \citep{sompolinsky1988chaos}, and their computational power has been linked to the transition between ordered and chaotic dynamics \citep{bertschinger2004real,legenstein2007edge,poole2016exponential}. More recently, trained looped and recurrent reasoners have been analyzed via Lyapunov exponents, Jacobian spectra, and recurrence statistics \citep{inoue2022transient,li2025cognitive,tomihari2025recurrent,jaca2026chaos,clark2026lyapunov}, and \citet{lai2026fractal} report fractal basins in the settling times of EqR, FPRM, Parcae, and TRM. \citet{ren2026guessing} classify HRM trajectories into four modes, including convergence to a wrong fixed point and a chaotic transient that terminates upon entering the set of solved states. The escape theory of open dynamical systems characterizes how quickly trajectories leave through such an exit \citep{kantz1985repellers,demers2006escape,lai2011transient,altmann2013leaking}. LTS \citep{anon2026lts} uses the dynamics of a looped reasoner to perturb an attempt at the loop where it stretches most, then selects among many perturbed attempts. Our push instead operates within a single attempt and, like tabu search, moves it away from its recent tokens.

\paragraph{Confidence gap.} Failure prediction and selective classification examine how well a model's confidence separates correct predictions from wrong ones \citep{hendrycks2017baseline,corbiere2019tcp,moon2020crl,zhu2022rethinking,zhu2024revisiting,liang2024selective}. The gap between the two largest logits serves as one such score \citep{liang2024selective}, and the difference between its means over correct and wrong answers has been reported as a class-conditional separation \citep{kieback2026tasr}. In diffusion language models, confidence ranks correct answers above wrong ones despite poor calibration \citep{li2026paradox}, and predictions often settle on the answer long before the final refinement step. Prophet \citep{li2025prophet} averages the top-two logit gap over the answer positions and, once the mean exceeds a threshold, stops refining and decodes all remaining positions at once. These methods score an entire prediction, either to rank it against competing predictions or to decide when to stop. Our intuition potential instead ranks positions within a single decoded answer at every loop. Prophet treats a large mean gap as a signal to stop refining, whereas the push treats a small gap at a position as a signal to move that position away from the tokens it has shown. A second group masks positions of an answer and predicts them again. Mask-Predict \citep{ghazvininejad2019maskpredict} and MaskGIT \citep{chang2022maskgit} rank the positions of a predicted answer by confidence, keeping the most confident tokens at each step and masking the rest to re-predict them, and ReMDM \citep{wang2025remdm} lets masked diffusion models remask previously generated tokens. A remasked position is predicted again from scratch, whereas the push retains each position's latent state and shifts it away from the tokens it has shown. A third group uses token-level confidence in latent reasoning. ThinkRouter and SeLaR decide when to feed a mixture of token embeddings instead of a sampled token \citep{xu2026thinkrouter,fu2026selar}, and SeLaR shifts this mixture away from the most likely token. Like the push, SeLaR gates by uncertainty and moves away from a predicted token. However, SeLaR modifies a single input embedding of an autoregressive model, which later tokens build on but never revise, and it moves away only from the current most likely token. By contrast, the push moves the latent of an answer position that the model re-decodes at every loop, away from all tokens that position has shown over its recent reads.

\section{Looped reasoners and how they fail}
\label{sec:prelim}

\paragraph{Looped reasoners.} Given a problem with input $x$ and solution $y$, a looped reasoner repeatedly applies the same network to a latent state $s$, with the input injected at every step. We write one loop as $s_{t+1} = \Phi_\theta(s_t; x)$ and read the answer $\hat y_t$ from $s_t$ through a fixed linear head. The answer assigns each \emph{position} $c$ (a cell or slot) a token from a vocabulary $\mathcal A$, decoded from its own slice $h_t(c) \in \R^d$ of the latent state. Positions not fixed by $x$ are \emph{free}, and a position is \emph{right} if its token matches $y$. Many looped reasoners partition the state into multiple latents that are updated in turn, such as $s = (z_H, z_L)$ in HRM, TRM, and EqR, whereas FPRM and EBR keep a single latent state. Some models inject noise into the update, so $\Phi_\theta$ may be stochastic. We call a single execution of a model on an input, starting from one initial state $s_0$, an \emph{attempt}, and the resulting sequence $s_0, s_1, s_2, \dots$ its \emph{trajectory}. An attempt is \emph{solved} at loop $t$ if $\hat y_t = y$.

\paragraph{Escape rate.} A dynamical system is \emph{open} when trajectories exit upon entering a designated exit set \citep{demers2006escape,altmann2013leaking}. For a looped reasoner, the exit set is the set of solved states, so an attempt exits once it is solved. Let $S(t)$ denote the share of attempts that remain unsolved after $t$ loops. In many open systems, $S(t)$ decays exponentially after an initial transient, $S(t) \propto e^{-\kappa t}$, where $\kappa$ is the \emph{escape rate} \citep{keller2009rare,demers2006escape,klunker2022open}. To compare methods on the same attempts over loops $t_1$ to $t_2$, we restrict to attempts that the model without the push, which we call \emph{plain}, has not solved by $t_1$ and report the share that each method solves by $t_2$, counting the first read that matches the solution.

\paragraph{Failing attempts.} A failing attempt stays outside the set of solved states (the exit) for a long time, and it does so in one of two dynamical regimes (Appendix~\ref{app:exponents}). Unsolved attempts of EqR and EBR, and of FPRM on Sudoku, have a positive leading finite-time Lyapunov exponent, the mean log growth rate of a small perturbation per network call or solver step, from $+0.010$ to $+0.049$ at the first stage (except EqR on mazes, whose interval includes zero). This shows local stretching, which transient growth near a stable state can also produce, so we do not claim chaos. Once solved, attempts contract. By contrast, unsolved attempts of FPRM on mazes contract as well, settling onto wrong states. \citet{ren2026guessing} observe the same two failure modes in HRM. In both regimes, the answer barely changes. On EqR at step 15,000, for example, 77\% of the wrong positions on an unsolved board still show the same wrong token 12 reads later. The push (Section~\ref{sec:method}) equips the attempt with a memory of these tokens and moves it away from them. Moving away from shown tokens can also change right positions, and Section~\ref{sec:potential} shows that the model's margins already tell right positions from wrong ones.

\section{Intuition potential}
\label{sec:potential}

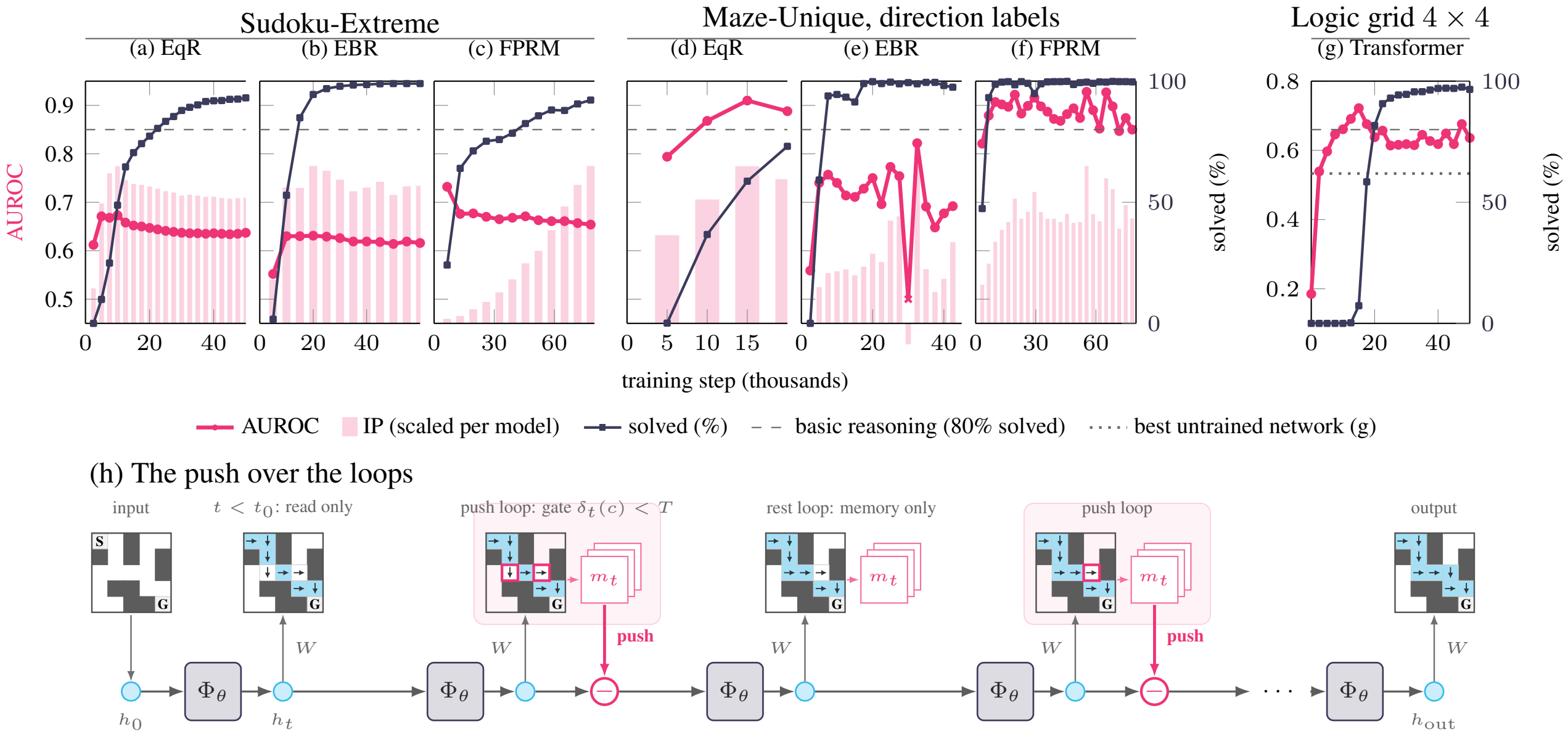
\begin{figure*}[t]
\centering
\begin{tikzpicture}
\pgfplotsset{bp teaser/.style={scale only axis, height=2.6cm, tick label style={font=\scriptsize}, label style={font=\scriptsize},
  title style={font=\scriptsize, yshift=-3pt}, every axis plot/.append style={line join=round}}}
\pgfplotsset{bp ip/.style={bp teaser, width=1.72cm, ymin=0.45, ymax=0.95, ytick={0.5,0.6,0.7,0.8,0.9}, yticklabels={}, axis y line*=left, clip=false},
  bp ipacc/.style={bp teaser, width=1.72cm, ymin=0, ymax=100, ytick={0,50,100}, axis x line=none},
  bp ipbar/.style={bp teaser, width=1.72cm, ybar, ymin=0, axis y line=none, axis x line=none},
  bp ipbars/.style={draw=none, fill=bpOurs!22, bar shift=0pt},
  bp basic/.style={bpGray, dashed, thin, samples=2, forget plot},
  bp auroc/.style={bpOurs, very thick, mark=*, mark size=0.9pt},
  bp aurocneg/.style={bpOurs, only marks, mark=x, mark size=1.4pt, mark options={thick}, forget plot},
  bp solved/.style={bpPlain, thick, mark=square*, mark size=0.7pt}}
\begin{axis}[bp ipbar, at={(0,0)}, xmin=0, xmax=50, ymax=17.1, bar width=1.5]
  \addplot[bp ipbars] coordinates {(2.5,2.47) (5,8.47) (7.5,10.6) (10,11.1) (12.5,10.1) (15,9.84) (17.5,9.78) (20,9.67) (22.5,9.51) (25,9.33) (27.5,9.24) (30,9.02) (32.5,9.08) (35,9.02) (37.5,8.93) (40,8.94) (42.5,8.85) (45,8.8) (47.5,8.84) (50,8.88)};
\end{axis}
\begin{axis}[bp ip, name=pa, at={(0,0)}, xmin=0, xmax=50, xtick={0,20,40}, yticklabels={0.5,0.6,0.7,0.8,0.9},
  ylabel={AUROC}, ylabel style={text=bpOurs}, title={(a) EqR}]
  \addplot[bp auroc] coordinates {(2.5,0.612) (5,0.671) (7.5,0.668) (10,0.673) (12.5,0.658) (15,0.652) (17.5,0.650) (20,0.647) (22.5,0.644) (25,0.641) (27.5,0.639) (30,0.637) (32.5,0.636) (35,0.636) (37.5,0.635) (40,0.636) (42.5,0.635) (45,0.634) (47.5,0.635) (50,0.637)};
\end{axis}
\begin{axis}[bp ipacc, at={(0,0)}, xmin=0, xmax=50, axis y line=none]
  \addplot[bp basic, domain=0:50] {80};
  \addplot[bp solved] coordinates {(2.5,0.0) (5,9.9) (7.5,24.9) (10,48.8) (12.5,64.6) (15,70.5) (17.5,74.2) (20,77.3) (22.5,80.5) (25,83.4) (27.5,85.4) (30,87.9) (32.5,89.2) (35,90.2) (37.5,91.6) (40,91.9) (42.5,92.0) (45,92.5) (47.5,92.6) (50,93.1)};
\end{axis}
\begin{axis}[bp ipbar, at={(1.87cm,0)}, xmin=0, xmax=60, ymax=7.92, bar width=3]
  \addplot[bp ipbars] coordinates {(5,1.43) (10,4.44) (15,4.43) (20,5.15) (25,4.99) (30,4.7) (35,4.32) (40,4.44) (45,4.63) (50,4.2) (55,4.48) (60,4.5)};
\end{axis}
\begin{axis}[bp ip, name=pb, at={(1.87cm,0)}, xmin=0, xmax=60, xtick={0,20,40}, title={(b) EBR}]
  \addplot[bp auroc] coordinates {(5,0.552) (10,0.630) (15,0.630) (20,0.631) (25,0.629) (30,0.626) (35,0.619) (40,0.619) (45,0.618) (50,0.614) (55,0.619) (60,0.616)};
\end{axis}
\begin{axis}[bp ipacc, at={(1.87cm,0)}, xmin=0, xmax=60, axis y line=none]
  \addplot[bp basic, domain=0:60] {80};
  \addplot[bp solved] coordinates {(5,1.7) (10,52.9) (15,84.9) (20,94.5) (25,96.9) (30,97.9) (35,98.4) (40,98.6) (45,98.9) (50,99.0) (55,99.0) (60,99.0)};
\end{axis}
\begin{axis}[bp ipbar, at={(3.74cm,0)}, xmin=0, xmax=80, ymax=10400, bar width=3.9]
  \addplot[bp ipbars] coordinates {(6.51,195) (13.02,316) (19.53,607) (26.04,920) (32.55,1330) (39.06,1890) (45.57,2580) (52.08,3110) (58.59,4000) (65.1,5020) (71.61,5950) (78.12,6760)};
\end{axis}
\begin{axis}[bp ip, name=pc, at={(3.74cm,0)}, xmin=0, xmax=80, xtick={0,30,60}, title={(c) FPRM}]
  \addplot[bp auroc] coordinates {(6.51,0.732) (13.02,0.676) (19.53,0.677) (26.04,0.670) (32.55,0.665) (39.06,0.668) (45.57,0.671) (52.08,0.663) (58.59,0.661) (65.10,0.661) (71.61,0.657) (78.12,0.654)};
\end{axis}
\begin{axis}[bp ipacc, at={(3.74cm,0)}, xmin=0, xmax=80, axis y line=none]
  \addplot[bp basic, domain=0:80] {80};
  \addplot[bp solved] coordinates {(6.51,24.1) (13.02,64.0) (19.53,71.2) (26.04,75.2) (32.55,75.9) (39.06,78.5) (45.57,82.5) (52.08,85.7) (58.59,88.1) (65.10,87.9) (71.61,90.6) (78.12,92.2)};
\end{axis}
\begin{axis}[bp ipbar, at={(5.81cm,0)}, xmin=0, xmax=20, ymax=26.2, bar width=3]
  \addplot[bp ipbars] coordinates {(5,9.54) (10,13.4) (15,17) (20,15.6)};
\end{axis}
\begin{axis}[bp ip, name=pd, at={(5.81cm,0)}, xmin=0, xmax=20, xtick={0,5,10,15}, title={(d) EqR}]
  \addplot[bp auroc] coordinates {(5,0.794) (10,0.868) (15,0.910) (20,0.888)};
\end{axis}
\begin{axis}[bp ipacc, at={(5.81cm,0)}, xmin=0, xmax=20, axis y line=none]
  \addplot[bp basic, domain=0:20] {80};
  \addplot[bp solved] coordinates {(5,0.1) (10,36.7) (15,58.7) (20,73.1)};
\end{axis}
\begin{axis}[bp ipbar, at={(7.68cm,0)}, xmin=0, xmax=45, ymax=40.3, bar width=1.5, clip=false]
  \addplot[bp ipbars] coordinates {(2.5,0.729) (5,6.03) (7.5,8.38) (10,8.66) (12.5,8.96) (15,8.01) (17.5,9.46) (20,11.6) (22.5,10.2) (25,17.1) (27.5,17.8) (30,-3.48) (32.5,26.2) (35,9.03) (37.5,5.24) (40,7.41) (42.5,13.5)};
\end{axis}
\begin{axis}[bp ip, name=pe, at={(7.68cm,0)}, xmin=0, xmax=45, xtick={0,20,40}, title={(e) EBR}]
  \addplot[bp auroc, mark indices={1,...,11,13,14,15,16,17}] coordinates {(2.5,0.559) (5,0.740) (7.5,0.757) (10,0.740) (12.5,0.714) (15,0.711) (17.5,0.728) (20,0.750) (22.5,0.696) (25,0.773) (27.5,0.754) (30,0.500) (32.5,0.822) (35,0.691) (37.5,0.648) (40,0.677) (42.5,0.692)};
  \addplot[bp aurocneg] coordinates {(30,0.500)};
\end{axis}
\begin{axis}[bp ipacc, at={(7.68cm,0)}, xmin=0, xmax=45, axis y line=none]
  \addplot[bp basic, domain=0:45] {80};
  \addplot[bp solved] coordinates {(2.5,0.0) (5,59.2) (7.5,93.9) (10,94.5) (12.5,93.4) (15,91.4) (17.5,99.0) (20,99.8) (22.5,99.0) (25,99.6) (27.5,98.9) (30,99.4) (32.5,98.9) (35,99.5) (37.5,99.5) (40,98.2) (42.5,97.5)};
\end{axis}
\begin{axis}[bp ipbar, at={(9.55cm,0)}, xmin=0, xmax=80, ymax=58.8, bar width=1.95]
  \addplot[bp ipbars] coordinates {(3.255,9.4) (6.51,14.5) (9.765,19.8) (13.02,22.7) (16.275,24.6) (19.53,30.3) (22.785,25.4) (26.04,27.1) (29.295,31.9) (32.55,27) (35.805,25.4) (39.06,25.4) (42.315,24.6) (45.57,26.6) (48.825,24.4) (52.08,24.6) (55.335,38.2) (58.59,26.5) (61.845,24.8) (65.1,35.2) (68.355,32.6) (71.61,23) (74.865,28.7) (78.12,25.5)};
\end{axis}
\begin{axis}[bp ip, name=pf, at={(9.55cm,0)}, xmin=0, xmax=80, xtick={0,30,60}, title={(f) FPRM}]
  \addplot[bp auroc] coordinates {(3.255,0.821) (6.51,0.879) (9.765,0.907) (13.02,0.902) (16.275,0.897) (19.53,0.922) (22.785,0.883) (26.04,0.899) (29.295,0.916) (32.55,0.898) (35.805,0.887) (39.06,0.872) (42.315,0.868) (45.57,0.882) (48.825,0.894) (52.08,0.874) (55.335,0.928) (58.59,0.890) (61.845,0.852) (65.1,0.927) (68.355,0.898) (71.61,0.847) (74.865,0.874) (78.12,0.850)};
\end{axis}
\begin{axis}[bp ipacc, at={(9.55cm,0)}, xmin=0, xmax=80, axis y line*=right, y tick label style={text=bpPlain!70!black},
  ylabel={\scriptsize solved (\%)}, ylabel style={text=bpPlain!70!black}, ylabel near ticks, yticklabel pos=right]   %
  \addplot[bp basic, domain=0:80] {80};
  \addplot[bp solved] coordinates {(3.255,47.4) (6.51,93.2) (9.765,98.7) (13.02,99.6) (16.275,99.8) (19.53,98.5) (22.785,99.8) (26.04,99.1) (29.295,94.9) (32.55,98.9) (35.805,99.7) (39.06,99.8) (42.315,99.8) (45.57,99.9) (48.825,98.6) (52.08,99.4) (55.335,99.6) (58.59,99.1) (61.845,99.7) (65.1,99.6) (68.355,99.9) (71.61,99.8) (74.865,99.8) (78.12,99.7)};
\end{axis}
\begin{axis}[bp teaser, name=pg, at={(13.15cm,0)}, width=1.7cm, xmin=0, xmax=50, xtick={0,20,40}, ymin=0.1, ymax=0.8, ytick={0.2,0.4,0.6,0.8},
  axis y line*=left, title={(g) Transformer}, clip=false]
  \addplot[bpGray, dotted, thick, domain=0:50, samples=2, forget plot] {0.533};
  \addplot[bp auroc] coordinates {(0,0.185) (2.5,0.539) (5,0.597) (7.5,0.646) (10,0.661) (12.5,0.691) (15,0.722) (17.5,0.676) (20,0.638) (22.5,0.657) (25,0.614) (27.5,0.616) (30,0.618) (32.5,0.615) (35,0.645) (37.5,0.627) (40,0.618) (42.5,0.649) (45,0.618) (47.5,0.676) (50,0.636)};
\end{axis}
\begin{axis}[bp teaser, at={(13.15cm,0)}, width=1.7cm, xmin=0, xmax=50, ymin=0, ymax=100, ytick={0,50,100},
  axis y line*=right, axis x line=none, y tick label style={text=bpPlain!70!black},
  ylabel={\scriptsize solved (\%)}, ylabel style={text=bpPlain!70!black}, ylabel near ticks, yticklabel pos=right]   %
  \addplot[bp basic, domain=0:50] {80};
  \addplot[bp solved] coordinates {(0,0) (2.5,0) (5,0) (7.5,0) (10,0) (12.5,0.25) (15,7.3) (17.5,58.45) (20,81.7) (22.5,90.7) (25,93.0) (27.5,94.3) (30,94.55) (32.5,95.6) (35,95.65) (37.5,96.35) (40,97.0) (42.5,97.1) (45,97.0) (47.5,97.55) (50,96.6)};
\end{axis}
\foreach \l/\r/\t in {pa/pc/{Sudoku-Extreme}, pd/pf/{Maze-Unique, direction labels}, pg/pg/{Logic grid $4 \times 4$}} {
  \draw[bpGray, thin] ([yshift=13pt]\l.north west) -- ([yshift=13pt]\r.north east);
  \node[font=\footnotesize, anchor=south, inner sep=1.5pt] at ($([yshift=13pt]\l.north west)!0.5!([yshift=13pt]\r.north east)$) {\t};
}
\node[font=\scriptsize, anchor=north] at ($(pa.outer south west)!0.5!(pg.outer south east)$) {training step (thousands)};
\end{tikzpicture}
\par\vspace{1pt}
{\scriptsize
\tikz[baseline=-0.55ex]{\draw[bpOurs, very thick] (0,0) -- (0.4,0); \fill[bpOurs] (0.2,0) circle (0.9pt);}~AUROC\quad
\tikz[baseline=-0.55ex]{\fill[bpOurs!22] (0,-0.09) rectangle (0.16,0.11);}~IP (scaled per model)\quad
\tikz[baseline=-0.55ex]{\draw[bpPlain, thick] (0,0) -- (0.4,0); \fill[bpPlain] (0.17,-0.035) rectangle (0.23,0.035);}~solved (\%)\quad
\tikz[baseline=-0.55ex]{\draw[bpGray, dashed, thin] (0,0) -- (0.4,0);}~basic reasoning (80\% solved)\quad
\tikz[baseline=-0.55ex]{\draw[bpGray, dotted, thick] (0,0) -- (0.4,0);}~best untrained network (g)\par}
\vspace{3pt}
\def\bpMaze#1#2#3{%
  \edef\bplist{#3}\foreach \r/\c/\d/\s in \bplist {\node[mcell, \s] at ({#1+(\c-0.5)*0.17},{#2+(5.5-\r)*0.17}) {};
    \bpSym{\d}{#1+(\c-0.5)*0.17}{#2+(5.5-\r)*0.17}}
  \draw[bpInk!85, line width=0.45pt] (#1,#2) rectangle ++(0.85,0.85);}
\def\bpWalls{1/3/{}/wall,2/1/{}/wall,2/3/{}/wall,2/5/{}/wall,3/5/{}/wall,4/2/{}/wall,4/3/{}/wall,5/3/{}/wall,5/4/{}/wall,1/1/S/sg,5/5/G/sg}
\def\bpSym#1#2#3{%
  \ifnum\pdfstrcmp{#1}{R}=0 \draw[tok] ({#2-0.06},{#3}) -- ({#2+0.06},{#3});\fi
  \ifnum\pdfstrcmp{#1}{D}=0 \draw[tok] ({#2},{#3+0.06}) -- ({#2},{#3-0.06});\fi
  \ifnum\pdfstrcmp{#1}{L}=0 \draw[tok] ({#2+0.06},{#3}) -- ({#2-0.06},{#3});\fi
  \ifnum\pdfstrcmp{#1}{U}=0 \draw[tok] ({#2},{#3-0.06}) -- ({#2},{#3+0.06});\fi
  \ifnum\pdfstrcmp{#1}{S}=0 \node[font=\fontsize{4.3}{5}\selectfont\bfseries] at ({#2},{#3}) {S};\fi
  \ifnum\pdfstrcmp{#1}{G}=0 \node[font=\fontsize{4.3}{5}\selectfont\bfseries] at ({#2},{#3}) {G};\fi}
\def\bpMem#1#2{%
  \foreach \k in {2,1,0} {\draw[bpOurs!70, fill=white, line width=0.4pt] ({#1+0.07*\k},{#2+0.07*\k}) rectangle ++(0.5,0.5);}
  \node[font=\fontsize{5}{6}\selectfont, text=bpOurs] at ({#1+0.25},{#2+0.25}) {$m_t$};}
\begin{tikzpicture}[x=1cm, y=1cm,
  mcell/.style={minimum size=0.17cm, inner sep=0pt, draw=bpInk!25, line width=0.15pt},
  tok/.style={-{Latex[length=0.6mm, width=0.6mm]}, bpInk, line width=0.35pt},
  wall/.style={fill=bpInk!80, draw=bpInk!80}, sg/.style={fill=bpLight, font=\fontsize{4.3}{5}\selectfont\bfseries},
  conf/.style={fill=bpData!45}, low/.style={fill=white},
  lowg/.style={fill=white, draw=bpOurs, line width=0.8pt},
  phi/.style={bp/frozen, minimum width=0.6cm, minimum height=0.62cm, inner sep=1pt, font=\scriptsize},
  lat/.style={circle, minimum size=0.2cm, inner sep=0pt, fill=bpData!25, draw=bpData, line width=0.5pt},
  junc/.style={circle, minimum size=0.26cm, inner sep=0pt, fill=white, draw=bpOurs, line width=0.8pt, font=\scriptsize\bfseries, text=bpOurs},
  lab/.style={font=\fontsize{5.5}{6.5}\selectfont, text=bpGray, align=center},
  up/.style={-{Latex[length=1.1mm]}, line width=0.45pt, bpInk!70},
  tomem/.style={-{Latex[length=1mm]}, bpOurs!70, line width=0.4pt},
  push/.style={-{Latex[length=1.4mm]}, bpOurs, line width=0.9pt},
  pushbox/.style={fill=bpOurs!6, draw=bpOurs!25, line width=0.3pt, rounded corners=3pt}]
  \draw[pushbox] (4.55,0.72) rectangle (6.55,2.02);
  \draw[pushbox] (10.45,0.72) rectangle (12.45,2.02);
  \bpMaze{0.45}{0.85}{\bpWalls}
  \node[lab, above] at (0.87,1.75) {input};
  \bpMaze{14.43}{0.85}{\bpWalls,1/1/R/conf,1/2/D/conf,2/2/D/conf,3/2/R/conf,3/3/R/conf,3/4/D/conf,4/4/R/conf,4/5/D/conf}
  \node[lab, above] at (14.85,1.75) {output};
  \node[lat, label={[lab]below:$h_0$}] (h0) at (0.87,0) {};
  \draw[up] (0.87,0.82) -- (h0);
  \foreach \i/\x in {1/1.75, 2/4.35, 3/7.35, 4/10.25} {\node[phi] (p\i) at (\x,0) {$\Phi_\theta$};}
  \node[font=\scriptsize] (dots) at (13.2,0) {$\cdots$};
  \node[phi] (pT) at (14.0,0) {$\Phi_\theta$};
  \node[lat, label={[lab]below:$h_{\mathrm{out}}$}] (hT) at (14.85,0) {};
  \draw[bp/flow] (h0) -- (p1);
  \node[lat, label={[lab]below:$h_t$}] (h1) at (2.5,0) {};
  \draw[bp/flow] (p1) -- (h1); \draw[bp/flow] (h1) -- (p2);
  \bpMaze{2.08}{0.85}{\bpWalls,1/1/R/conf,1/2/D/conf,2/2/D/conf,3/3/R/conf,4/4/R/conf,4/5/D/conf,3/2/D/low,3/4/R/low}
  \draw[up] (h1) -- node[lab, right, pos=0.5] {$W$} (2.5,0.83);
  \node[lab, above] at (2.5,1.75) {$t < t_0$: read only};
  \node[lat] (h2) at (5.1,0) {};
  \node[junc] (j2) at (5.95,0) {$-$};
  \draw[bp/flow] (p2) -- (h2); \draw[bp/flow] (h2) -- (j2); \draw[bp/flow] (j2) -- (p3);
  \bpMaze{4.68}{0.85}{\bpWalls,1/1/R/conf,1/2/D/conf,2/2/D/conf,3/3/R/conf,4/4/R/conf,4/5/D/conf,3/2/D/lowg,3/4/R/lowg}
  \draw[up] (h2) -- node[lab, left, pos=0.5] {$W$} (5.1,0.83);
  \bpMem{5.7}{0.95}
  \draw[tomem] (5.55,1.2) -- (5.68,1.2);
  \draw[push] (5.95,0.93) -- node[font=\fontsize{5.5}{6}\selectfont\bfseries, text=bpOurs, right, pos=0.45] {push} (j2);
  \node[lab, above] at (5.55,1.75) {push loop: gate $\delta_t(c) < T$};
  \node[lat] (h3) at (8.1,0) {};
  \draw[bp/flow] (p3) -- (h3); \draw[bp/flow] (h3) -- (p4);
  \bpMaze{7.68}{0.85}{\bpWalls,1/1/R/conf,1/2/D/conf,2/2/D/conf,3/2/R/conf,3/3/R/conf,4/4/R/conf,4/5/D/conf,3/4/R/low}
  \draw[up] (h3) -- node[lab, left, pos=0.5] {$W$} (8.1,0.83);
  \bpMem{8.7}{0.95}
  \draw[tomem] (8.55,1.2) -- (8.68,1.2);
  \node[lab, above] at (8.6,1.75) {rest loop: memory only};
  \node[lat] (h4) at (11.0,0) {};
  \node[junc] (j4) at (11.85,0) {$-$};
  \draw[bp/flow] (p4) -- (h4); \draw[bp/flow] (h4) -- (j4); \draw[bp/flow] (j4) -- (dots);
  \bpMaze{10.58}{0.85}{\bpWalls,1/1/R/conf,1/2/D/conf,2/2/D/conf,3/2/R/conf,3/3/R/conf,4/4/R/conf,4/5/D/conf,3/4/R/lowg}
  \draw[up] (h4) -- node[lab, left, pos=0.5] {$W$} (11.0,0.83);
  \bpMem{11.6}{0.95}
  \draw[tomem] (11.45,1.2) -- (11.58,1.2);
  \draw[push] (11.85,0.93) -- node[font=\fontsize{5.5}{6}\selectfont\bfseries, text=bpOurs, right, pos=0.45] {push} (j4);
  \node[lab, above] at (11.45,1.75) {push loop};
  \draw[bp/flow] (dots) -- (pT); \draw[bp/flow] (pT) -- (hT);
  \draw[up] (hT) -- node[lab, right, pos=0.5] {$W$} (14.85,0.83);
  \node[font=\footnotesize, anchor=west] at (0.3,2.32) {(h) The push over the loops};
\end{tikzpicture}
\space
\caption{\textbf{Potential before accuracy, and the push that exploits it.} (a--g) Over training: the margin AUROC separating right from wrong free positions (magenta~\swatch{bpOurs}), computed within each answer in (a--f) and within each slot position in (g); the IP (bars, scaled per model); and the share of validation puzzles solved (slate~\swatch{bpPlain}), averaged across training seeds in (a--f). A cross marks a checkpoint with negative IP, whose bar extends below the axis. (g) A looped transformer on English logic-grid puzzles. Dotted: the best of 32 untrained networks. (h) Schematic of the push: from loop $t_0$ onward, except during rest loops, after each read every free position with margin below $T$ (magenta outline) moves away from the read-out directions of the tokens it showed over its last $M$ reads (memory $m_t$). The model remains unchanged.}
\label{fig:teaser}
\end{figure*}
To see whether the read-out tells right positions from wrong ones, we measure how firmly the model holds the token at each position. For the answer read at loop $t$, let $\ell_t(c,a)$ be the logit of token $a$ at position $c$, and let $b_t(c)$ be the token with the largest logit, which is the token shown at position $c$. Its \emph{margin} is
\[ \delta_t(c) = \ell_t\big(c, b_t(c)\big) - \max_{a \neq b_t(c)} \ell_t(c, a). \]
We restrict our focus to free positions. An attempt produces an answer $\hat y_t$ at every loop $t$. We run one attempt per problem and collect in $\mathcal Y$ the answers shown at every read within a fixed loop window (Appendix~\ref{app:reads}), retaining only those that contain both right and wrong free positions (which excludes solved answers). Letting $C_r$ and $C_w$ denote the sets of right and wrong free positions in an answer $\hat y_t$, the \emph{intuition potential} (IP) of a model is
\[ IP = \frac{1}{|\mathcal Y|} \sum_{\hat y_t \in \mathcal Y} \bigg( \frac{1}{|C_r|} \sum_{c \in C_r} \delta_t(c) - \frac{1}{|C_w|} \sum_{c \in C_w} \delta_t(c) \bigg). \]
Its rank counterpart, the \emph{margin AUROC}, is the AUROC of the margin for distinguishing right from wrong free positions, computed within each answer in $\mathcal Y$ and averaged over $\mathcal Y$. Because both quantities compare positions within the same answer, neither reflects differences between easy and hard puzzles. While IP measures raw margin separation within a given model, logit scales vary across architectures, so we compare models by AUROC. The intuition potential is a property of the model that we measure with labels. The push never computes it and reads no labels at inference (Section~\ref{sec:threshold}).

Across architectures, the margin separates right from wrong positions before puzzles are solved. At checkpoints that solve almost no puzzles, IP is already positive and the margin AUROC is above 0.5 (Figure~\ref{fig:teaser}a--g). We measured IP and AUROC at every saved checkpoint of every training seed on 5,000 validation puzzles over the loops in which the push acts. EqR on Sudoku-Extreme already reaches an AUROC of 0.61 at step 2,500, where it solves no puzzles (Figure~\ref{fig:teaser}a). EqR trained on maze directions behaves similarly (Figure~\ref{fig:teaser}d), and FPRM on Sudoku attains its highest AUROC at its first saved checkpoint (Figure~\ref{fig:teaser}c). For EBR, the saved checkpoints are too coarse to determine which appears first. While it solves almost no puzzles, its AUROC is only 0.55 on Sudoku and 0.56 on mazes, and it rises within the same checkpoint interval as its accuracy (Figure~\ref{fig:teaser}b,e). Because the separation appears at near-zero solve rates and is measured exclusively on unsolved answers, it is not a by-product of solving puzzles. On Sudoku, AUROC plateaus after this early rise even as accuracy continues to climb. A looped transformer on $4 \times 4$ English logic-grid puzzles shows the same early emergence (Figure~\ref{fig:teaser}g). Its AUROC, computed within each answer slot because slot position alone shifts the margin, rises from 0.19 at initialization to 0.65 at step 7,500, where it solves no boards, while none of 32 untrained random networks of the same shape exceeds 0.53. Most untrained networks score below 0.5 because they show the right token on few slots (Appendix~\ref{app:lg-untrained}).

\section{Pushing away from remembered answers}
\label{sec:method}

The push changes a single attempt of a trained looped model at inference time. At each read, do two things. Record the token each free position shows. Then move every free position whose margin is small away from the read-out directions of the tokens it has recently shown (Figure~\ref{fig:teaser}h). Leave the weights, the update rule, and the halting rule unchanged.

\subsection{A memory of shown tokens}
\label{sec:memory}
The memory of position $c$ tracks the tokens that $c$ has shown over the last $M$ reads, counted from the start loop $t_0$. FPRM and the looped transformer are read once per loop, whereas EqR and EBR are read three times per loop (Appendix~\ref{app:reads}). Throughout, $M$ counts reads, not loops. Letting $\mathcal P_t$ denote the set of the $M$ previous reads at loop $t$ and $b_p(c)$ the token shown by position $c$ in read $p$, the memory is
\[ m_t(c, a) = \frac{1}{|\mathcal P_t|} \sum_{p \in \mathcal P_t} \mathbf 1[ b_p(c) = a]. \]
A position that showed a single token throughout $\mathcal P_t$ concentrates all of its memory ($m_t(c, a) = 1$) on that token, whereas a position whose output kept changing spreads its memory across several tokens.

\subsection{A push away from remembered tokens}
\label{sec:pushdir}
Let $W_a \in \R^d$ be the read-out weight vector (transposed read-out row) for answer token $a \in \mathcal A$, which the read-out head applies to the slice $h_t(c)$ of each position $c$. We center these vectors over the answer tokens $\mathcal A$ and normalize them:
\[ \tilde W_a = \frac{W_a - \bar W}{\| W_a - \bar W \|_2}, \quad \bar W = \frac{1}{|\mathcal A|} \sum_{a \in \mathcal A} W_a. \]
After each read at which the push is active, every selected position $c$ (Section~\ref{sec:threshold}) is updated by
\begin{equation} h_t(c) \leftarrow h_t(c) - \gamma \sqrt{d} \sum_{a \in \mathcal A} m_t(c, a)\, \tilde W_a , \label{eq:push} \end{equation}
where $\gamma > 0$ controls the push strength. Under a linear read-out, moving $h_t(c)$ along $-\tilde W_a$ reduces the logit of token $a$ relative to the mean logit over $\mathcal A$. Because each $\tilde W_a$ has unit norm, a position that showed a single token throughout $\mathcal P_t$ moves by $\gamma \sqrt{d}$ along $-\tilde W_a$, whereas a position with a mixed history moves by a smaller distance $\leq \gamma \sqrt{d}$. Only free positions are eligible to be pushed: the blank cells of a Sudoku, the open cells of a maze, and every answer slot of a logic-grid puzzle. On logic-grid puzzles, the push also follows a rest schedule, skipping $n_{\mathrm{off}}$ loops after every $n_{\mathrm{on}}$ active loops while the memory keeps recording.

The push lowers the logits of the tokens a position has shown, so the tokens the model holds most weakly give way first. Because the model holds wrong tokens more weakly than right ones, a push of suitable strength flips wrong tokens before right ones. This requires right positions to rank above wrong ones, which the AUROC measures, and a separation that is large on the scale at which the push acts, which the IP measures. A push of strength $\gamma$ on a position that has shown a single token reduces its margin by approximately $\gamma K$ before the model's next update, where $K$ is the \emph{sensitivity} of the margin to the push. This sensitivity depends solely on the read-out weights (Appendix~\ref{app:sensitivity}). The position flips once $\gamma K > \delta_t(c)$. On average, the strength needed to flip a wrong position therefore lies $IP/K$ below that needed to flip a right position. For EqR at step 20,000, half of the right positions retain their token up to $\gamma = 0.31$, whereas half of the wrong positions whose true token is the runner-up flip to it by $\gamma = 0.18$. An effective push thus requires both a high AUROC and a wide gap $IP/K$, which leaves room for a strength $\gamma$ that flips wrong positions before right ones. In a sweep over $\gamma$ without the margin threshold, wrong positions flip more often than right ones at every strength, up to 7.9 times as often on mazes and 1.8 times as often on Sudoku. On mazes, the searched $\gamma$ is the strength at which this ratio peaks (Appendix~\ref{app:flips}). Most of this ratio stems from the smaller margins of wrong positions. The higher a checkpoint's margin AUROC, the more the push's flips fall on wrong positions. The rank correlation between the flip ratio and the margin AUROC is 0.67 across the 60 saved checkpoints of EqR on Sudoku and 0.85 across the 9 maze checkpoints that still fail often enough to measure it (Appendix~\ref{app:flips}). At step 2,500, for example, EqR already achieves an AUROC of 0.61, but its $IP/K$ is half that at step 5,000, which leaves a much narrower range of useful strengths (Figure~\ref{fig:teaser}a, bars; Appendix~\ref{app:sensitivity}).

\subsection{A margin threshold}
\label{sec:threshold}
The push can also skip confident positions. We push only free positions $c$ whose margin at loop $t$ falls below a threshold $T$, that is, $\delta_t(c) < T$. We set $T$ to the $u$-quantile of the margins of right free positions across the unsolved answers of plain on validation puzzles. A small $u$ restricts the push to positions less confident than nearly all such right positions, whereas $u = 1$ sets $T$ to the largest margin of a right position on unsolved validation answers and so pushes almost every free position. Without the threshold, the push keeps most of its gain on EqR and EBR at a smaller $\gamma$, but on FPRM Sudoku it gains at most 1.5 points at any strength on validation puzzles, against 23 points with the threshold on the test puzzles (Section~\ref{sec:abl}). Ground-truth labels are used only to calibrate $T$ on validation puzzles. The push uses no labels.

\subsection{Hyperparameters}
\label{sec:settings}
In practice, only the strength $\gamma$ requires tuning. The push has six hyperparameters, namely $\gamma$, the start loop $t_0$, the memory length $M$, the quantile $u$, and the rest schedule $(n_{\mathrm{on}}, n_{\mathrm{off}})$. For the experiments, we tune all six per checkpoint on validation puzzles using the tree-structured Parzen estimator in Optuna with successive halving \citep{akiba2019optuna,jamieson2016nonstochastic}. Across these searches, accuracy gains vary little over wide ranges of $u$, $M$, and $t_0$, except for $u$ on FPRM mazes (Appendix~\ref{app:defaults}). The strength $\gamma$ differs across tasks, about $1$ on Sudoku and $0.15$ to $0.25$ on mazes, but varies little within a task. We recommend $u = 0.15$, $M = 24$ reads, an early start $t_0$, and a short sweep over $\gamma$. On FPRM, a lower threshold (2nd percentile of all right-position margins) avoids the one failure of this default (Appendix~\ref{app:defaults}).

\section{Experiments}
\label{sec:exp}

\subsection{Setup}
\paragraph{Tasks and models.} Sudoku-Extreme comes from \citet{wang2025hrm} and Maze-Unique from \citet{huang2026eqr}. Every model is evaluated on the same 10,000 Sudoku-Extreme test puzzles or the 1,000 Maze-Unique test mazes, and all hyperparameters are selected on separate validation puzzles (Appendix~\ref{app:data}). Maze-Unique instances are $30 \times 30$ grids whose open cells form a tree, so each maze has a unique route. We train EqR, EBR, and FPRM on direction labels, where every open cell is labeled with the direction of its next step toward the goal. We train three seeds of each model using the authors' code and recipe and evaluate three checkpoints per seed, from early to late training, which form the first, second and third stage. We also evaluate the released FPRM Sudoku checkpoint (Appendix~\ref{app:ckpts}).

\paragraph{Tuning and evaluation.} All hyperparameters for the push and the baselines are tuned on validation puzzles using 60 trials over 500 to 1,000 validation puzzles per checkpoint and method. Each checkpoint is then tested with five inference seeds, which set the random initializations and model noise. All methods evaluated on a checkpoint share these seeds, so every comparison is paired puzzle by puzzle. Confidence intervals are 95\% bootstrap intervals obtained by resampling puzzles while keeping all attempts on each puzzle together, and are conditional on the trained checkpoints. EqR is read at halting, which is the board at the first loop whose halting head is positive, with a cap of 64 loops. Reading EqR at loop 64 instead, with every method tuned for that read, gives the same ranking (Appendix~\ref{app:board}). EBR is read at loop 64 on Sudoku and loop 16 on mazes, while FPRM halts under its own rule within its step cap. All methods on a checkpoint are tested on the same type of GPU (Appendix~\ref{app:main}).

\paragraph{Baselines.} We compare the push against plain and against RoFB \citep{kamiya2026rofb}. Because RoFB is defined for normalized states, we apply it following its Eq.~22 inside the normalization step of the EqR and EBR updates, and omit it for FPRM, whose latent state is unnormalized. For a fair comparison, RoFB's four hyperparameters are tuned with the same budget and on the same validation puzzles as the push. Every comparison also includes matched-norm noise, an ablation of the push's direction. It moves the same positions at the same times by the same norm as the push, but along a direction drawn uniformly from the unit sphere (Appendix~\ref{app:noise}), so any advantage of the push over matched-norm noise comes from its direction. It has no hyperparameters of its own, and RoFB receives the same ablation. We also tune noise as a standalone method (Section~\ref{sec:abl}). On Sudoku, we additionally test all methods on EqR with its evaluation noise, Gaussian noise of standard deviation 0.5 added to $z_H$ after every high-level update and never tuned. While the EqR authors add this noise to $z_L$ as well, adding it to $z_H$ alone solves more puzzles (Appendix~\ref{app:evalnoise}).

\begin{figure*}[t]
\centering
\begin{tikzpicture}
\tikzset{bp gain/.style={font=\tiny\bfseries, text=bpOurs, anchor=south, inner sep=0.5pt}}
\pgfplotsset{bp bar/.style={scale only axis, width=1.55cm, height=2.3cm, xmin=0.5, xmax=3.5, xtick={1,2,3},
  tick label style={font=\tiny}, label style={font=\scriptsize}, title style={font=\scriptsize, yshift=-3pt},
  axis y line*=left, axis x line*=bottom, clip=false, yticklabels={}},
  bp acc/.style={bp bar, ybar stacked, bar width=7pt, ymin=20, ymax=110, ytick={20,40,60,80,100}, xticklabels={}, clip=true},
  bp fail/.style={bp bar, ybar=0.4pt, bar width=3.6pt, ymin=-15, ymax=100, ytick={0,50,100}, xticklabels={1,2,3}}}
\begin{axis}[bp acc, name=ma, at={(0,0)}, title={(a) EqR}, yticklabels={20,40,60,80,100}, ylabel={Accuracy (\%)}]
  \addplot[fill=bpPlain, draw=bpPlain] coordinates {(1,70.18) (2,76.69) (3,90.8)};
  \addplot[fill=bpOurs, draw=bpOurs] coordinates {(1,17.44) (2,12.77) (3,3.74)};
\end{axis}
\begin{axis}[bp bar, at={(0,0)}, ymin=20, ymax=110, axis lines=none]
  \draw[bpInk, thin] (axis cs:0.5,23) ++(-2.5pt,-1.2pt) -- ++(5pt,2.4pt);
  \draw[bpInk, thin] (axis cs:0.5,26.5) ++(-2.5pt,-1.2pt) -- ++(5pt,2.4pt);
  \draw[bpPrior, line width=0.8pt, preaction={draw=white, line width=1.5pt, solid}] (axis cs:0.60,78.38) -- (axis cs:1.40,78.38);
  \draw[bpNoise, line width=0.8pt, dash pattern=on 2pt off 1pt, preaction={draw=white, line width=1.5pt, solid}] (axis cs:0.60,80.78) -- (axis cs:1.40,80.78);
  \node[bp gain] at (axis cs:1,101) {+17.4};
  \draw[bpPrior, line width=0.8pt, preaction={draw=white, line width=1.5pt, solid}] (axis cs:1.60,82.67) -- (axis cs:2.40,82.67);
  \draw[bpNoise, line width=0.8pt, dash pattern=on 2pt off 1pt, preaction={draw=white, line width=1.5pt, solid}] (axis cs:1.60,83.48) -- (axis cs:2.40,83.48);
  \node[bp gain] at (axis cs:2,101) {+12.8};
  \draw[bpPrior, line width=0.8pt, preaction={draw=white, line width=1.5pt, solid}] (axis cs:2.60,91.11) -- (axis cs:3.40,91.11);
  \draw[bpNoise, line width=0.8pt, dash pattern=on 2pt off 1pt, preaction={draw=white, line width=1.5pt, solid}] (axis cs:2.60,92.74) -- (axis cs:3.40,92.74);
  \node[bp gain] at (axis cs:3,101) {+3.7};
\end{axis}
\begin{axis}[bp fail, name=ma2, at={(0,-2.75cm)}, yticklabels={0,50,100}, ylabel={\shortstack{Failures\\removed (\%)}}]
  \draw[bpPlain, thin] (axis cs:0.5,0) -- (axis cs:3.5,0);
  \addplot[fill=bpOurs, draw=bpOurs] coordinates {(1,58.5) (2,54.8) (3,40.7)};
  \addplot[fill=bpPrior, draw=bpPrior] coordinates {(1,27.5) (2,25.7) (3,3.4)};
  \addplot[fill=bpNoise, draw=bpNoise] coordinates {(1,35.5) (2,29.1) (3,21.1)};
\end{axis}
\begin{axis}[bp acc, name=mb, at={(1.7cm,0)}, title={(b) EqR$^{\ast}$}]
  \addplot[fill=bpPlain, draw=bpPlain] coordinates {(1,83.01) (2,86.95) (3,94.2)};
  \addplot[fill=bpOurs, draw=bpOurs] coordinates {(1,6.92) (2,5.55) (3,1.89)};
\end{axis}
\begin{axis}[bp bar, at={(1.7cm,0)}, ymin=20, ymax=110, axis lines=none]
  \draw[bpInk, thin] (axis cs:0.5,23) ++(-2.5pt,-1.2pt) -- ++(5pt,2.4pt);
  \draw[bpInk, thin] (axis cs:0.5,26.5) ++(-2.5pt,-1.2pt) -- ++(5pt,2.4pt);
  \draw[bpPrior, line width=0.8pt, preaction={draw=white, line width=1.5pt, solid}] (axis cs:0.60,85.21) -- (axis cs:1.40,85.21);
  \draw[bpNoise, line width=0.8pt, dash pattern=on 2pt off 1pt, preaction={draw=white, line width=1.5pt, solid}] (axis cs:0.60,83.56) -- (axis cs:1.40,83.56);
  \node[bp gain] at (axis cs:1,101) {+6.9};
  \draw[bpPrior, line width=0.8pt, preaction={draw=white, line width=1.5pt, solid}] (axis cs:1.60,88.24) -- (axis cs:2.40,88.24);
  \draw[bpNoise, line width=0.8pt, dash pattern=on 2pt off 1pt, preaction={draw=white, line width=1.5pt, solid}] (axis cs:1.60,87.12) -- (axis cs:2.40,87.12);
  \node[bp gain] at (axis cs:2,101) {+5.6};
  \draw[bpPrior, line width=0.8pt, preaction={draw=white, line width=1.5pt, solid}] (axis cs:2.60,94.38) -- (axis cs:3.40,94.38);
  \draw[bpNoise, line width=0.8pt, dash pattern=on 2pt off 1pt, preaction={draw=white, line width=1.5pt, solid}] (axis cs:2.60,93.99) -- (axis cs:3.40,93.99);
  \node[bp gain] at (axis cs:3,101) {+1.9};
\end{axis}
\begin{axis}[bp fail, name=mb2, at={(1.7cm,-2.75cm)}]
  \draw[bpPlain, thin] (axis cs:0.5,0) -- (axis cs:3.5,0);
  \addplot[fill=bpOurs, draw=bpOurs] coordinates {(1,40.7) (2,42.5) (3,32.6)};
  \addplot[fill=bpPrior, draw=bpPrior] coordinates {(1,12.9) (2,9.9) (3,3.1)};
  \addplot[fill=bpNoise, draw=bpNoise] coordinates {(1,3.2) (2,1.3) (3,-3.6)};
\end{axis}
\begin{axis}[bp acc, name=mc, at={(3.4cm,0)}, title={(c) EBR}]
  \addplot[fill=bpPlain, draw=bpPlain] coordinates {(1,53.77) (2,85.11) (3,94.65)};
  \addplot[fill=bpOurs, draw=bpOurs] coordinates {(1,21.20) (2,9.03) (3,3.01)};
\end{axis}
\begin{axis}[bp bar, at={(3.4cm,0)}, ymin=20, ymax=110, axis lines=none]
  \draw[bpInk, thin] (axis cs:0.5,23) ++(-2.5pt,-1.2pt) -- ++(5pt,2.4pt);
  \draw[bpInk, thin] (axis cs:0.5,26.5) ++(-2.5pt,-1.2pt) -- ++(5pt,2.4pt);
  \draw[bpPrior, line width=0.8pt, preaction={draw=white, line width=1.5pt, solid}] (axis cs:0.60,56.32) -- (axis cs:1.40,56.32);
  \draw[bpNoise, line width=0.8pt, dash pattern=on 2pt off 1pt, preaction={draw=white, line width=1.5pt, solid}] (axis cs:0.60,54.15) -- (axis cs:1.40,54.15);
  \node[bp gain] at (axis cs:1,101) {+21.2};
  \draw[bpPrior, line width=0.8pt, preaction={draw=white, line width=1.5pt, solid}] (axis cs:1.60,85.62) -- (axis cs:2.40,85.62);
  \draw[bpNoise, line width=0.8pt, dash pattern=on 2pt off 1pt, preaction={draw=white, line width=1.5pt, solid}] (axis cs:1.60,84.84) -- (axis cs:2.40,84.84);
  \node[bp gain] at (axis cs:2,101) {+9.0};
  \draw[bpPrior, line width=0.8pt, preaction={draw=white, line width=1.5pt, solid}] (axis cs:2.60,94.64) -- (axis cs:3.40,94.64);
  \draw[bpNoise, line width=0.8pt, dash pattern=on 2pt off 1pt, preaction={draw=white, line width=1.5pt, solid}] (axis cs:2.60,94.21) -- (axis cs:3.40,94.21);
  \node[bp gain] at (axis cs:3,101) {+3.0};
\end{axis}
\begin{axis}[bp fail, name=mc2, at={(3.4cm,-2.75cm)}]
  \draw[bpPlain, thin] (axis cs:0.5,0) -- (axis cs:3.5,0);
  \addplot[fill=bpOurs, draw=bpOurs] coordinates {(1,45.9) (2,60.6) (3,56.3)};
  \addplot[fill=bpPrior, draw=bpPrior] coordinates {(1,5.5) (2,3.4) (3,-0.2)};
  \addplot[fill=bpNoise, draw=bpNoise] coordinates {(1,0.8) (2,-1.8) (3,-8.2)};
\end{axis}
\begin{axis}[bp acc, name=md, at={(5.1cm,0)}, title={(d) FPRM}]
  \addplot[fill=bpPlain, draw=bpPlain] coordinates {(1,24.21) (2,71.66) (3,91.72)};
  \addplot[fill=bpOurs, draw=bpOurs] coordinates {(1,17.59) (2,23.33) (3,7.43)};
\end{axis}
\begin{axis}[bp bar, at={(5.1cm,0)}, ymin=20, ymax=110, axis lines=none]
  \draw[bpInk, thin] (axis cs:0.5,23) ++(-2.5pt,-1.2pt) -- ++(5pt,2.4pt);
  \draw[bpInk, thin] (axis cs:0.5,26.5) ++(-2.5pt,-1.2pt) -- ++(5pt,2.4pt);
  \draw[bpNoise, line width=0.8pt, dash pattern=on 2pt off 1pt, preaction={draw=white, line width=1.5pt, solid}] (axis cs:2.60,95.41) -- (axis cs:3.40,95.41);
  \node[bp gain] at (axis cs:3,101) {+7.4};
  \draw[bpNoise, line width=0.8pt, dash pattern=on 2pt off 1pt, preaction={draw=white, line width=1.5pt, solid}] (axis cs:0.60,25.96) -- (axis cs:1.40,25.96);
  \node[bp gain] at (axis cs:1,101) {+17.6};
  \draw[bpNoise, line width=0.8pt, dash pattern=on 2pt off 1pt, preaction={draw=white, line width=1.5pt, solid}] (axis cs:1.60,76.99) -- (axis cs:2.40,76.99);
  \node[bp gain] at (axis cs:2,101) {+23.3};
\end{axis}
\begin{axis}[bp fail, name=md2, at={(5.1cm,-2.75cm)}]
  \draw[bpPlain, thin] (axis cs:0.5,0) -- (axis cs:3.5,0);
  \addplot[fill=bpOurs, draw=bpOurs] coordinates {(1,23.2) (2,82.3) (3,89.7)};
  \addplot[fill=bpNoise, draw=bpNoise] coordinates {(1,2.3) (2,18.8) (3,44.6)};
\end{axis}
\begin{axis}[bp acc, name=me, at={(6.95cm,0)}, title={(e) EqR}]
  \addplot[fill=bpPlain, draw=bpPlain] coordinates {(1,42.99) (2,74.66) (3,95.74)};
  \addplot[fill=bpOurs, draw=bpOurs] coordinates {(1,20.41) (2,8.81) (3,1.01)};
\end{axis}
\begin{axis}[bp bar, at={(6.95cm,0)}, ymin=20, ymax=110, axis lines=none]
  \draw[bpInk, thin] (axis cs:0.5,23) ++(-2.5pt,-1.2pt) -- ++(5pt,2.4pt);
  \draw[bpInk, thin] (axis cs:0.5,26.5) ++(-2.5pt,-1.2pt) -- ++(5pt,2.4pt);
  \draw[bpPrior, line width=0.8pt, preaction={draw=white, line width=1.5pt, solid}] (axis cs:0.60,45.97) -- (axis cs:1.40,45.97);
  \draw[bpNoise, line width=0.8pt, dash pattern=on 2pt off 1pt, preaction={draw=white, line width=1.5pt, solid}] (axis cs:0.60,47.22) -- (axis cs:1.40,47.22);
  \node[bp gain] at (axis cs:1,101) {+20.4};
  \draw[bpPrior, line width=0.8pt, preaction={draw=white, line width=1.5pt, solid}] (axis cs:1.60,75.10) -- (axis cs:2.40,75.10);
  \draw[bpNoise, line width=0.8pt, dash pattern=on 2pt off 1pt, preaction={draw=white, line width=1.5pt, solid}] (axis cs:1.60,75.85) -- (axis cs:2.40,75.85);
  \node[bp gain] at (axis cs:2,101) {+8.8};
  \draw[bpPrior, line width=0.8pt, preaction={draw=white, line width=1.5pt, solid}] (axis cs:2.60,95.43) -- (axis cs:3.40,95.43);
  \draw[bpNoise, line width=0.8pt, dash pattern=on 2pt off 1pt, preaction={draw=white, line width=1.5pt, solid}] (axis cs:2.60,95.83) -- (axis cs:3.40,95.83);
  \node[bp gain] at (axis cs:3,101) {+1.0};
\end{axis}
\begin{axis}[bp fail, name=me2, at={(6.95cm,-2.75cm)}]
  \draw[bpPlain, thin] (axis cs:0.5,0) -- (axis cs:3.5,0);
  \addplot[fill=bpOurs, draw=bpOurs] coordinates {(1,35.8) (2,34.8) (3,23.7)};
  \addplot[fill=bpPrior, draw=bpPrior] coordinates {(1,5.2) (2,1.7) (3,-7.3)};
  \addplot[fill=bpNoise, draw=bpNoise] coordinates {(1,7.4) (2,4.7) (3,2.1)};
\end{axis}
\begin{axis}[bp acc, name=mf, at={(8.65cm,0)}, title={(f) EBR}]
  \addplot[fill=bpPlain, draw=bpPlain] coordinates {(1,57.43) (2,93.81) (3,96.89)};
  \addplot[fill=bpOurs, draw=bpOurs] coordinates {(1,16.87) (2,2.47) (3,0.13)};
\end{axis}
\begin{axis}[bp bar, at={(8.65cm,0)}, ymin=20, ymax=110, axis lines=none]
  \draw[bpInk, thin] (axis cs:0.5,23) ++(-2.5pt,-1.2pt) -- ++(5pt,2.4pt);
  \draw[bpInk, thin] (axis cs:0.5,26.5) ++(-2.5pt,-1.2pt) -- ++(5pt,2.4pt);
  \draw[bpPrior, line width=0.8pt, preaction={draw=white, line width=1.5pt, solid}] (axis cs:0.60,57.29) -- (axis cs:1.40,57.29);
  \draw[bpNoise, line width=0.8pt, dash pattern=on 2pt off 1pt, preaction={draw=white, line width=1.5pt, solid}] (axis cs:0.60,57.96) -- (axis cs:1.40,57.96);
  \node[bp gain] at (axis cs:1,101) {+16.9};
  \draw[bpPrior, line width=0.8pt, preaction={draw=white, line width=1.5pt, solid}] (axis cs:1.60,94.00) -- (axis cs:2.40,94.00);
  \draw[bpNoise, line width=0.8pt, dash pattern=on 2pt off 1pt, preaction={draw=white, line width=1.5pt, solid}] (axis cs:1.60,93.79) -- (axis cs:2.40,93.79);
  \node[bp gain] at (axis cs:2,101) {+2.5};
  \draw[bpPrior, line width=0.8pt, preaction={draw=white, line width=1.5pt, solid}] (axis cs:2.60,96.96) -- (axis cs:3.40,96.96);
  \draw[bpNoise, line width=0.8pt, dash pattern=on 2pt off 1pt, preaction={draw=white, line width=1.5pt, solid}] (axis cs:2.60,96.91) -- (axis cs:3.40,96.91);
  \node[bp gain] at (axis cs:3,101) {+0.1};
\end{axis}
\begin{axis}[bp fail, name=mf2, at={(8.65cm,-2.75cm)}]
  \draw[bpPlain, thin] (axis cs:0.5,0) -- (axis cs:3.5,0);
  \addplot[fill=bpOurs, draw=bpOurs] coordinates {(1,39.6) (2,39.9) (3,4.2)};
  \addplot[fill=bpPrior, draw=bpPrior] coordinates {(1,-0.3) (2,3.1) (3,2.3)};
  \addplot[fill=bpNoise, draw=bpNoise] coordinates {(1,1.2) (2,-0.3) (3,0.6)};
\end{axis}
\begin{axis}[bp acc, name=mg, at={(10.35cm,0)}, title={(g) FPRM}]
  \addplot[fill=bpPlain, draw=bpPlain] coordinates {(1,46.2) (2,92.51) (3,98.53)};
  \addplot[fill=bpOurs, draw=bpOurs] coordinates {(1,19.51) (2,5.92) (3,0.47)};
\end{axis}
\begin{axis}[bp bar, at={(10.35cm,0)}, ymin=20, ymax=110, axis lines=none]
  \draw[bpInk, thin] (axis cs:0.5,23) ++(-2.5pt,-1.2pt) -- ++(5pt,2.4pt);
  \draw[bpInk, thin] (axis cs:0.5,26.5) ++(-2.5pt,-1.2pt) -- ++(5pt,2.4pt);
  \draw[bpNoise, line width=0.8pt, dash pattern=on 2pt off 1pt, preaction={draw=white, line width=1.5pt, solid}] (axis cs:0.60,46.99) -- (axis cs:1.40,46.99);
  \node[bp gain] at (axis cs:1,101) {+19.5};
  \draw[bpNoise, line width=0.8pt, dash pattern=on 2pt off 1pt, preaction={draw=white, line width=1.5pt, solid}] (axis cs:1.60,92.50) -- (axis cs:2.40,92.50);
  \node[bp gain] at (axis cs:2,101) {+5.9};
  \draw[bpNoise, line width=0.8pt, dash pattern=on 2pt off 1pt, preaction={draw=white, line width=1.5pt, solid}] (axis cs:2.60,98.52) -- (axis cs:3.40,98.52);
  \node[bp gain] at (axis cs:3,101) {+0.5};
\end{axis}
\begin{axis}[bp fail, name=mg2, at={(10.35cm,-2.75cm)}]
  \draw[bpPlain, thin] (axis cs:0.5,0) -- (axis cs:3.5,0);
  \addplot[fill=bpOurs, draw=bpOurs] coordinates {(1,36.3) (2,79.0) (3,32.0)};
  \addplot[fill=bpNoise, draw=bpNoise] coordinates {(1,1.5) (2,-0.1) (3,-0.7)};
\end{axis}
\begin{axis}[bp acc, name=mh, at={(12.2cm,0)}, width=3.6cm, bar width=3.6pt, title={(h) Transformer}, xmin=0.4, xmax=22.7, xtick={2,7.2,13.4,19.6}]
  \addplot[fill=bpPlain, draw=bpPlain] coordinates {(1,77.69) (2,87.77) (3,94.46) (4.7,48.54) (5.7,57.81) (6.7,67.11) (7.7,75.98) (8.7,85.32) (9.7,95.42) (11.4,52.56) (12.4,69.36) (13.4,74.72) (14.4,89.22) (15.4,97.06) (17.1,45.01) (18.1,61.21) (19.1,63.17) (20.1,76.00) (21.1,87.88) (22.1,94.98)};
  \addplot[fill=bpOurs, draw=bpOurs] coordinates {(1,3.25) (2,2.70) (3,0.52) (4.7,7.41) (5.7,11.91) (6.7,10.19) (7.7,9.35) (8.7,6.23) (9.7,0.92) (11.4,4.26) (12.4,6.53) (13.4,4.49) (14.4,1.69) (15.4,1.06) (17.1,6.36) (18.1,9.71) (19.1,5.30) (20.1,7.84) (21.1,4.42) (22.1,0.71)};
\end{axis}
\begin{axis}[bp bar, at={(12.2cm,0)}, width=3.6cm, ymin=20, ymax=110, axis lines=none, xmin=0.4, xmax=22.7]
  \draw[bpInk, thin] (axis cs:0.4,23) ++(-2.5pt,-1.2pt) -- ++(5pt,2.4pt);
  \draw[bpInk, thin] (axis cs:0.4,26.5) ++(-2.5pt,-1.2pt) -- ++(5pt,2.4pt);
  \tikzset{bp lgnoise/.style={bpNoise, line width=0.7pt, dash pattern=on 1.5pt off 0.75pt, preaction={draw=white, line width=1.3pt, solid}}, bp lggain/.style={bp gain, font=\fontsize{4.2}{4.2}\selectfont\bfseries, rotate=90, anchor=west}}
  \draw[bp lgnoise] (axis cs:0.6,78.38) -- (axis cs:1.4,78.38);    \node[bp lggain] at (axis cs:1,98) {+3.2};
  \draw[bp lgnoise] (axis cs:1.6,90.16) -- (axis cs:2.4,90.16);    \node[bp lggain] at (axis cs:2,98) {+2.7};
  \draw[bp lgnoise] (axis cs:2.6,94.95) -- (axis cs:3.4,94.95);    \node[bp lggain] at (axis cs:3,98) {+0.5};
  \draw[bp lgnoise] (axis cs:4.3,49.50) -- (axis cs:5.1,49.50);    \node[bp lggain] at (axis cs:4.7,98) {+7.4};
  \draw[bp lgnoise] (axis cs:5.3,59.51) -- (axis cs:6.1,59.51);    \node[bp lggain] at (axis cs:5.7,98) {+11.9};
  \draw[bp lgnoise] (axis cs:6.3,68.67) -- (axis cs:7.1,68.67);    \node[bp lggain] at (axis cs:6.7,98) {+10.2};
  \draw[bp lgnoise] (axis cs:7.3,76.81) -- (axis cs:8.1,76.81);    \node[bp lggain] at (axis cs:7.7,98) {+9.3};
  \draw[bp lgnoise] (axis cs:8.3,86.59) -- (axis cs:9.1,86.59);    \node[bp lggain] at (axis cs:8.7,98) {+6.2};
  \draw[bp lgnoise] (axis cs:9.3,95.57) -- (axis cs:10.1,95.57);   \node[bp lggain] at (axis cs:9.7,98) {+0.9};
  \draw[bp lgnoise] (axis cs:11.0,52.74) -- (axis cs:11.8,52.74);   \node[bp lggain] at (axis cs:11.4,98) {+4.3};
  \draw[bp lgnoise] (axis cs:12.0,69.97) -- (axis cs:12.8,69.97);   \node[bp lggain] at (axis cs:12.4,98) {+6.5};
  \draw[bp lgnoise] (axis cs:13.0,75.49) -- (axis cs:13.8,75.49);   \node[bp lggain] at (axis cs:13.4,98) {+4.5};
  \draw[bp lgnoise] (axis cs:14.0,89.83) -- (axis cs:14.8,89.83);   \node[bp lggain] at (axis cs:14.4,98) {+1.7};
  \draw[bp lgnoise] (axis cs:15.0,97.12) -- (axis cs:15.8,97.12);   \node[bp lggain] at (axis cs:15.4,98.6) {+1.1};
  \draw[bp lgnoise] (axis cs:16.7,45.29) -- (axis cs:17.5,45.29);   \node[bp lggain] at (axis cs:17.1,98) {+6.4};
  \draw[bp lgnoise] (axis cs:17.7,61.68) -- (axis cs:18.5,61.68);   \node[bp lggain] at (axis cs:18.1,98) {+9.7};
  \draw[bp lgnoise] (axis cs:18.7,63.28) -- (axis cs:19.5,63.28);   \node[bp lggain] at (axis cs:19.1,98) {+5.3};
  \draw[bp lgnoise] (axis cs:19.7,76.41) -- (axis cs:20.5,76.41);   \node[bp lggain] at (axis cs:20.1,98) {+7.8};
  \draw[bp lgnoise] (axis cs:20.7,88.10) -- (axis cs:21.5,88.10);   \node[bp lggain] at (axis cs:21.1,98) {+4.4};
  \draw[bp lgnoise] (axis cs:21.7,94.99) -- (axis cs:22.5,94.99);   \node[bp lggain] at (axis cs:22.1,98) {+0.7};
\end{axis}
\begin{axis}[bp fail, name=mh2, at={(12.2cm,-2.75cm)}, width=3.6cm, bar width=1.7pt, ybar=0.2pt, xmin=0.4, xmax=22.7, xtick={2,7.2,13.4,19.6}, xticklabels={4,5,6,7}]
  \draw[bpPlain, thin] (axis cs:0.4,0) -- (axis cs:22.7,0);
  \addplot[fill=bpOurs, draw=bpOurs] coordinates {(1,14.6) (2,22.0) (3,9.3) (4.7,14.4) (5.7,28.2) (6.7,31.0) (7.7,38.9) (8.7,42.4) (9.7,20.0) (11.4,9.0) (12.4,21.3) (13.4,17.8) (14.4,15.6) (15.4,36.0) (17.1,11.6) (18.1,25.0) (19.1,14.4) (20.1,32.7) (21.1,36.5) (22.1,14.1)};
  \addplot[fill=bpNoise, draw=bpNoise] coordinates {(1,3.1) (2,19.6) (3,8.8) (4.7,1.9) (5.7,4.0) (6.7,4.7) (7.7,3.5) (8.7,8.6) (9.7,3.4) (11.4,0.4) (12.4,2.0) (13.4,3.0) (14.4,5.7) (15.4,2.3) (17.1,0.5) (18.1,1.2) (19.1,0.3) (20.1,1.7) (21.1,1.8) (22.1,0.2)};
\end{axis}
\foreach \l/\r/\t in {ma/md/{Sudoku-Extreme}, me/mg/{Maze-Unique}, mh/mh/{Logic grid}} {
  \draw[bpGray, thin] ([yshift=16pt]\l.north west) -- ([yshift=16pt]\r.north east);
  \node[font=\footnotesize, anchor=south, inner sep=1.5pt] at ($([yshift=16pt]\l.north west)!0.5!([yshift=16pt]\r.north east)$) {\t};
}
\node[font=\scriptsize, anchor=north] at ($(ma2.outer south west)!0.5!(mg2.outer south east)$) {training stage};
\node[font=\scriptsize, anchor=north] at (mh2.outer south) {size $N$};
\end{tikzpicture}
\par\vspace{1pt}
{\scriptsize
\tikz[baseline=-0.55ex]{\fill[bpPlain, draw=bpPlain] (0,-0.08) rectangle (0.16,0.1);}~plain\quad
\tikz[baseline=-0.55ex]{\fill[bpOurs] (0,-0.08) rectangle (0.16,0.1);}~push (gain over plain on top)\quad
\tikz[baseline=-0.55ex]{\draw[bpPrior, line width=0.8pt] (0,0) -- (0.3,0);}~RoFB\quad
\tikz[baseline=-0.55ex]{\draw[bpNoise, line width=0.8pt, dash pattern=on 2pt off 1pt] (0,0) -- (0.3,0);}~matched-norm noise (ablation)\par}
\caption{\textbf{The push gains most early in training and outperforms RoFB.} Top: test accuracy (\%, axis starting at 20), with the push's gain over plain shown in points above each bar. Bottom: share of plain's failures removed. Each stage pools three training seeds (one run for FPRM on Sudoku) and five inference seeds (Appendix~\ref{app:ckpts}). (b) EqR$^{\ast}$: with EqR's evaluation noise. (h) Logic grids by size $N$, showing every checkpoint on the size ladder in training order (Appendix~\ref{app:lg-ladder}). RoFB does not apply to FPRM and was not run on (h). Intervals are reported in Table~\ref{tab:main}.}
\label{fig:main}
\end{figure*}
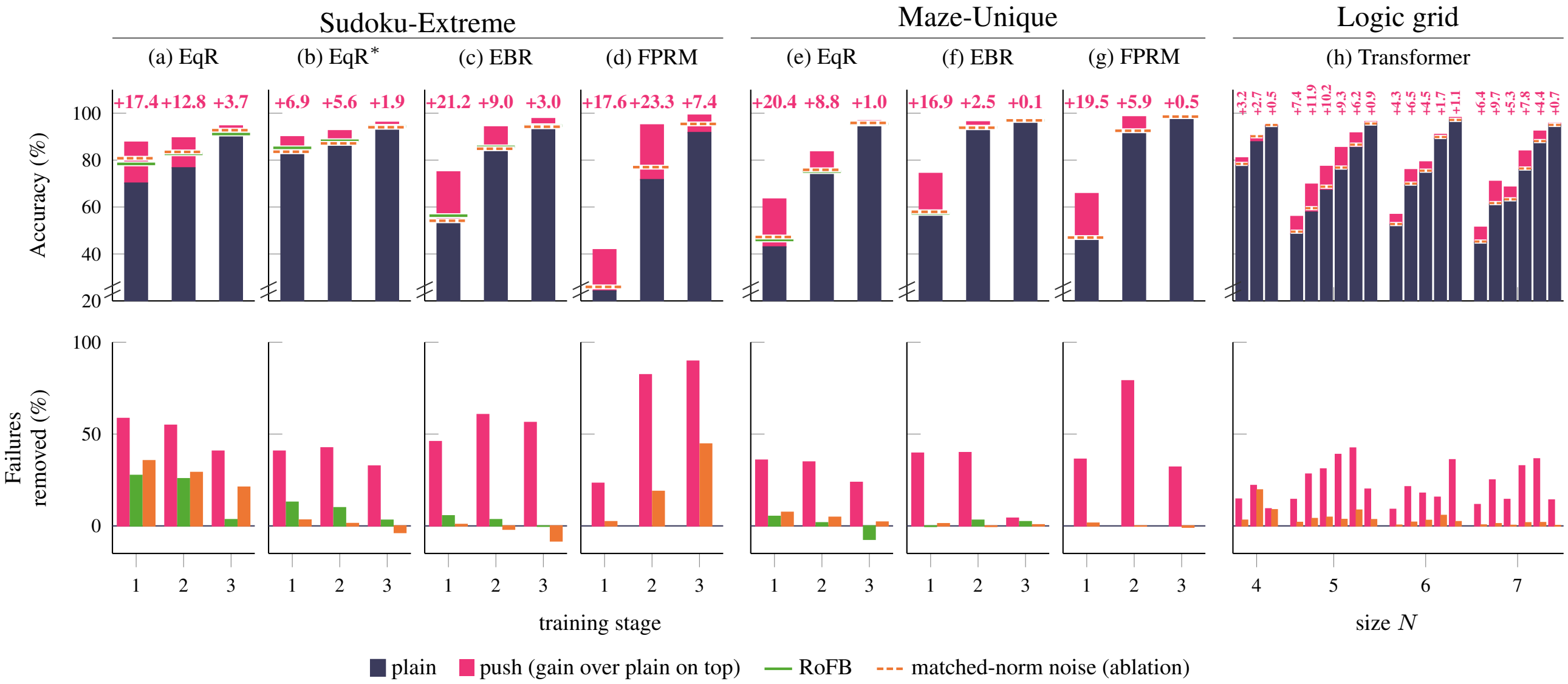

\subsection{The push against noise and RoFB}
The push outperforms matched-norm noise on 42 of the 45 trained checkpoints and RoFB on 33 of 36, and it ties with both on the remaining three, the final EBR maze checkpoints, where plain already solves 94.6\% to 99.0\% of mazes (Figure~\ref{fig:main}, Appendix~\ref{app:perckpt}). A tie means that the 95\% interval of the paired difference includes zero. On Sudoku, noise alone already helps EqR and FPRM, whose attempts respond to almost any perturbation, yet the push remains ahead at every stage, including when all methods run with EqR's evaluation noise. On the EqR Sudoku attempts that plain leaves unsolved, the push solves 28 points more than RoFB (Appendix~\ref{app:hard}). A single pushed attempt also beats the best of five plain attempts, chosen by an oracle, at every first stage except EBR on mazes (Appendix~\ref{app:compute}).

\subsection{Gains are largest early in training}
At the first stage, the push adds 17 to 21 points to every model we trained (Figure~\ref{fig:main}), and up to 41.0 points on a single checkpoint (EqR on mazes at step 10,000 of seed 0, Table~\ref{tab:abl}). At the final stage, plain approaches its ceiling and the absolute gain narrows to 0.1 to 7.4 points, although on Sudoku the push still eliminates 33\% to 90\% of the remaining failures.

\subsection{The push raises the escape rate}
The escape perspective predicts that the push increases the rate at which unsolved attempts reach the solution, and it does so in every test (Appendix~\ref{app:escape}). Among the EqR Sudoku attempts that plain leaves unsolved at loop 9 of the first stage, plain solves 21\% by loop 64, whereas the push solves 70\%, compared with 50\% for matched-norm noise and 44\% for RoFB. Because the push starts earlier, part of this share is solved before loop 9. On every first-stage model except EBR on mazes, however, most of it occurs within the window. On EBR mazes, the push primarily prevents attempts from getting stuck in the first place. The contrast is largest where attempts contract. Unsolved FPRM maze attempts settle onto wrong states, and among those still unsolved at solver step 200, plain solves only 5\% by step 1,600, compared with 67\% for the push and 10\% for matched-norm noise. The push thus aids stretching and contracting attempts alike, because both keep showing the same wrong tokens.

\subsection{Looped transformers on English logic-grid puzzles}
The push requires a latent state that decodes the full answer at every loop, so that every position remains open to revision. Causal looped language models do not work this way, because they never modify a token once emitted \citep{geiping2025huginn,zhu2025ouro,prairie2026parcae}. To test the push on puzzles stated in English rather than as grids, we train vanilla looped transformers on logic-grid puzzles in templated English. Each takes the clues together with a fixed board of answer slots, applies the same two post-norm layers repeatedly, and reads every slot from its latent state at each loop (Appendix~\ref{app:logic-grid}). For each maximum size from $4 \times 4$ to $7 \times 7$, we train one model on a mixture of logic-grid puzzles ranging from $3 \times 3$ up to that maximum. We then evaluate each model's best checkpoint along with the first checkpoints whose loop-64 board reaches each of five validation accuracy levels (Appendix~\ref{app:lg-ladder}). Because these models have no halting head, every method reads the board at loop 256. The push improves accuracy at every checkpoint by 0.5 to 11.9 points, whereas matched-norm noise adds at most 2.4 points (Figure~\ref{fig:main}).

\subsection{Ablations}
\label{sec:abl}
Beyond ablating its direction (Figure~\ref{fig:main}), we remove one component of the push at a time on an early checkpoint of EqR on Sudoku, EqR on mazes, and FPRM on mazes (Appendix~\ref{app:abl}). Removing memory ($M = 1$) costs 9.4 to 14.9 points. Stepping by the same norm toward a random token, or in a random direction within the read-out span, costs 9.0 to 29.9 points. Moving every free position, which removes the margin threshold, loses 3.2 to 11.9 points but keeps most of the gain over plain. Its search then chooses a $\gamma$ that is 1.6 to 27 times smaller, so that the strength alone decides which tokens give way. On FPRM Sudoku, however, pushing every blank cell falls below plain at two of three checkpoints (Appendix~\ref{app:abl}).

The push's advantage over noise stems from its direction, not from hyperparameters tuned for the push. Matched-norm noise inherits the push's hyperparameters, which may be suboptimal for noise. We therefore also tune noise independently, with the push's search space, 60-trial budget, and validation puzzles, on the Sudoku and maze checkpoints where the push gains the most for each model (Appendix~\ref{app:tuned-noise}). Tuning improves noise, yet the push still leads it on all six checkpoints by 8.1 to 29.4 points (Table~\ref{tab:tuned-noise}). On FPRM Sudoku, tuned noise perturbs 80\% of the free positions in its window, compared with 2\% for the push.

\subsection{Limitations}
\textbf{Representation.} The push requires more than two tokens per position. On EqR's route labels and on knights-and-knaves puzzles, where every position holds one of two tokens, it performs no better than matched-norm noise. On knights-and-knaves, the model also restores its own answer within four loops even when the right word is written into every wrong slot (Appendices~\ref{app:route} and~\ref{app:limits}). \textbf{Autoregressive models.} Because the push relies on an answer that the model reads and can revise at every loop, it does not apply to causal looped language models, which never modify emitted tokens. \textbf{Tuning.} The strength $\gamma$ must be tuned for each model and task, and we spend up to 60 validation trials per checkpoint. A default configuration that sweeps only $\gamma$ beats plain on all twelve EqR and EBR checkpoints where we tested it, but falls below plain on FPRM mazes at step 3,255 (Appendix~\ref{app:defaults}). \textbf{Late checkpoints.} Gains shrink with training and can vanish. On the final EBR maze checkpoints, every interval includes zero (Table~\ref{tab:main}), and on Maze-Hard \citep{wang2025hrm} the push adds 3.20 points to FPRM at step 6,510 but none at steps 13,020 and 78,120 (Appendix~\ref{app:limits}).

\section{Conclusion}
\label{sec:conclusion}

Non-autoregressive looped reasoning models acquire intuition potential early in training, often before a single attempt solves any puzzle. A failing attempt leaves this potential unused, because its answer keeps showing the same wrong tokens while its latent state wanders with local stretching or settles onto a wrong state. The push equips the attempt with a memory of these tokens and shifts its low-margin positions away from them. Because the model holds wrong tokens more weakly than right ones, the wrong tokens give way first. With a single attempt and no selector, the push outperforms RoFB on Sudoku-Extreme and Maze-Unique, raises the escape rate in every test, achieves its largest gains on early checkpoints, and transfers to a looped transformer on English logic-grid puzzles. An early checkpoint can therefore solve far more than its plain accuracy suggests. Why the margin separates right from wrong tokens before a model can solve puzzles remains open.

\section*{Acknowledgements}
This research used the GPU resources and assistance of the Center for High Throughput Computing (CHTC) at the University of Wisconsin--Madison \citep{chtc}.

\section*{Impact statement}
This paper presents work aimed at advancing the field of machine learning. The push changes how a trained looped reasoning model allocates inference compute on puzzles without retraining, so it can make small models more useful at lower cost. We do not foresee societal consequences that require specific highlighting here.

\section*{AI use statement}
The author used generative AI tools to assist with writing and with generating and debugging the experimental code. The author reviewed and verified all suggested text edits and generated code, and tested and modified the code as necessary. The author takes full responsibility for the content of the paper and the reported experimental results.

\bibliographystyle{icml2027}
\bibliography{references}

\appendix
\setcounter{dbltopnumber}{3}\renewcommand{\dbltopfraction}{0.95}\renewcommand{\dblfloatpagefraction}{0.8}
\setcounter{topnumber}{3}\renewcommand{\topfraction}{0.95}

\section{Data}
\label{app:data}
Table~\ref{tab:data} lists the dataset splits. On Sudoku-Extreme \citep{wang2025hrm}, EqR and EBR are trained on EqR's training set of 1,000 puzzles, each with 1,000 augmented copies, while the released FPRM checkpoint was trained by its authors. Our validation set comprises 10,000 puzzles from the Sudoku-Extreme training file, none of which appears in EqR's training set or shares a solution grid, up to symmetry, with any training or test puzzle. Our test set comprises 10,000 puzzles drawn at random without replacement from the 422,786 test puzzles, and every model and inference seed uses this same set of 10,000. On Maze-Unique \citep{huang2026eqr}, every model is trained on the authors' 1,000 training mazes of size $30 \times 30$ (with direction labels for our trained models) and evaluated on the authors' 1,000 test mazes. Our validation set consists of 5,000 new mazes generated with the authors' generator under a different seed (its default seed reproduces the released mazes exactly). Hyperparameter searches use 500 to 1,000 validation puzzles per task, and the curves in Section~\ref{sec:potential} use 5,000.

\begin{table}[H]
\centering
\caption{Data splits. Training counts are distinct puzzles before augmentation.}
\label{tab:data}
\small
\begin{tabular}{@{}lrrr@{}}
\toprule
Task & Train & Validation & Test \\
\midrule
Sudoku-Extreme & 1,000 & 10,000 & 10,000 of 422,786 \\
Maze-Unique & 1,000 & 5,000 & 1,000 \\
\bottomrule
\end{tabular}
\end{table}

\section{Checkpoints}
\label{app:ckpts}
Table~\ref{tab:ckpts} lists the checkpoints of every model in the main comparison.

\begin{table}[H]
\centering
\caption{Checkpoints used in the main comparison. All models are trained with the authors' code and recipe, modifying only the data path and random seed. The training stages in Table~\ref{tab:stage} correspond to the checkpoints of each seed in the order listed.}
\label{tab:ckpts}
\small
\resizebox{\columnwidth}{!}{%
\begin{tabular}{@{}llll@{}}
\toprule
Model & Task, labels & Training seeds & Steps \\
\midrule
EqR & Sudoku-Extreme & 2077, 2177, 2277 & 15k, 20k, 50k \\
EBR & Sudoku-Extreme & 2077, 2177, 2277 & 10k, 15k, 20k \\
FPRM & Sudoku-Extreme & released run & 6,510, 19,530, 78,120 \\
EqR & Maze-Unique, route & released & 135,000 \\
EqR & Maze-Unique, direction & 0, 2 & 10k, 15k, 20k \\
EqR & Maze-Unique, direction & 1 & 15k, 20k, 35k \\
EBR & Maze-Unique, direction & 2077 & 5k, 7.5k, 10k \\
EBR & Maze-Unique, direction & 2177 & 5k, 7.5k, 12.5k \\
EBR & Maze-Unique, direction & 2277 & 5k, 7.5k, 40k \\
FPRM & Maze-Unique, direction & 2077, 2177, 2277 & 3,255, 6,510, 9,765 \\
FPRM & Maze-Hard & released run, seed 0 & 6,510, 13,020, 78,120 \\
\bottomrule
\end{tabular}}
\end{table}

\section{Read points}
\label{app:reads}

\begin{table}[H]
\centering
\caption{Where each model is read and pushed. A read is the decoded answer at that point, and the memory counts reads. One EBR loop is one segment of its authors' rollout. $^{\ast}$Because FPRM's latent state is unnormalized, its step is that of Eq.~\eqref{eq:push} multiplied by $\rho_t$, where $\rho_t$ is the root mean square of the latent state over its board positions and hidden units, computed per puzzle and step.}
\label{tab:reads}
\small
\resizebox{\columnwidth}{!}{%
\begin{tabular}{@{}llll@{}}
\toprule
Model & One loop & Reads per loop & Pushed latent \\
\midrule
EqR & three high-level updates & 3, after each high-level update & high-level latent \\
EBR & 21 energy-descent steps & 3, after steps 7, 14 and 21 & the state \\
FPRM & one solver step & 1 & the latent, step times its RMS$^{\ast}$ \\
Looped transformer & one pass of the blocks & 1 & slot latents \\
\bottomrule
\end{tabular}}
\end{table}

\section{Hyperparameter search}
\label{app:settings}

Every search uses Optuna's tree-structured Parzen estimator with seed 0 and successive halving (minimum of one chunk, reduction factor of three). Unless noted otherwise, each search enqueues only the method's generic default. EqR on Sudoku runs four searches per checkpoint, for the push and for RoFB, each alone and with EqR's evaluation noise, using 60 trials on 500 validation puzzles. For EqR on direction labels, the push search space is $\gamma \in [0.05, 1.5]$ (log scale), $t_0 \in [1, 32]$, $M \in [1, 24]$, and $u \in [10^{-4}, 1]$ (log scale), while the RoFB search space is $\lambda \in [0.005, 0.5]$ (log scale), $\alpha \in [0.01, 0.5]$, $t_{\min} \in [0, 760]$ in steps of 8, and $\tau \in [0.005, 2]$ (log scale). On Sudoku and mazes, the rest schedule is fixed to $n_{\mathrm{off}} = 0$. On the released EqR route-label checkpoint, search on 1,000 validation mazes selected $\gamma = 1.912$, active loops 33 to 37, $M = 21$, and $u = 0.37$ for the push, and $\lambda = 0.122$, $\alpha = 0.186$, $t_{\min} = 504$, and $\tau = 0.120$ for RoFB. On the released FPRM Sudoku checkpoint, search on 500 validation puzzles selected $\gamma = 0.0994$, a start after solver step 512, a memory of 6,938 steps, a push duration of 16,595 steps, and $u = 0.676$. For FPRM on Maze-Unique, searches ran 60 trials on 1,000 validation mazes at steps 3,255 and 6,510, and 10 trials at step 9,765. EqR on Sudoku uses the same push search space and the RoFB search space $\lambda \in [0.01, 2]$ (log scale), $\alpha \in [0.01, 0.5]$, $t_{\min} \in [0, 1144]$ in steps of 8, and $\tau \in [0.005, 2]$ (log scale). EBR on Sudoku uses EqR's push search space (with $t_0$ counted in loops) and EqR's Sudoku RoFB search space with $t_{\min} \in [0, 1336]$, using 60 trials on 500 validation puzzles. Table~\ref{tab:picks-ebr} lists the push settings it selects. On mazes, EBR's search runs 60 trials on 500 validation mazes. It enqueues the configuration selected by a narrower first search, and its push search space is $\gamma \in [0.001, 1.5]$ (log scale), $t_0 \in [1, 15]$ loops, push duration of 1 to 16 loops, $M \in [1, 48]$, and $u \in [10^{-6}, 1]$ (log scale), while its RoFB search space is $\lambda \in [0.0005, 5]$ (log scale), $\alpha \in [0.001, 1]$, $t_{\min} \in [0, 328]$ in steps of 8, and $\tau \in [0.0005, 20]$ (log scale). FPRM counts solver steps, with all axes on a log scale. On Sudoku, its search space is $\gamma \in [0.01, 1]$, start step in $[1, 3000]$, memory and push duration each in $[1, 35000]$, and $u \in [10^{-4}, 1]$. On mazes, its search space is $\gamma \in [0.001, 10]$, start step in $[1, 1500]$, memory in $[1, 1600]$, push duration in $[1, 1599]$, and $u \in [10^{-6}, 1]$. On Maze-Hard, $\gamma$ is capped at $1.5$ and memory at 1,000, with 60 trials on 1,000 validation mazes. The FPRM Maze-Unique searches also enqueue the three selected Maze-Hard configurations and three settings from pilot searches at seed 2077, step 3,255. Searches for the logic-grid size ladder are described in Appendix~\ref{app:lg-ladder}.

\begin{table}[t]
\centering
\caption{Selected push hyperparameters on EBR Sudoku-Extreme (one search per checkpoint, 60 trials on 500 validation puzzles).}
\label{tab:picks-ebr}
\small
\begin{tabular}{@{}lcccc@{}}
\toprule
Checkpoint & $\gamma$ & $t_0$ & $M$ & $u$ \\
\midrule
2077, 10k & 0.567 & 1 & 17 & 0.051 \\
2077, 15k & 0.348 & 12 & 21 & 0.252 \\
2077, 20k & 0.481 & 30 & 11 & 0.155 \\
2177, 10k & 1.000 & 15 & 9 & 0.080 \\
2177, 15k & 0.300 & 9 & 9 & 0.250 \\
2177, 20k & 0.854 & 32 & 6 & 0.125 \\
2277, 10k & 0.453 & 5 & 21 & 0.153 \\
2277, 15k & 0.364 & 6 & 10 & 0.254 \\
2277, 20k & 0.904 & 7 & 14 & 0.046 \\
\bottomrule
\end{tabular}
\end{table}

\section{Matched-norm noise}
\label{app:noise}
Matched-norm noise ablates the direction of the push. It inherits the push's hyperparameters, threshold, and schedule, and moves each selected position at every active read by a vector whose norm matches that of the push vector at that position, oriented in a direction drawn independently and uniformly from the unit sphere in $\R^d$. The inner product of such a direction with any fixed unit vector $\tilde W_a$ has mean zero and standard deviation $1/\sqrt{d}$. For a position that has shown a single token $a$, noise of norm $\gamma\sqrt{d}$ therefore shifts it along $\tilde W_a$ by a zero-mean amount with standard deviation $\gamma$, which is $\sqrt{d}$ times smaller than the push's shift and equally likely to increase or decrease the logit of $a$. Noise tuned with its own hyperparameters is evaluated in Appendix~\ref{app:tuned-noise}.

\section{Where EqR's evaluation noise is added}
\label{app:evalnoise}
The EqR authors evaluate their model by adding Gaussian noise of standard deviation 0.5 after every update of both $z_L$ and $z_H$. We compared three placements of noise of this magnitude across our nine EqR Sudoku checkpoints, using 500 validation puzzles per checkpoint with one attempt per puzzle and identical initializations across placements (Table~\ref{tab:evalnoise}). All placements retain the model's built-in noise of standard deviation 0.01. Adding noise to $z_H$ alone solves the most puzzles at every training stage. Pooled over all nine checkpoints, it solves 2.4 points $[1.3, 3.4]$ more than the authors' placement and 8.4 points $[7.1, 9.8]$ more than no added noise, whereas noise on $z_L$ alone adds 2.4 points $[1.4, 3.3]$. We therefore add EqR's evaluation noise to $z_H$ only, so every method tested on it competes against the strongest of these noise placements. Its standard deviation remains fixed at the authors' value of 0.5 and is never tuned.

\begin{table}[H]
\centering
\caption{Accuracy (\%) of EqR on Sudoku-Extreme with no added noise and with Gaussian noise of standard deviation 0.5 added to $z_L$, to $z_H$, and to both, evaluated at halting with a cap of 64 loops (500 validation puzzles per checkpoint, averaged over three training seeds).}
\label{tab:evalnoise}
\small
\begin{tabular}{@{}lcccc@{}}
\toprule
Step & None & $z_L$ & $z_H$ & Both (authors) \\
\midrule
15k & 71.5 & 75.1 & \textbf{83.5} & 80.3 \\
20k & 77.1 & 80.3 & \textbf{87.3} & 85.6 \\
50k & 91.3 & 91.7 & \textbf{94.3} & 92.1 \\
\midrule
All nine & 80.0 & 82.3 & \textbf{88.4} & 86.0 \\
\bottomrule
\end{tabular}
\end{table}

\section{Main results with intervals}
\label{app:main}
Table~\ref{tab:main} reports every value plotted in Figure~\ref{fig:main}, together with paired differences and their 95\% intervals. The EqR Sudoku tests ran on NVIDIA A100 GPUs and all other tests on NVIDIA H200 GPUs.

\begin{table*}[!ht]
\centering
\caption{\textbf{The push gains most early in training and outperforms RoFB.} Test accuracy (\%) and paired differences in points with 95\% bootstrap intervals. Each row pools three training seeds at one stage (or the single released run for FPRM on Sudoku) and five inference seeds (Appendices~\ref{app:ckpts} and~\ref{app:perckpt}). ``First,'' ``second,'' ``third,'' and ``last'' denote each seed's checkpoints in training order. Noise: the push applied in a random direction of equal norm, an ablation (Appendix~\ref{app:noise}). Evaluation noise: EqR's noise on $z_H$ included in every method. Logic grid: looped transformers, one per maximum size, evaluated at every checkpoint of the size ladder in training order (Appendix~\ref{app:lg-ladder}). n/a: RoFB does not apply (FPRM) or was not run (logic grid).}
\label{tab:main}
\label{tab:stage}%
\small
\setlength{\tabcolsep}{4pt}
\resizebox{\textwidth}{!}{%
\begin{tabular}{@{}llcPccPcc@{}}
\toprule
Model, task & Step & Plain & Push & Noise & RoFB & Push $-$ plain & Push $-$ noise & Push $-$ RoFB \\
\midrule
\multirow{3}{*}{EqR, Sudoku-Extreme} & 15k & 70.18 & \textbf{87.62} & 80.78 & 78.38 & $+17.44\ [+16.90, +17.99]$ & $+6.84\ [+6.44, +7.26]$ & $+9.24\ [+8.82, +9.67]$ \\
 & 20k & 76.69 & \textbf{89.46} & 83.48 & 82.67 & $+12.77\ [+12.33, +13.22]$ & $+5.98\ [+5.64, +6.34]$ & $+6.79\ [+6.43, +7.17]$ \\
 & 50k & 90.80 & \textbf{94.54} & 92.74 & 91.11 & $+3.74\ [+3.49, +4.00]$ & $+1.80\ [+1.61, +1.99]$ & $+3.43\ [+3.19, +3.67]$ \\
\midrule
\multirow{3}{*}{\shortstack[l]{EqR, Sudoku-Extreme,\\on evaluation noise}} & 15k & 83.01 & \textbf{89.93} & 83.56 & 85.21 & $+6.92\ [+6.57, +7.28]$ & $+6.37\ [+6.04, +6.71]$ & $+4.72\ [+4.43, +5.02]$ \\
 & 20k & 86.95 & \textbf{92.50} & 87.12 & 88.24 & $+5.55\ [+5.25, +5.87]$ & $+5.38\ [+5.09, +5.68]$ & $+4.26\ [+4.00, +4.53]$ \\
 & 50k & 94.20 & \textbf{96.09} & 93.99 & 94.38 & $+1.89\ [+1.72, +2.06]$ & $+2.10\ [+1.93, +2.28]$ & $+1.71\ [+1.54, +1.87]$ \\
\midrule
\multirow{3}{*}{EBR, Sudoku-Extreme} & 10k & 53.77 & \textbf{74.97} & 54.15 & 56.32 & $+21.20\ [+20.71, +21.69]$ & $+20.81\ [+20.34, +21.30]$ & $+18.64\ [+18.17, +19.12]$ \\
 & 15k & 85.11 & \textbf{94.14} & 84.84 & 85.62 & $+9.04\ [+8.69, +9.40]$ & $+9.31\ [+8.95, +9.67]$ & $+8.52\ [+8.17, +8.87]$ \\
 & 20k & 94.65 & \textbf{97.66} & 94.21 & 94.64 & $+3.01\ [+2.83, +3.20]$ & $+3.45\ [+3.25, +3.66]$ & $+3.02\ [+2.83, +3.20]$ \\
\midrule
\multirow{3}{*}{\shortstack[l]{FPRM, Sudoku-Extreme,\\released run}} & 6.5k & 24.21 & \textbf{41.81} & 25.96 & n/a & $+17.59\ [+17.00, +18.19]$ & $+15.85\ [+15.30, +16.42]$ & n/a \\
 & 19.5k & 71.66 & \textbf{94.98} & 76.99 & n/a & $+23.33\ [+22.58, +24.09]$ & $+17.99\ [+17.32, +18.67]$ & n/a \\
 & 78k & 91.72 & \textbf{99.15} & 95.41 & n/a & $+7.43\ [+6.95, +7.92]$ & $+3.74\ [+3.40, +4.09]$ & n/a \\
\midrule
\multirow{3}{*}{EqR, Maze-Unique} & first & 42.99 & \textbf{63.40} & 47.22 & 45.97 & $+20.41\ [+19.09, +21.72]$ & $+16.18\ [+14.91, +17.47]$ & $+17.43\ [+16.09, +18.72]$ \\
 & second & 74.66 & \textbf{83.47} & 75.85 & 75.10 & $+8.81\ [+7.94, +9.69]$ & $+7.61\ [+6.79, +8.44]$ & $+8.37\ [+7.49, +9.23]$ \\
 & third & 95.74 & \textbf{96.75} & 95.83 & 95.43 & $+1.01\ [+0.56, +1.47]$ & $+0.92\ [+0.49, +1.37]$ & $+1.31\ [+0.84, +1.81]$ \\
\midrule
\multirow{3}{*}{EBR, Maze-Unique} & 5k & 57.43 & \textbf{74.30} & 57.96 & 57.29 & $+16.87\ [+15.54, +18.17]$ & $+16.34\ [+15.03, +17.65]$ & $+17.01\ [+15.68, +18.33]$ \\
 & 7.5k & 93.81 & \textbf{96.28} & 93.79 & 94.00 & $+2.47\ [+2.01, +2.96]$ & $+2.49\ [+2.02, +2.99]$ & $+2.28\ [+1.81, +2.78]$ \\
 & last & 96.89 & \textbf{97.02} & 96.91 & 96.96 & $+0.13\ [-0.09, +0.34]$ & $+0.11\ [-0.10, +0.32]$ & $+0.06\ [-0.17, +0.28]$ \\
\midrule
\multirow{3}{*}{FPRM, Maze-Unique} & 3,255 & 46.20 & \textbf{65.71} & 46.99 & n/a & $+19.51\ [+18.03, +20.98]$ & $+18.71\ [+17.26, +20.18]$ & n/a \\
 & 6,510 & 92.51 & \textbf{98.43} & 92.50 & n/a & $+5.92\ [+4.96, +6.94]$ & $+5.93\ [+4.96, +6.95]$ & n/a \\
 & 9,765 & 98.53 & \textbf{99.00} & 98.52 & n/a & $+0.47\ [+0.20, +0.80]$ & $+0.48\ [+0.21, +0.81]$ & n/a \\
\midrule
\multirow{3}{*}{\shortstack[l]{Transformer,\\logic grid $4 \times 4$}} & 70k & 77.69 & \textbf{80.94} & 78.38 & n/a & $+3.25\ [+2.82, +3.68]$ & $+2.56\ [+2.20, +2.93]$ & n/a \\
 & 75k & 87.77 & \textbf{90.47} & 90.16 & n/a & $+2.70\ [+2.32, +3.08]$ & $+0.30\ [+0.04, +0.56]$ & n/a \\
 & 105k & 94.46 & \textbf{94.98} & 94.95 & n/a & $+0.52\ [+0.33, +0.71]$ & $+0.03\ [-0.11, +0.17]$ & n/a \\
\midrule
\multirow{6}{*}{\shortstack[l]{Transformer,\\logic grid $5 \times 5$}} & 32.5k & 48.54 & \textbf{55.95} & 49.50 & n/a & $+7.41\ [+6.90, +7.93]$ & $+6.45\ [+5.97, +6.95]$ & n/a \\
 & 35k & 57.81 & \textbf{69.72} & 59.51 & n/a & $+11.91\ [+11.32, +12.51]$ & $+10.21\ [+9.65, +10.78]$ & n/a \\
 & 37.5k & 67.11 & \textbf{77.30} & 68.67 & n/a & $+10.19\ [+9.63, +10.75]$ & $+8.63\ [+8.10, +9.17]$ & n/a \\
 & 42.5k & 75.98 & \textbf{85.33} & 76.81 & n/a & $+9.35\ [+8.83, +9.86]$ & $+8.51\ [+8.02, +9.01]$ & n/a \\
 & 57.5k & 85.32 & \textbf{91.55} & 86.59 & n/a & $+6.23\ [+5.79, +6.67]$ & $+4.96\ [+4.57, +5.36]$ & n/a \\
 & 137.5k & 95.42 & \textbf{96.34} & 95.57 & n/a & $+0.92\ [+0.76, +1.08]$ & $+0.76\ [+0.62, +0.91]$ & n/a \\
\midrule
\multirow{5}{*}{\shortstack[l]{Transformer,\\logic grid $6 \times 6$}} & 27.5k & 52.56 & \textbf{56.82} & 52.74 & n/a & $+4.26\ [+3.88, +4.65]$ & $+4.08\ [+3.71, +4.46]$ & n/a \\
 & 32.5k & 69.36 & \textbf{75.89} & 69.97 & n/a & $+6.53\ [+6.09, +6.97]$ & $+5.92\ [+5.50, +6.34]$ & n/a \\
 & 37.5k & 74.72 & \textbf{79.21} & 75.49 & n/a & $+4.49\ [+4.10, +4.88]$ & $+3.73\ [+3.36, +4.09]$ & n/a \\
 & 57.5k & 89.22 & \textbf{90.90} & 89.83 & n/a & $+1.69\ [+1.35, +2.03]$ & $+1.07\ [+0.75, +1.39]$ & n/a \\
 & 142.5k & 97.06 & \textbf{98.12} & 97.12 & n/a & $+1.06\ [+0.89, +1.24]$ & $+0.99\ [+0.83, +1.16]$ & n/a \\
\midrule
\multirow{6}{*}{\shortstack[l]{Transformer,\\logic grid $7 \times 7$}} & 35k & 45.01 & \textbf{51.37} & 45.29 & n/a & $+6.36\ [+5.90, +6.84]$ & $+6.08\ [+5.62, +6.55]$ & n/a \\
 & 40k & 61.21 & \textbf{70.92} & 61.68 & n/a & $+9.71\ [+9.19, +10.24]$ & $+9.24\ [+8.72, +9.75]$ & n/a \\
 & 45k & 63.17 & \textbf{68.47} & 63.28 & n/a & $+5.30\ [+4.91, +5.69]$ & $+5.19\ [+4.81, +5.58]$ & n/a \\
 & 55k & 76.00 & \textbf{83.84} & 76.41 & n/a & $+7.84\ [+7.37, +8.31]$ & $+7.43\ [+6.97, +7.88]$ & n/a \\
 & 70k & 87.88 & \textbf{92.30} & 88.10 & n/a & $+4.42\ [+4.08, +4.77]$ & $+4.20\ [+3.86, +4.54]$ & n/a \\
 & 120k & 94.98 & \textbf{95.69} & 94.99 & n/a & $+0.71\ [+0.54, +0.88]$ & $+0.70\ [+0.53, +0.87]$ & n/a \\
\bottomrule
\end{tabular}}
\end{table*}

\section{Every checkpoint}
\label{app:perckpt}

Table~\ref{tab:perckpt} reports test accuracies for every checkpoint in the main comparison. The paired 95\% interval for push $-$ matched-norm noise lies strictly above zero on 42 of the 45 trained checkpoints, and that for push $-$ RoFB lies strictly above zero on 33 of 36. The remaining three intervals include zero in both comparisons, and none lies below zero. They correspond to the final EBR maze checkpoint of each seed, where push $-$ noise is $+0.26$, $-0.04$, and $+0.10$ points.

\begin{table}[!t]
\centering
\caption{Test accuracy (\%) of every checkpoint in the main comparison, averaged over five inference seeds. Reads and methods follow Table~\ref{tab:main}. For EqR Sudoku, the final column reports the push evaluated with EqR's evaluation noise.}
\label{tab:perckpt}
\footnotesize
\setlength{\tabcolsep}{3pt}
\resizebox{\columnwidth}{!}{%
\begin{tabular}{@{}llcPccc@{}}
\toprule
Seed & Step & Plain & Push & Noise & RoFB & On noise \\
\midrule
\multicolumn{7}{@{}l}{\emph{EqR, Sudoku-Extreme, exact at halting, cap 64}} \\
2077 & 15k & 68.59 & \textbf{87.52} & 77.83 & 76.41 & 89.32 \\
2077 & 20k & 74.86 & \textbf{88.84} & 81.49 & 81.93 & 91.84 \\
2077 & 50k & 90.47 & \textbf{94.00} & 92.48 & 90.79 & 96.45 \\
2177 & 15k & 69.79 & \textbf{87.44} & 82.44 & 78.53 & 89.74 \\
2177 & 20k & 76.40 & \textbf{89.71} & 83.65 & 82.60 & 92.86 \\
2177 & 50k & 90.51 & \textbf{95.08} & 92.71 & 90.83 & 95.64 \\
2277 & 15k & 72.15 & \textbf{87.89} & 82.05 & 80.20 & 90.72 \\
2277 & 20k & 78.81 & \textbf{89.82} & 85.29 & 83.47 & 92.81 \\
2277 & 50k & 91.41 & \textbf{94.54} & 93.04 & 91.71 & 96.17 \\
\midrule
\multicolumn{7}{@{}l}{\emph{EBR, Sudoku-Extreme, exact at loop 64}} \\
2077 & 10k & 47.19 & \textbf{70.64} & 47.68 & 49.94 & \\
2077 & 15k & 89.53 & \textbf{94.81} & 89.06 & 89.50 & \\
2077 & 20k & 96.66 & \textbf{98.27} & 96.37 & 96.64 & \\
2177 & 10k & 65.32 & \textbf{84.18} & 65.46 & 66.54 & \\
2177 & 15k & 91.35 & \textbf{96.75} & 91.05 & 91.39 & \\
2177 & 20k & 96.68 & \textbf{98.20} & 96.24 & 96.69 & \\
2277 & 10k & 48.80 & \textbf{70.08} & 49.32 & 52.49 & \\
2277 & 15k & 74.44 & \textbf{90.87} & 74.40 & 75.98 & \\
2277 & 20k & 90.61 & \textbf{96.51} & 90.01 & 90.60 & \\
\midrule
\multicolumn{7}{@{}l}{\emph{EqR, direction labels, Maze-Unique, exact at halting, cap 64}} \\
0 & 10k & 31.84 & \textbf{72.82} & 41.80 & 38.18 & \\
0 & 15k & 86.84 & \textbf{90.82} & 87.32 & 86.76 & \\
0 & 20k & 95.38 & \textbf{96.30} & 95.16 & 94.82 & \\
1 & 15k & 29.40 & \textbf{37.34} & 30.44 & 31.60 & \\
1 & 20k & 48.08 & \textbf{65.44} & 49.94 & 48.94 & \\
1 & 35k & 95.08 & \textbf{96.12} & 95.24 & 95.08 & \\
2 & 10k & 67.72 & \textbf{80.04} & 69.42 & 68.14 & \\
2 & 15k & 89.06 & \textbf{94.14} & 90.30 & 89.60 & \\
2 & 20k & 96.76 & \textbf{97.82} & 97.08 & 96.40 & \\
\midrule
\multicolumn{7}{@{}l}{\emph{EBR, direction labels, Maze-Unique, exact at loop 16}} \\
2077 & 5k & 68.40 & \textbf{84.74} & 68.92 & 67.74 & \\
2077 & 7.5k & 96.34 & \textbf{98.38} & 95.72 & 96.34 & \\
2077 & 10k & 97.10 & \textbf{97.40} & 97.14 & 97.32 & \\
2177 & 5k & 50.56 & \textbf{69.40} & 51.06 & 50.64 & \\
2177 & 7.5k & 91.40 & \textbf{95.70} & 91.96 & 91.98 & \\
2177 & 12.5k & \textbf{99.02} & 98.96 & 99.00 & 99.00 & \\
2277 & 5k & 53.32 & \textbf{68.76} & 53.90 & 53.50 & \\
2277 & 7.5k & 93.68 & \textbf{94.76} & 93.70 & 93.68 & \\
2277 & 40k & 94.56 & \textbf{94.70} & 94.60 & 94.56 & \\
\midrule
\multicolumn{7}{@{}l}{\emph{FPRM, direction labels, Maze-Unique, exact at halting, cap 1,600 steps}} \\
2077 & 3,255 & 51.30 & \textbf{64.52} & 52.16 & n/a & \\
2077 & 6,510 & 89.44 & \textbf{95.34} & 89.28 & n/a & \\
2077 & 9,765 & 96.40 & \textbf{97.00} & 96.44 & n/a & \\
2177 & 3,255 & 47.34 & \textbf{57.36} & 47.90 & n/a & \\
2177 & 6,510 & 90.94 & \textbf{99.94} & 91.06 & n/a & \\
2177 & 9,765 & 99.80 & \textbf{100.00} & 99.72 & n/a & \\
2277 & 3,255 & 39.96 & \textbf{75.24} & 40.92 & n/a & \\
2277 & 6,510 & 97.14 & \textbf{100.00} & 97.16 & n/a & \\
2277 & 9,765 & 99.40 & \textbf{100.00} & 99.40 & n/a & \\
\bottomrule
\end{tabular}}
\end{table}

\section{Puzzles that plain leaves wrong}
\label{app:hard}

Table~\ref{tab:hard} restricts the paired comparison to attempts that plain leaves wrong, where the push's gains concentrate.

\begin{table*}[t]
\centering
\caption{Paired differences in points on attempts that plain leaves wrong at its read, with 95\% bootstrap intervals. Reads and methods follow Table~\ref{tab:main}. For FPRM Sudoku, the subset consists of attempts that have not halted under plain by solver step 512, where the push begins.}
\label{tab:hard}
\small
\resizebox{0.8\textwidth}{!}{%
\begin{tabular}{@{}lPcc@{}}
\toprule
Model and task & Push $-$ plain & Push $-$ noise & Push $-$ RoFB \\
\midrule
EqR, Sudoku-Extreme & $+59.54\ [+58.70, +60.39]$ & $+24.36\ [+23.42, +25.28]$ & $+28.43\ [+27.50, +29.34]$ \\
EBR, Sudoku-Extreme & $+56.45\ [+55.81, +57.10]$ & $+45.01\ [+44.37, +45.66]$ & $+43.43\ [+42.76, +44.11]$ \\
FPRM, Sudoku-Extreme & $+20.52\ [+19.30, +21.78]$ & $+10.33\ [+9.43, +11.26]$ & n/a \\
EqR route, Maze-Unique & $+26.42\ [+21.24, +31.82]$ & $-1.42\ [-7.75, +5.01]$ & $+19.58\ [+13.96, +25.35]$ \\
EqR direction, Maze-Unique & $+42.48\ [+40.91, +44.04]$ & $+30.46\ [+28.90, +31.98]$ & $+33.72\ [+32.15, +35.32]$ \\
EBR direction, Maze-Unique & $+52.76\ [+51.14, +54.44]$ & $+38.39\ [+36.76, +39.99]$ & $+42.42\ [+40.78, +44.11]$ \\
FPRM direction, Maze-Unique & $+43.72\ [+41.40, +45.97]$ & $+40.37\ [+38.06, +42.59]$ & n/a \\
\bottomrule
\end{tabular}}
\end{table*}

\section{The board at loop 64}
\label{app:board}

EqR's standard evaluation reads the board at a fixed loop rather than at halting. We repeated the searches and tests for EqR using the loop-64 board as both the tuning objective and the evaluation read (Table~\ref{tab:board}). The ranking of methods matches that at halting.

\begin{table}[t]
\centering
\caption{EqR read at loop 64, with every method tuned for this read. Accuracy (\%), pooled across all checkpoints and five inference seeds on NVIDIA H200 GPUs.}
\label{tab:board}
\small
\begin{tabular}{@{}lcPcc@{}}
\toprule
Task & Plain & Push & Noise & RoFB \\
\midrule
EqR, Sudoku-Extreme & 80.37 & \textbf{91.23} & 85.50 & 85.70 \\
EqR, direction, maze & 65.68 & \textbf{73.74} & 67.56 & 66.53 \\
\bottomrule
\end{tabular}
\end{table}

\section{Compute at the read}
\label{app:compute}

Table~\ref{tab:compute} reports the mean number of loops or solver steps executed up to the read in the tests of Table~\ref{tab:main}, pooled across checkpoints and inference seeds. Because each model's halting rule is unchanged, a method that reaches the right board sooner also allows the model to halt sooner. EBR is read at a fixed loop, so every method runs 64 loops on Sudoku and 16 on mazes. Its convergence head, which stops execution at the first loop whose convergence logit is positive, would likewise halt the push earlier than plain, with exact accuracies at that halt of 89.66\% versus 78.42\% on Sudoku and 86.00\% versus 79.86\% on mazes, even though the push was tuned for the fixed read. The push itself adds only a memory update and a single product with the read-out rows per read. In the EqR Sudoku tests, where every method runs for all 64 loops on a single A100 GPU, this overhead adds 0.22\% to wall-clock time (compared with 0.30\% for matched-norm noise and 3.4\% for RoFB).

\paragraph{Restarts at equal compute.} A single pushed attempt also compares favorably against multiple plain restarts (Table~\ref{tab:restarts}). Under restarts, plain runs to its read and, if the answer is wrong, starts anew with the next inference seed, up to five attempts. Selection uses an oracle that stops at the first right answer, providing an upper bound for any label-free selector. On Sudoku-Extreme, a constraint checker achieves this oracle exactly, since any valid grid is the unique solution. Compute is measured as the mean number of loops or solver steps per puzzle, averaged over all 120 orderings of the five inference seeds. One pushed attempt outperforms the best of five plain attempts at every first stage except EBR on mazes, where the best of five costs 2.1 times as much compute and two pushed attempts (89.04\% at 20.1 loops) outperform it. At the push's own compute budget, plain trails everywhere. The narrowest margin occurs on FPRM Maze-Hard, where the push takes 418 solver steps, more than the 345 steps of best-of-five plain, and leads it by only 0.5 points.

\begin{table}[t]
\centering
\caption{One pushed attempt versus plain restarts with an oracle selector at the first training stage of each model (FPRM on Sudoku: the released run). Entries show accuracy (\%) and, in parentheses, mean compute per puzzle up to the read. Test sets, reads, and inference seeds follow Table~\ref{tab:main}.}
\label{tab:restarts}
\small
\setlength{\tabcolsep}{3pt}
\resizebox{\columnwidth}{!}{%
\begin{tabular}{@{}llccc@{}}
\toprule
Model, task & Unit & Push, one attempt & Plain, one attempt & Plain, best of five \\
\midrule
EqR, Sudoku & loops & \textbf{87.62} (16.7) & 70.18 (22.5) & 75.50 (88.9) \\
EBR, Sudoku & loops & \textbf{74.97} (64.0) & 53.77 (64.0) & 65.48 (167.0) \\
FPRM, Sudoku & solver steps & \textbf{99.15} (474) & 91.72 (1,166) & 94.25 (3,491) \\
EqR, direction labels & loops & \textbf{63.40} (27.0) & 42.99 (38.2) & 56.40 (150.3) \\
EBR, direction labels & loops & 74.30 (16.0) & 57.43 (16.0) & \textbf{84.87} (33.4) \\
FPRM, direction labels & solver steps & \textbf{65.71} (832) & 46.20 (747) & 49.80 (2,468) \\
FPRM, Maze-Hard & solver steps & \textbf{73.40} (418) & 70.20 (114) & 72.90 (345) \\
\bottomrule
\end{tabular}}
\end{table}

\begin{table}[t]
\centering
\caption{Mean loops (EqR, EBR) or solver steps (FPRM) executed up to the read for each method. Test sets, checkpoints, and reads follow Table~\ref{tab:main}. EBR rows report loops to its convergence halt, which the paper's fixed read does not use.}
\label{tab:compute}
\small
\setlength{\tabcolsep}{4pt}
\resizebox{\columnwidth}{!}{%
\begin{tabular}{@{}llcPcc@{}}
\toprule
Model, task & Unit & Plain & Push & Noise & RoFB \\
\midrule
EqR, Sudoku & loops & 16.9 & \textbf{13.3} & 14.8 & 15.2 \\
EqR, Sudoku, on evaluation noise & loops & 14.2 & \textbf{13.0} & 14.3 & 14.0 \\
EBR, Sudoku (convergence halt) & loops & 19.2 & \textbf{14.7} & 19.3 & 18.9 \\
FPRM, Sudoku, released & solver steps & 1,166 & \textbf{474} & 1,671 & n/a \\
\midrule
EqR, route labels, released & loops & 12.4 & \textbf{12.1} & 12.2 & 12.4 \\
EqR, direction labels & loops & 21.7 & \textbf{16.5} & 20.7 & 21.3 \\
EBR, direction labels (convergence halt) & loops & 4.5 & \textbf{3.7} & 4.5 & 4.5 \\
FPRM, direction labels & solver steps & 441 & 452 & 477 & n/a \\
FPRM, Maze-Hard & solver steps & 312 & 385 & 396 & n/a \\
\bottomrule
\end{tabular}}
\end{table}

\section{Sensitivity of the margin to the push}
\label{app:sensitivity}
Suppose position $c$ has shown a single token $a$ throughout its entire memory, so that $m_t(c,a) = 1$. Under a linear read-out, the push of Eq.~\eqref{eq:push} lowers the logit of $a$ relative to any other token $a'$ by $\gamma \sqrt{d}\,(W_a - W_{a'})^{\top} \tilde W_a$ before the model's next update. The sensitivity $K$ is this drop per unit $\gamma$, averaged over all ordered pairs of distinct tokens:
\[ K = \frac{\sqrt{d}}{|\mathcal A|\,(|\mathcal A| - 1)} \sum_{a \neq a'} (W_a - W_{a'})^{\top} \tilde W_a , \]
so the position's margin decreases by approximately $\gamma K$. $K$ depends only on the read-out weights, here the exponential moving average (EMA) weights used at evaluation. For EqR on Sudoku-Extreme, $K$ is 78.6 at step 20,000 of seed 2077 (ranging from 78.0 to 79.4 across token pairs), and its mean over the three training seeds is 36.6 at step 2,500, 61.8 at step 5,000, and 80.0 at step 50,000. For EqR on mazes with direction labels at step 10,000 of seed 0, $K$ is 50. Combining these values with the IP in Figure~\ref{fig:teaser}a, EqR on Sudoku has $IP/K = 2.5/36.6 \approx 0.07$ at step 2,500, $8.5/61.8 \approx 0.14$ at step 5,000, and $9.8/78.6 \approx 0.12$ at step 20,000 of seed 2077, even though its AUROC already reaches 0.61 at step 2,500.

\section{Flip rates and the strength of the push}
\label{app:flips}
To examine how push strength affects wrong and right positions, we run the push without the margin threshold, so that every free position receives the same step, at eight strengths from $\gamma = 0.02$ to $1.5$, using the start loop and memory length of its tuned variant (Table~\ref{tab:abl}). We evaluate EqR on Sudoku-Extreme at step 20,000 of seed 2077 and EqR on mazes with direction labels at step 10,000 of seed 0, each on 1,000 validation puzzles unused by any search, with one inference seed. We count free positions on attempts not yet solved at any prior read, from the start loop up to halting. A position is counted as flipped when it shows a different token at the next read, which includes both the push step and the model update in between. Intervals are 95\% bootstrap intervals over puzzles.

\begin{figure*}[t]
\centering
\includegraphics[width=0.92\textwidth]{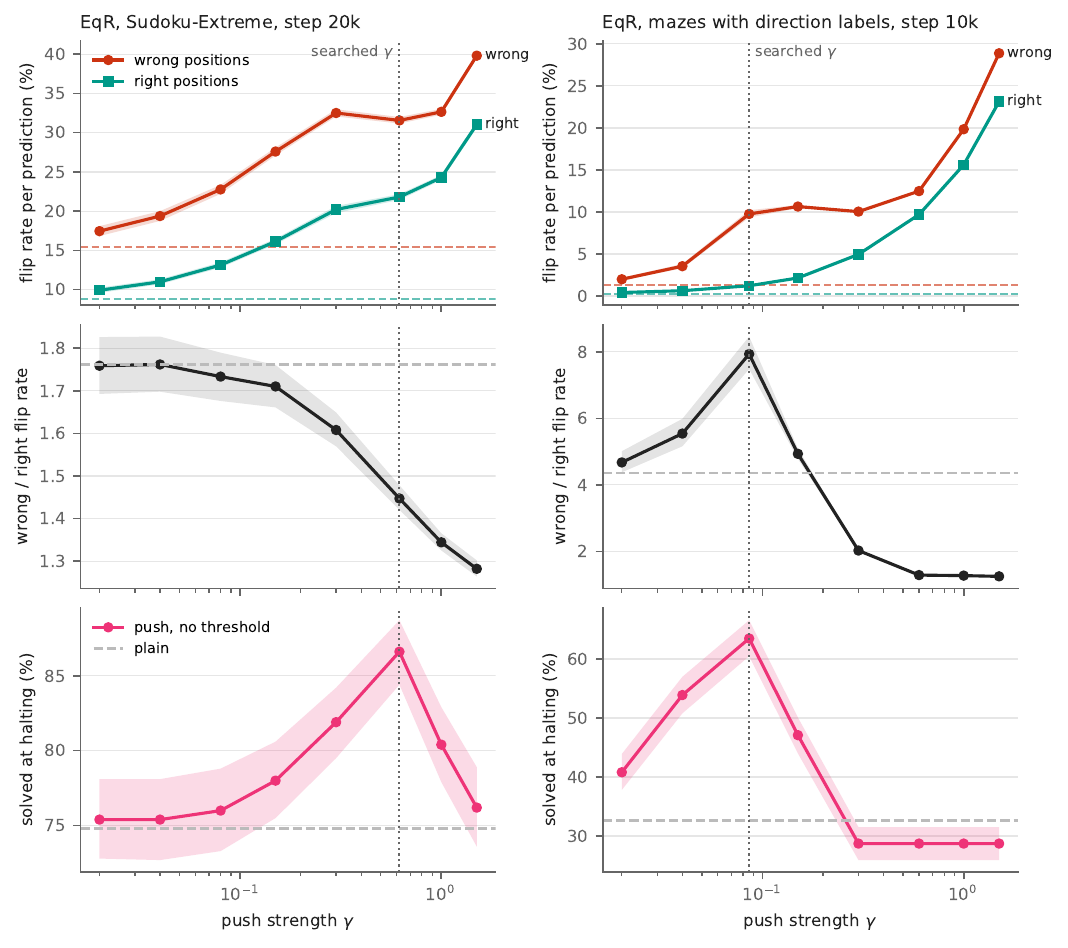}
\caption{\textbf{Push strength flips wrong positions before right ones.} The unthresholded push across eight strengths $\gamma$ on attempts not yet solved (1,000 validation puzzles per model). Top: share of reads on which a wrong or right free position changes token at the next read. Middle: their ratio. Bottom: accuracy at halting. Dashed: plain. Dotted: searched $\gamma$. Shaded bands: 95\% bootstrap intervals over puzzles.}
\label{fig:flips}
\end{figure*}

Wrong positions flip more frequently than right ones at every strength (Figure~\ref{fig:flips}, Table~\ref{tab:flips}). On mazes, the wrong-to-right flip ratio increases from 4.4 under plain to 7.9 at the searched $\gamma = 0.086$, where wrong positions flip on 9.8\% of reads compared with 1.2\% for right positions. Accuracy at halting peaks at the same strength, reaching 63.5\% versus 32.6\% for plain. Stronger pushes begin flipping right positions as well, driving the ratio down toward 1.3 and accuracy down to 28.7\%. On Sudoku, the ratio stands at 1.8 under plain and weak pushes and declines gradually as $\gamma$ increases, reaching 1.45 at the searched $\gamma = 0.62$, where accuracy peaks at 86.6\% versus 74.8\% for plain. In this setting, the search selects a strength that perturbs many positions while wrong positions still flip more often.

Most of this ratio is explained by the margins. If wrong positions flipped at the same rate as right positions with the same margin, so that only their smaller margins separated them, the ratio at the searched strength would be 5.8 on mazes and 1.25 on Sudoku, compared with the measured 7.9 and 1.45 (Table~\ref{tab:flips-split}). On a logarithmic scale, margin differences account for 85\% of the ratio on mazes and 61\% on Sudoku. The remaining factor of 1.15 to 1.4 persists between wrong and right positions of equal margin. Flip rates also fall steeply with the margin expressed in units of the step, $\delta_t(c)/(\gamma K)$. At the searched strength on mazes, positions with margins above $2\gamma K$ flip on 3\% of reads or fewer, compared with 39\% to 49\% below $0.25\,\gamma K$.

\begin{figure*}[t]
\centering
\includegraphics[width=0.92\textwidth]{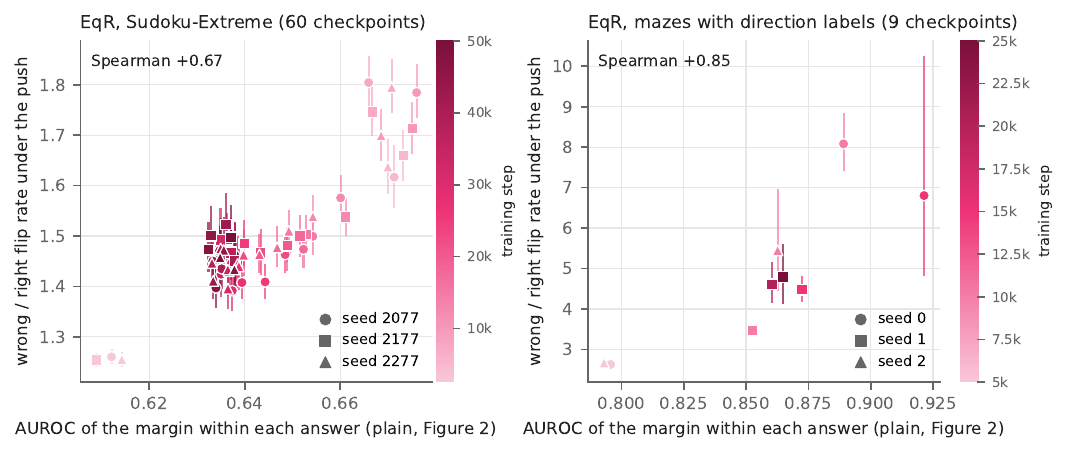}
\caption{\textbf{A higher margin AUROC concentrates the push's flips on wrong positions.} Each point represents a checkpoint, colored by training step, plotting its AUROC from Figure~\ref{fig:teaser} against the wrong-to-right flip ratio of the unthresholded push at a fixed strength (Sudoku $\gamma = 0.62$, mazes $\gamma = 0.086$) on attempts not yet solved (500 validation puzzles per checkpoint). Marker shape denotes training seed, and error bars show 95\% bootstrap intervals over puzzles. For mazes, only the 9 checkpoints where plain solves under 90\% of puzzles are shown.}
\label{fig:flips-training}
\end{figure*}

Over training, the flip ratio tracks the margin AUROC (Figure~\ref{fig:flips-training}). We run plain and the unthresholded push at every saved checkpoint of EqR on Sudoku-Extreme (steps 2,500 to 50,000 across three training seeds) and EqR on mazes with direction labels (all saved checkpoints across three training seeds), holding $\gamma$ fixed at the searched values above, on the first 500 of the same validation puzzles. On Sudoku, the ratio is lowest at step 2,500 (1.25 to 1.26, AUROC 0.61), peaks at steps 5,000 to 10,000 (1.62 to 1.80) alongside the AUROC peak of 0.67, and settles near 1.45 as AUROC settles near 0.64. Across the 60 checkpoints, its rank correlation with AUROC is 0.67 $[0.46, 0.83]$, and that of its margin component is 0.72 $[0.53, 0.85]$ (95\% bootstrap intervals over checkpoints). On mazes, late checkpoints leave too few attempts unsolved when the push starts, so we analyze the 9 checkpoints where plain solves under 90\% of puzzles. There, the ratio climbs from 2.6 at an AUROC of 0.80 to 8.1 at 0.89, with a rank correlation of 0.85 $[0.37, 1.00]$. Because no checkpoint has an AUROC near 0.5, the sweep shows the ratio declining toward 1 as the margin AUROC decreases, without reaching 1.

\begin{table*}[t]
\centering
\caption{Flip rates of wrong and right free positions per read, their ratio, and accuracy at halting for the unthresholded push at each strength $\gamma$ and for plain (attempts not yet solved, 1,000 validation puzzles per model, 95\% bootstrap intervals over puzzles). $K$ is 78.7 on Sudoku and 50.0 on mazes. The searched $\gamma$ is shown in bold.}
\label{tab:flips}
\small
\setlength{\tabcolsep}{4pt}
\begin{tabular}{@{}lrcccc@{}}
\toprule
$\gamma$ & $\gamma K$ & Solved at halting (\%) & Wrong flip (\%) & Right flip (\%) & Wrong / right \\
\midrule
\multicolumn{6}{@{}l}{\emph{EqR, Sudoku-Extreme, step 20k of seed 2077}} \\
Plain & & 74.8 [72.1, 77.5] & 15.4 [14.8, 16.1] & 8.8 [8.4, 9.1] & 1.76 [1.69, 1.84] \\
0.02 & 1.6 & 75.4 [72.8, 78.1] & 17.5 [16.8, 18.1] & 9.9 [9.6, 10.3] & 1.76 [1.69, 1.83] \\
0.04 & 3.1 & 75.4 [72.7, 78.1] & 19.4 [18.7, 20.0] & 11.0 [10.7, 11.3] & 1.76 [1.70, 1.83] \\
0.08 & 6.3 & 76.0 [73.3, 78.8] & 22.8 [22.2, 23.3] & 13.1 [12.8, 13.5] & 1.73 [1.68, 1.79] \\
0.15 & 11.8 & 78.0 [75.5, 80.6] & 27.6 [27.1, 28.1] & 16.1 [15.8, 16.5] & 1.71 [1.66, 1.76] \\
0.3 & 23.6 & 81.9 [79.5, 84.2] & 32.5 [32.1, 33.0] & 20.2 [19.8, 20.7] & 1.61 [1.57, 1.65] \\
\textbf{0.62} & 48.7 & \textbf{86.6} [84.4, 88.7] & 31.6 [31.2, 32.0] & 21.8 [21.4, 22.2] & 1.45 [1.42, 1.48] \\
1.0 & 78.7 & 80.4 [77.9, 82.9] & 32.6 [32.3, 33.0] & 24.3 [24.0, 24.6] & 1.34 [1.33, 1.37] \\
1.5 & 118.0 & 76.2 [73.6, 78.9] & 39.8 [39.5, 40.2] & 31.0 [30.6, 31.5] & 1.28 [1.26, 1.30] \\
\midrule
\multicolumn{6}{@{}l}{\emph{EqR, mazes with direction labels, step 10k of seed 0}} \\
Plain & & 32.6 [29.6, 35.5] & 1.3 [1.2, 1.4] & 0.3 [0.3, 0.3] & 4.36 [4.11, 4.64] \\
0.02 & 1.0 & 40.8 [37.8, 43.9] & 2.0 [1.8, 2.2] & 0.4 [0.4, 0.5] & 4.67 [4.38, 5.01] \\
0.04 & 2.0 & 53.9 [50.8, 57.0] & 3.6 [3.3, 3.8] & 0.6 [0.6, 0.7] & 5.54 [5.16, 5.99] \\
\textbf{0.086} & 4.3 & \textbf{63.5} [60.5, 66.6] & 9.8 [9.3, 10.2] & 1.2 [1.2, 1.3] & \textbf{7.93} [7.48, 8.46] \\
0.15 & 7.5 & 47.1 [44.0, 50.1] & 10.6 [10.5, 10.8] & 2.2 [2.1, 2.2] & 4.93 [4.78, 5.09] \\
0.3 & 15.0 & 28.7 [25.9, 31.5] & 10.0 [10.0, 10.1] & 5.0 [4.9, 5.0] & 2.03 [2.01, 2.05] \\
0.6 & 30.0 & 28.7 [25.9, 31.5] & 12.5 [12.4, 12.5] & 9.7 [9.7, 9.7] & 1.29 [1.28, 1.29] \\
1.0 & 50.0 & 28.7 [25.9, 31.5] & 19.8 [19.8, 19.9] & 15.6 [15.6, 15.6] & 1.27 [1.27, 1.27] \\
1.5 & 74.9 & 28.7 [25.9, 31.5] & 28.9 [28.8, 28.9] & 23.1 [23.1, 23.2] & 1.25 [1.25, 1.25] \\
\bottomrule
\end{tabular}
\end{table*}

\begin{table}[t]
\centering
\caption{Decomposition of the wrong-to-right flip ratio into its margin component and its equal-margin component. Margin part: the ratio expected if wrong positions flipped at the rate of right positions with the same margin (in brackets: with roles swapped). Equal margin: measured ratio divided by the margin part. Share: the margin part's share of the log ratio. Computed in margin bins of width 0.25 using the records of Table~\ref{tab:flips}.}
\label{tab:flips-split}
\small
\setlength{\tabcolsep}{3pt}
\begin{tabular}{@{}lcccc@{}}
\toprule
$\gamma$ & Ratio & Margin part & Equal margin & Share \\
\midrule
\multicolumn{5}{@{}l}{\emph{EqR, Sudoku-Extreme, step 20k}} \\
Plain & 1.76 & 1.59 [1.58] & 1.11 & 82\% \\
0.3 & 1.61 & 1.35 [1.33] & 1.19 & 63\% \\
\textbf{0.62} & 1.45 & 1.25 [1.25] & 1.15 & 61\% \\
1.0 & 1.34 & 1.19 [1.19] & 1.13 & 60\% \\
\midrule
\multicolumn{5}{@{}l}{\emph{EqR, mazes with direction labels, step 10k}} \\
Plain & 4.36 & 4.57 [4.50] & 0.95 & 103\% \\
0.04 & 5.54 & 4.94 [4.86] & 1.12 & 93\% \\
\textbf{0.086} & 7.93 & 5.81 [5.56] & 1.37 & 85\% \\
0.15 & 4.93 & 4.07 [3.93] & 1.21 & 88\% \\
\bottomrule
\end{tabular}
\end{table}

\section{The push and RoFB from the same states}
\label{app:rofb-angle}

We compare the push and RoFB at their selected configurations across three levels: the steps they apply from identical states, the resulting changes at subsequent reads, and the failing attempts they rescue (Table~\ref{tab:rofb-angle}).

\paragraph{Steps.} Plain attempts on validation puzzles are run past the start times of both methods. At every read within a window of loops, we extract from the same state the step the push would add to each cell (Eq.~\eqref{eq:push}), and the feedback that RoFB's next update would add to it, comparing them on cells below the push's threshold on unsolved boards. On EqR Sudoku, the two steps are nearly orthogonal, at 88.8\textdegree{} at step 20,000 and 92.9\textdegree{} at step 50,000. The push moves a cell exclusively within the span of the centered read-out rows (of dimension $|\mathcal A| - 1$), whereas RoFB places only about 2\% of its squared step length in that span, close to the 1.6\% expected for a random direction. On EqR with direction labels and on EBR, the two steps are partly opposed, at 102\textdegree{} and 111\textdegree{}. RoFB's fraction inside the read-out span matches a random direction on EqR with direction labels and reaches a quarter of its step on EBR, and it points toward the tokens the cell has shown, while the push points away from them.

\paragraph{Changes in subsequent reads.} On EqR Sudoku and EqR with direction labels, four copies of an attempt branch from the same state using identical noise draws: one left unperturbed, one receiving the push step, one receiving RoFB's feedback on the next update, and one receiving the push step rotated into a random direction of equal norm. For each cell, we compare each branch's change in centered answer logits relative to the unperturbed branch. Because any perturbation induces a shared response component, we compare the cosine similarity between the push and RoFB against that between the push and the random step. At the next read, the push's effect is less aligned with RoFB than with the random step on every model, whether branching from plain attempts or from attempts steered by the push or by RoFB. Three reads later, the two cosines are within 0.05 of each other or lower for RoFB, so by then the push's effect is no closer to RoFB's than to a random step's. EBR executes inside its authors' rollout, which cannot be forked between reads, so we compare only its steps.

\paragraph{Rescued attempts.} Among test attempts that plain fails, the push and RoFB rescue the same attempts with an odds ratio of 1.5 to 3.7 (Table~\ref{tab:rofb-angle}). Any two perturbations overlap in rescues through the difficulty of the failures, and the two matched-norm noise ablations have an odds ratio of 4.9 to 10.9 on the same failures. The push and RoFB therefore rescue largely distinct sets of failures. On the released EqR checkpoint with route labels (424 failures), the two odds ratios do not differ.

\begin{table}[t]
\centering
\caption{Comparison of the push and RoFB at their selected configurations. Top: cells below the push's threshold on unsolved boards, sampled from plain attempts on validation puzzles (EqR Sudoku: 256 puzzles, loops 16--31 at step 20,000 and 27--42 at step 50,000; EqR on direction labels: 300 mazes, loops 16--31; EBR: 256 puzzles, loops 36--51). Columns report the angle between the two steps, RoFB's share of squared step length within the read-out span (random-direction expectation in parentheses), and the cosine similarity of changes in centered answer logits at the next read and three reads later, for the push with RoFB and for the push with a norm-matched random step. Bottom: odds ratio of joint rescue among attempts that plain gets wrong, pooled across all checkpoints of the final tests.}
\label{tab:rofb-angle}
\small
\setlength{\tabcolsep}{3pt}
\resizebox{\columnwidth}{!}{%
\begin{tabular}{@{}lcccc@{}}
\toprule
Model, checkpoint & Angle & In span (\%) & Next read & Three reads \\
 & & & RoFB / random & RoFB / random \\
\midrule
EqR, Sudoku, 20k & 88.8\textdegree & 2.0 (1.6) & $+0.13$ / $+0.16$ & $+0.29$ / $+0.28$ \\
EqR, Sudoku, 50k & 92.9\textdegree & 2.8 (1.6) & $-0.04$ / $+0.21$ & $+0.12$ / $+0.28$ \\
EqR, direction labels, 10k & 101.7\textdegree & 7.1 (7.1) & $-0.20$ / $+0.03$ & $+0.12$ / $+0.11$ \\
EBR, Sudoku, 10k & 110.8\textdegree & 26.7 (3.1) & -- & -- \\
\midrule
Rescued attempts & \multicolumn{2}{c}{Push and RoFB} & \multicolumn{2}{c}{Two noise arms} \\
\midrule
EqR, Sudoku & \multicolumn{2}{c}{2.25} & \multicolumn{2}{c}{7.27} \\
EqR, Sudoku, on evaluation noise & \multicolumn{2}{c}{2.38} & \multicolumn{2}{c}{4.91} \\
EqR, direction labels & \multicolumn{2}{c}{3.68} & \multicolumn{2}{c}{10.88} \\
EBR, Sudoku & \multicolumn{2}{c}{2.49} & \multicolumn{2}{c}{10.55} \\
EBR, direction labels & \multicolumn{2}{c}{1.46} & \multicolumn{2}{c}{8.96} \\
EqR, route labels, released & \multicolumn{2}{c}{3.83} & \multicolumn{2}{c}{3.54} \\
\bottomrule
\end{tabular}}
\end{table}

\section{Lyapunov exponents}
\label{app:exponents}

Small perturbations to the initial state grow or shrink at rates governed by the Lyapunov exponents $\lambda_1 \ge \lambda_2 \ge \cdots$. Over $n$ steps, where a step is one network call (EqR, EBR) or one solver step (FPRM), these rates are given by the finite-time exponents
\[ \lambda_i^{(n)}(s_0) = \frac{1}{n} \log \sigma_i(J_n), \]
where $\sigma_i$ is the $i$-th singular value of the $n$-step Jacobian $J_n = J_{n-1} \cdots J_0$, where $J_k$ is the Jacobian of the $k$-th step along the trajectory from $s_0$. We call the dynamics \emph{chaotic} when trajectories remain bounded and $\lambda_1 > 0$, so that nearby trajectories separate exponentially within a bounded region \citep{ott2002chaos}. A negative $\lambda_1$ indicates that nearby trajectories converge, as occurs near a stable fixed point. We measure finite-time exponents only, and interpret a positive $\lambda_1^{(n)}$ as finite-time stretching, which can arise from both chaos and transient growth near a stable state.

Table~\ref{tab:exp-all} reports finite-time Lyapunov exponents by training stage. Each entry averages five inference seeds, each evaluated on its own block of 1,000 validation puzzles, the same blocks on which Figure~\ref{fig:teaser} measures the AUROC. For a model with multiple latents, the \textit{conditional exponent} of latent $z_i$ is its leading exponent when only $z_i$ is perturbed while every update of $z_i$ reads the remaining latents from the unperturbed trajectory \citep{pecora1990synchronization,rulkov1995generalized,kocarev1996generalized}. For EqR, we write $\lambda_{L\mid H}$ and $\lambda_{H\mid L}$, and use $\Delta_\lambda = \lambda_1 - \max(\lambda_{L\mid H}, \lambda_{H\mid L})$ to compare joint stretching against that of either latent alone. In the long-time limit, $\lambda_1$ equals the larger conditional exponent whenever coupling is at most unidirectional. Over finite horizons, however, transient growth can still yield a positive $\Delta_\lambda$, so we treat $\Delta_\lambda$ purely as a descriptive quantity. On mazes and at EqR Sudoku step 50,000, both conditional exponents lie below the joint exponent. On mazes, both conditional exponents are negative while the joint exponent is positive ($\Delta_\lambda = +0.10$ on route labels and $+0.09$ at the first stage on direction labels). We interpret this on mazes as stretching that emerges only when both latents evolve together, rather than as evidence that coupling induces chaos. At EqR Sudoku steps 15,000 and 20,000, the conditional exponent of $z_H$ exceeds the joint exponent ($+0.229$ versus $+0.030$, and $+0.090$ versus $+0.046$), so joint stretching does not exceed that of $z_H$ alone. FPRM attempts contract on mazes at every checkpoint.

\paragraph{Estimator.} We track each attempt alongside twin trajectories. Each twin starts at a relative distance $\epsilon = 10^{-4}$ from the reference attempt in a random Gaussian direction, undergoes every network call (EqR, EBR) or solver step (FPRM) using the same model noise as the attempt, and is rescaled back to relative distance $\epsilon$ along its separation direction after each call. Let $g_t$ denote the log growth of the separation over one call. The joint twin perturbs the full state. The conditional twin of $z_L$ perturbs only $z_L$ and reads $z_H$ from the reference attempt at every $z_L$ call, while the conditional twin of $z_H$ reverses these roles. Each attempt contributes its mean $g_t$ over a window of $n$ calls starting 9 reads (3 loops) into the attempt (for FPRM, the matching number of solver steps as EqR on the same task) and ending before the read at which it is first solved. Attempts that do not span the window are excluded. The window length $n$ is the largest power-of-two multiple of the model's period that retains enough unsolved attempts across every record of that model, held constant across all checkpoints of a model. ``After solve'' reports the joint $g_t$ after the first solve. Twin trajectories run in float32 with deterministic operations.

\begin{table}[H]
\centering
\caption{Leading finite-time exponent of unsolved attempts (Joint), conditional exponents of EqR, and joint exponent after the first solve, per network call (EqR, EBR) or solver step (FPRM), averaged over training seeds per stage. Solved = share solved by the end of the window. EqR on direction labels and EBR were measured in float32, whereas their tests ran in bfloat16.}
\label{tab:exp-all}
\small
\setlength{\tabcolsep}{3pt}
\resizebox{\columnwidth}{!}{%
\begin{tabular}{@{}llccccc@{}}
\toprule
Model, task & Stage & Solved (\%) & Joint & $\lambda_{L\mid H}$ & $\lambda_{H\mid L}$ & After solve \\
\midrule
EqR, Sudoku & 15k & 70.5 & $+0.030$ & $-0.052$ & $+0.229$ & $-0.093$ \\
 & 20k & 77.2 & $+0.046$ & $-0.032$ & $+0.090$ & $-0.102$ \\
 & 50k & 92.8 & $+0.095$ & $+0.033$ & $-0.231$ & $-0.062$ \\
EqR, route labels & released & 94.4 & $+0.060$ & $-0.037$ & $-0.543$ & $-0.055$ \\
EqR, direction labels & first & 47.6 & $+0.010$ & $-0.081$ & $-0.366$ & $-0.035$ \\
 & second & 79.4 & $+0.025$ & $-0.097$ & $-0.307$ & $-0.034$ \\
 & third & 97.8 & $+0.038$ & $-0.087$ & $-0.372$ & $-0.058$ \\
EBR, Sudoku & first & 54.8 & $+0.049$ & & & $-0.044$ \\
 & second & 85.5 & $+0.113$ & & & $-0.091$ \\
 & third & 94.7 & $+0.146$ & & & $-0.122$ \\
EBR, direction labels & first & 62.7 & $+0.044$ & & & $-0.010$ \\
 & second & 94.0 & $+0.046$ & & & $-0.036$ \\
 & third & 98.8 & $+0.059$ & & & $+0.007$ \\
FPRM, Sudoku & released & 92.4 & $+0.018$ & & & $-0.115$ \\
FPRM, direction labels & first & 50.8 & $-0.019$ & & & $-0.044$ \\
 & second & 94.4 & $-0.004$ & & & $-0.191$ \\
FPRM, Maze-Hard & 6,510 & 70.6 & $-0.097$ & & & $-0.243$ \\
 & 13,020 & 81.2 & $-0.038$ & & & $-0.161$ \\
 & 78,120 & 86.4 & $-0.026$ & & & $-0.089$ \\
\bottomrule
\end{tabular}}
\end{table}

\section{Escape rates}
\label{app:escape}

We estimate the escape rate $\kappa$ of Section~\ref{sec:prelim} over loops $t_1$ to $t_2$ as \[ \hat\kappa = -\frac{1}{t_2 - t_1} \log \frac{S(t_2)}{S(t_1)}. \] Table~\ref{tab:dyn} summarizes the Lyapunov exponents and escape shares at the first training stage of each model, scoring every method on the attempts that plain leaves unsolved. Table~\ref{tab:escape} reports each method's escape share on its own unsolved attempts together with escape-rate differences and confidence intervals across all checkpoints.

\begin{table}[H]
\centering
\caption{\textbf{Failing attempts do not escape, and the push frees them.} Lyapunov exponents of plain attempts while unsolved and after their first solve at the first training stage (FPRM on Sudoku: the released run), with 95\% intervals for the unsolved exponents, together with the share of attempts left unsolved by plain at the start of the escape window that each method solves by the window's end at the same stage. Noise is the direction ablation of Figure~\ref{fig:main} (Appendices~\ref{app:exponents} and~\ref{app:escape}). Because the push starts before the window opens, its share includes attempts solved beforehand (Table~\ref{tab:escape-split}).}
\label{tab:dyn}
\small
\setlength{\tabcolsep}{3pt}
\resizebox{\columnwidth}{!}{%
\begin{tabular}{@{}lcccPcc@{}}
\toprule
 & \multicolumn{2}{c}{Exponent} & \multicolumn{4}{c}{Escaped (\%)} \\
\cmidrule(lr){2-3}\cmidrule(l){4-7}
Model, task & Unsolved & After solve & Plain & Push & Noise & RoFB \\
\midrule
EqR, Sudoku & $+0.030$ {\scriptsize [+0.027, +0.033]} & $-0.093$ & 21.4 & \textbf{69.7} & 50.2 & 44.2 \\
EBR, Sudoku & $+0.049$ {\scriptsize [+0.032, +0.070]} & $-0.044$ & 21.0 & \textbf{60.5} & 22.7 & 25.7 \\
FPRM, Sudoku & $+0.017$ {\scriptsize [+0.017, +0.018]} & $-0.115$ & 65.3 & \textbf{96.4} & 80.7 & n/a \\
EqR, direction labels, maze & $+0.010$ {\scriptsize [$-$0.004, +0.024]} & $-0.035$ & 25.5 & \textbf{68.9} & 35.2 & 31.7 \\
EBR, direction labels, maze & $+0.044$ {\scriptsize [+0.023, +0.069]} & $-0.010$ & 11.7 & \textbf{62.7} & 17.3 & 11.7 \\
FPRM, direction labels, maze & $-0.019$ {\scriptsize [$-$0.029, $-$0.012]} & $-0.044$ & 5.2 & \textbf{66.6} & 10.1 & n/a \\
\bottomrule
\end{tabular}}
\end{table}

\begin{table*}[t]
\centering
\caption{First-stage escape shares and all-checkpoint escape rates. Escaped = share (\%) of each method's own attempts unsolved at the start of the window that are solved by its end, evaluated at the first checkpoint of each seed or the released checkpoint (whereas Table~\ref{tab:dyn} scores every method on the attempts plain leaves unsolved). The last two columns report $\hat\kappa\,(t_2 - t_1)$ for the push minus that of plain or matched-norm noise across all checkpoints, with 95\% bootstrap intervals over puzzles. Test sets and reads follow Table~\ref{tab:main}.}
\label{tab:escape}
\small
\setlength{\tabcolsep}{3pt}
\resizebox{0.9\textwidth}{!}{%
\begin{tabular}{@{}llcPccPc@{}}
\toprule
Model, task & Window & Plain & Push & Noise & RoFB & Push $-$ plain & Push $-$ noise \\
\midrule
EqR, Sudoku & loops 9--64 & 21.4 & \textbf{69.8} & 49.6 & 44.2 & $+0.895\ [+0.872, +0.918]$ & $+0.499\ [+0.477, +0.521]$ \\
EBR, Sudoku & loops 9--64 & 21.0 & \textbf{57.5} & 21.9 & 25.7 & $+0.711\ [+0.697, +0.726]$ & $+0.714\ [+0.700, +0.728]$ \\
FPRM, Sudoku & steps 200--35,000 & 65.3 & \textbf{96.4} & 80.7 & n/a & $+2.28\ [+2.13, +2.43]$ & $+1.68\ [+1.55, +1.84]$ \\
EqR, route labels & loops 9--64 & 82.5 & \textbf{88.5} & 88.1 & 83.1 & $+0.42\ [+0.30, +0.55]$ & $+0.03\ [-0.11, +0.17]$ \\
EqR, direction labels & loops 9--64 & 25.5 & \textbf{68.7} & 34.8 & 31.7 & $+0.842\ [+0.799, +0.885]$ & $+0.725\ [+0.684, +0.767]$ \\
EBR, direction labels & loops 9--16 & 11.7 & \textbf{23.0} & 11.7 & 11.5 & $+0.145\ [+0.125, +0.165]$ & $+0.144\ [+0.124, +0.163]$ \\
FPRM, direction labels & steps 200--1,600 & 5.2 & \textbf{58.2} & 7.2 & n/a & $+0.822\ [+0.764, +0.884]$ & $+0.800\ [+0.742, +0.861]$ \\
FPRM, Maze-Hard & steps 200--1,600 & 0.1 & \textbf{8.3} & 0.5 & n/a & $+0.046\ [+0.029, +0.065]$ & $+0.043\ [+0.027, +0.063]$ \\
\bottomrule
\end{tabular}}
\end{table*}

\paragraph{When the push solves.} Because the push starts before the escape window on most checkpoints (EqR at loop 3 or 4, EBR at loop 1 to 3), Table~\ref{tab:dyn} also credits it with attempts solved before the window opens. Table~\ref{tab:escape-split} decomposes its share of plain's unsolved attempts into those solved before $t_1$ and those solved within the window, and also reports the share each method solves among attempts that it, too, still leaves unsolved at $t_1$. On Sudoku and on EqR and FPRM mazes, most of the gain arises inside the window, and the push solves 54\% to 96\% of the attempts still unsolved under it at $t_1$, versus 6\% to 81\% for matched-norm noise. On EBR mazes, 52.3 of the push's 62.7 points occur before the window opens. Among attempts still unsolved under the push at loop 9, it solves 21.9\%, close to its 23.0\% share in Table~\ref{tab:escape}. FPRM on Maze-Hard behaves similarly.

\begin{table}[t]
\centering
\caption{Share (\%) of attempts left unsolved by plain at $t_1$ that each method solves, split by when the push first shows the right board, at the first stage of each model (FPRM on Sudoku: the released run). ``Before $t_1$'' and ``In window'' sum to the push's share in Table~\ref{tab:dyn}. ``Still unsolved at $t_1$'' reports the share solved by $t_2$ among attempts that the respective method also leaves unsolved at $t_1$.}
\label{tab:escape-split}
\small
\setlength{\tabcolsep}{3pt}
\resizebox{\columnwidth}{!}{%
\begin{tabular}{@{}lccccc@{}}
\toprule
 & & \multicolumn{2}{c}{Push} & \multicolumn{2}{c}{Still unsolved at $t_1$} \\
\cmidrule(lr){3-4}\cmidrule(l){5-6}
Model, task & Plain & Before $t_1$ & In window & Push & Noise \\
\midrule
EqR, Sudoku & 21.4 & 5.7 & 64.0 & 67.8 & 48.0 \\
EBR, Sudoku & 21.0 & 12.3 & 48.2 & 54.9 & 19.7 \\
FPRM, Sudoku & 65.3 & 0.0 & 96.4 & 96.4 & 80.7 \\
EqR, direction labels & 25.5 & 7.7 & 61.2 & 66.3 & 33.5 \\
EBR, direction labels & 11.7 & 52.3 & 10.5 & 21.9 & 9.8 \\
FPRM, direction labels & 5.2 & 27.4 & 39.3 & 54.1 & 6.0 \\
FPRM, Maze-Hard & 0.1 & 24.2 & 2.1 & 2.8 & 0.3 \\
\bottomrule
\end{tabular}}
\end{table}

\section{Ablations}
\label{app:abl}
Table~\ref{tab:abl} removes one component of the push at a time on early checkpoints where the push's gains are largest: EqR on Sudoku-Extreme at step 20,000 of seed 2077, EqR on direction labels at step 10,000 of seed 0, and FPRM on direction labels at step 3,255 of seed 2277. Every variant is evaluated on the test set of Table~\ref{tab:main} using the same five inference seeds, pairing comparisons attempt by attempt. Without memory ($M = 1$) and without the threshold (moving every free position), the push is re-tuned using the same budget and validation puzzles as its original search. Random token, random gate, and span noise retain the push's hyperparameters. Random token moves each selected position by the push's norm along $-\tilde W_a$ for an answer token $a$ drawn uniformly at random, resampled for each position and read. Random gate moves as many positions as the push on each board at each read, sampling them uniformly among free positions and applying the push's own step to each. It keeps the number of pushed positions but not their selection by margin. Span noise moves each selected position by the push's norm along a direction drawn uniformly within the span of the centered read-out rows, matching the push's projection onto the logits.

\begin{table*}[t]
\centering
\caption{\textbf{Every component of the push matters.} Test accuracy (\%) on the splits of Table~\ref{tab:main} across five inference seeds for one checkpoint per model, alongside push $-$ variant in points with 95\% bootstrap intervals over puzzles. EqR is read at halting (cap of 64 loops) and FPRM at halting (cap of 1,600 solver steps). ``No memory'' and ``No threshold'' are re-tuned. All other variants retain the push's hyperparameters.}
\label{tab:abl}
\small
\setlength{\tabcolsep}{4pt}
{%
\begin{tabular}{@{}lcccccc@{}}
\toprule
 & \multicolumn{2}{c}{EqR, Sudoku, 20k} & \multicolumn{2}{c}{EqR, mazes, 10k} & \multicolumn{2}{c}{FPRM, mazes, 3,255} \\
\cmidrule(lr){2-3}\cmidrule(lr){4-5}\cmidrule(l){6-7}
Variant & Acc. & Push $-$ variant & Acc. & Push $-$ variant & Acc. & Push $-$ variant \\
\midrule
Plain & 74.86 & $+13.98\ [+13.41, +14.55]$ & 31.84 & $+40.98\ [+38.28, +43.70]$ & 39.96 & $+35.28\ [+32.50, +38.02]$ \\
\pushrow Push & \textbf{88.84} & & \textbf{72.82} & & \textbf{75.24} & \\
No memory ($M = 1$) & 79.42 & $+9.43\ [+8.94, +9.92]$ & 59.16 & $+13.66\ [+11.64, +15.72]$ & 60.32 & $+14.92\ [+12.72, +17.12]$ \\
No threshold & 85.69 & $+3.15\ [+2.79, +3.51]$ & 64.64 & $+8.18\ [+6.18, +10.20]$ & 63.38 & $+11.86\ [+9.72, +13.94]$ \\
Random token & 79.56 & $+9.29\ [+8.80, +9.78]$ & 49.66 & $+23.16\ [+20.66, +25.70]$ & 45.32 & $+29.92\ [+27.32, +32.54]$ \\
Random gate & 88.38 & $+0.46\ [+0.15, +0.77]$ & 59.06 & $+13.76\ [+11.36, +16.12]$ & 59.24 & $+16.00\ [+13.98, +18.00]$ \\
Span noise & 79.89 & $+8.95\ [+8.44, +9.45]$ & 50.06 & $+22.76\ [+20.18, +25.32]$ & 45.56 & $+29.68\ [+27.12, +32.32]$ \\
Matched-norm noise & 81.49 & $+7.35\ [+6.87, +7.84]$ & 41.80 & $+31.02\ [+28.36, +33.66]$ & 40.92 & $+34.32\ [+31.62, +37.08]$ \\
\bottomrule
\end{tabular}}
\end{table*}

\paragraph{The threshold on Sudoku.} Table~\ref{tab:abl-threshold} compares the push below the threshold with the push on every blank cell on the Sudoku models we tested. On EqR, a separate test pushed every blank cell, with its own search and three of the five inference seeds. Pooled over the nine checkpoints, it trails the push below the threshold by 1.6 points, and by 1.0 points on EqR's evaluation noise. On FPRM, the push on every blank cell keeps the searched hyperparameters. At steps 6,510 and 19,530 it falls far below plain. On the released checkpoint it reaches 97.47\% against 99.15\% below the threshold, a gap of 1.67 points $[1.46, 1.90]$, and 873 of its attempts show the right board at some step before halting on a wrong one, compared with only one attempt under the threshold. A smaller strength does not rescue FPRM without the threshold. At step 19,530, the push without threshold at eleven strengths, on 1,000 validation puzzles with one inference seed, gains at most 1.5 points $[0.0, 3.0]$ over plain (69.3\%). The same sweep on EBR at step 10,000 of seed 2077 gains up to 24.6 points $[21.5, 27.7]$ over plain (44.5\%), close to the 23.45 points of the push below the threshold on the test puzzles. On EqR at step 15,000 of seed 2077, a grid over the threshold, on 2,000 validation puzzles with EqR's evaluation noise, gives 87.90\% at halting at the chosen threshold and 85.70\% on every blank cell. For the board at loop 64 the gap is 88.15\% against 64.70\%, because pushing every blank cell moves solved boards off their solution before loop 64. Finally, at FPRM step 19,530, moving as many positions as the push, chosen at random, reaches 89.80\% on the first 2,000 test puzzles with one inference seed, against 94.20\% for the push and 71.15\% for plain. Choosing the positions by margin thus adds 4.40 points $[3.15, 5.65]$.

\begin{table*}[t]
\centering
\caption{\textbf{The threshold on Sudoku.} Test accuracy (\%) of plain, of the push below the threshold and of the push on every blank cell, read as in Table~\ref{tab:main}. EqR: the nine checkpoints pooled. The push below the threshold is that of Table~\ref{tab:main} (five inference seeds), and the push on every blank cell comes from a separate test with its own search (three of the five seeds), so the two are not paired attempt by attempt. On evaluation noise, plain also carries EqR's evaluation noise. FPRM: the released run, with the push on every blank cell at the searched hyperparameters, paired attempt by attempt with the push below the threshold (five inference seeds).}
\label{tab:abl-threshold}
\small
\setlength{\tabcolsep}{4pt}
{%
\begin{tabular}{@{}lccccc@{}}
\toprule
 & \multicolumn{2}{c}{EqR, Sudoku, nine checkpoints pooled} & \multicolumn{3}{c}{FPRM, Sudoku, released run} \\
\cmidrule(lr){2-3}\cmidrule(l){4-6}
Variant & Alone & On evaluation noise & 6,510 & 19,530 & 78,120 \\
\midrule
Plain & 79.22 & 88.05 & 24.21 & 71.66 & 91.72 \\
\pushrow Push below the threshold & \textbf{90.54} & \textbf{92.84} & \textbf{41.81} & \textbf{94.98} & \textbf{99.15} \\
Push on every blank cell & 88.92 & 91.83 & 12.62 & 11.87 & 97.47 \\
\bottomrule
\end{tabular}}
\end{table*}

\subsection{Tuned noise}
\label{app:tuned-noise}
Matched-norm noise inherits hyperparameters selected for the push. To evaluate noise at its strongest, we tune it independently using the push's search space, threshold table, validation puzzles, chunks, seeds, and 60-trial budget, enqueuing the push's selected hyperparameters among the initial trials (Appendix~\ref{app:settings}). We run this tuning on the Sudoku-Extreme checkpoint where the push gains the most for each model: EqR at step 15,000 of seed 2077, EBR at step 10,000 of seed 2077, and FPRM at step 19,530 of the released run. Each test evaluates plain, the push (at its selected hyperparameters), and tuned noise on the 10,000 test puzzles with one inference seed, the first of the five used in the main tests, on a single NVIDIA RTX A6000 GPU. Plain and push accuracies differ from Tables~\ref{tab:main} and~\ref{tab:perckpt} by at most 0.33 points. On Maze-Unique with direction labels, we apply the same procedure at EqR step 10,000 of seed 0, EBR step 5,000 of seed 2177, and FPRM step 3,255 of seed 2277, using the push's search budget and validation mazes, and test on the 1,000 test mazes across all five inference seeds on the same RTX A6000. There, plain and push accuracies differ from Table~\ref{tab:perckpt} by at most 0.1 points on EqR and FPRM and by 1.1 points on EBR.

Tuned noise outperforms matched-norm noise on every model, yet the push remains ahead on all six checkpoints (Table~\ref{tab:tuned-noise}). Tuned noise captures 58\% of the push's gain on EqR, 9\% on EBR, and 56\% on FPRM on Sudoku, and 60\%, 54\%, and 17\% on mazes. On FPRM mazes, tuned noise perturbs 43\% of free positions at each step of its window, compared with 0.3\% for the push. On EqR Sudoku, a 30-trial search picks a setting that adds 12.23 points on the test set, still trailing the push by 6.89 points $[6.11, 7.67]$. On FPRM Sudoku, tuned noise perturbs 80\% of free positions per step in its window versus 2\% for the push, and its attempts halt after an average of 3,280 solver steps, compared with 468 for the push and 409 for plain. On EqR Sudoku, it halts after 20.0 loops on average, versus 17.0 for the push and 23.6 for plain.

\begin{table}[t]
\centering
\caption{\textbf{Tuned noise trails the push.} Noise tuned independently with the push's search space, budget, and validation puzzles at the Sudoku-Extreme and Maze-Unique checkpoints where the push achieves its largest gain per model. Accuracy (\%) on the 10,000 test puzzles (one inference seed) and 1,000 test mazes (five inference seeds), with paired differences in points and 95\% bootstrap intervals over puzzles or mazes. Reads follow Table~\ref{tab:main}.}
\label{tab:tuned-noise}
\small
\setlength{\tabcolsep}{3pt}
\resizebox{\columnwidth}{!}{%
\begin{tabular}{@{}lcPcccc@{}}
\toprule
Model, step & Plain & Push & Tuned noise & Push $-$ plain & Tuned noise $-$ plain & Push $-$ tuned noise \\
\midrule
\multicolumn{7}{@{}l}{\emph{Sudoku-Extreme}} \\
EqR, 15k & 68.57 & \textbf{87.69} & 79.59 & $+19.12\ [+18.28, +19.98]$ & $+11.02\ [+10.30, +11.74]$ & $+8.10\ [+7.33, +8.87]$ \\
EBR, 10k & 47.12 & \textbf{70.49} & 49.34 & $+23.37\ [+22.47, +24.27]$ & $+2.22\ [+1.75, +2.69]$ & $+21.15\ [+20.27, +22.03]$ \\
FPRM, 19,530 & 71.65 & \textbf{95.31} & 84.92 & $+23.66\ [+22.84, +24.52]$ & $+13.27\ [+12.60, +13.95]$ & $+10.39\ [+9.74, +11.03]$ \\
\midrule
\multicolumn{7}{@{}l}{\emph{Maze-Unique, direction labels}} \\
EqR, 10k & 31.92 & \textbf{72.88} & 56.66 & $+40.96\ [+38.18, +43.68]$ & $+24.74\ [+22.50, +26.94]$ & $+16.22\ [+13.88, +18.48]$ \\
EBR, 5k & 49.46 & \textbf{68.76} & 59.94 & $+19.30\ [+17.06, +21.46]$ & $+10.48\ [+9.18, +11.80]$ & $+8.82\ [+6.76, +10.84]$ \\
FPRM, 3,255 & 39.96 & \textbf{75.26} & 45.84 & $+35.30\ [+32.52, +38.14]$ & $+5.88\ [+3.92, +7.82]$ & $+29.42\ [+26.82, +32.04]$ \\
\bottomrule
\end{tabular}}
\end{table}

\section{Default hyperparameters}
\label{app:defaults}

Of the push's hyperparameters, only $\gamma$ needs to change between tasks. For every push search in Table~\ref{tab:main}, we logged all trials, about 60 per checkpoint, along with their hyperparameters and validation accuracy. Expressed in units shared across models, three hyperparameters have wide plateaus (Table~\ref{tab:defaults}). Here $\gamma$ is the step size as a fraction of a position's norm, $u$ is the quantile defining $T$, $M$ counts reads, and the start is expressed as a fraction of the loop or step cap. The share of the searched gain achieved by a trial varies little for start fractions up to roughly one-third of the attempt, memory lengths above roughly 12 reads, and quantiles $u$ above roughly 0.02 (except on FPRM mazes). The strength $\gamma$ differs across tasks by roughly a factor of ten, while staying consistent within a task (for EqR on Sudoku, 0.95 to 1.40 across nine checkpoints). For a new checkpoint, we therefore recommend $u = 0.15$, $M = 24$ reads, a start at 5\% of plain's attempt length, and $\gamma$ chosen from a sweep over $\{0.05, 0.1, 0.2, 0.5, 1, 2\}$ (or the typical value of the task, about 1 on Sudoku and 0.15 to 0.25 on direction-labeled mazes).

The default recipe beats plain on all twelve EqR and EBR checkpoints, staying within 1.5 points of the searched configuration on ten of them and outperforming it on two (Table~\ref{tab:defaults-run}). At the first stage on mazes, however, it trails the searched configuration by 3.4 points on EqR and 6.7 points on EBR. We evaluate it directly on one training seed per stage. Only $\gamma$ is swept over $\{0.05, 0.1, 0.2, 0.5, 1, 2\}$ using the validation puzzles and objective of the original search. All other hyperparameters are fixed to $u = 0.15$ and $M = 24$, with the push active from 5\% of plain's attempt length until the end of the attempt and no rest loops. Attempt length is the loop cap for EqR and EBR and the median halting step of plain on validation puzzles for FPRM. The best $\gamma$ is then evaluated with the inference seeds and GPU type of the original test, pairing it attempt by attempt with plain and with the searched configuration. On FPRM mazes at step 3,255, the default underperforms plain at every $\gamma$ on validation, with at best 49.3\% versus 52.8\% for plain and 65.1\% for the searched configuration, and it falls 5.0 points below plain on test mazes. At that checkpoint, $u = 0.15$ sets $T$ to 10.0, five times the searched value of 1.9, so the push acts on roughly 10\% to 43\% of positions in its window instead of 1.3\%. Solved mazes are consequently pushed off their solutions before halting, and from $\gamma = 0.1$ onward most attempts hit the step cap without halting. Because FPRM maze searches select a median $u$ of 0.04 (Table~\ref{tab:defaults}), $u = 0.15$ is too high a default for that model. At the later FPRM maze checkpoints (steps 6,510 and 9,765), the default lands within 0.5 points of the searched configuration. On the released FPRM Sudoku checkpoint, it beats the searched configuration by 0.4 points. At the two earlier FPRM Sudoku checkpoints (steps 6,510 and 19,530), it beats plain by 12.5 and 17.1 points while trailing the searched configurations by 5.1 and 6.2 points. Those searched configurations use $u = 0.094$ and $0.022$, below the default 0.15.

On FPRM, a second threshold rule beats plain on five of the six checkpoints and ties it at maze step 9,765 (Table~\ref{tab:defaults-fprm}). We read this rule off the searched configurations at maze step 3,255 after $u = 0.15$ failed there. Those configurations place $T$ at the 1.3rd to 2.5th percentile of the margins of all right positions, which pools the right positions of unsolved boards with every position of solved boards. The rule fixes $T$ at the 2nd percentile of these margins in plain's attempts on the validation puzzles, so each checkpoint receives its own $u$, from 0.022 to 0.103 on mazes and from 0.048 to 0.077 on Sudoku. Everything else follows the default recipe. On Sudoku, every method is read at step 6,000 instead of at the halt to shorten the tests, which changes plain, the searched configuration and the first default by at most 0.11 points. At maze step 3,255 the rule gains 6.0 points over plain, where the first default lost 5.0, but it still trails the searched configuration by 7.2 points. Against the first default it is within 1.4 points at four checkpoints and 3.5 points lower at Sudoku step 6,510, where the searched configuration uses a larger $u$ of 0.094.

A single step at the selected $\gamma$ flips every pushed position on Sudoku, but only 2\% to 61\% on all but one checkpoint of EqR on direction-labeled mazes. Likewise, the ratio of the selected $\gamma$ to the wrong-position margin divided by $K$ (the margin drop per unit $\gamma$ for a fully held token) is roughly 6 on Sudoku versus 0.3 to 0.8 on direction-labeled mazes. Part of this gap reflects how much of a step persists across updates. By the next read, EqR on Sudoku at step 20,000 retains 29\% of a small step's margin shift, whereas EqR on direction-labeled mazes at step 10,000 retains 52\%. A push applied at every read therefore requires $\gamma^\ast = \delta(1-f)/(f K)$ to overcome a margin $\delta$, where $f$ is the retained fraction. This formula yields 0.165 for the maze model (whose selected $\gamma$ is 0.150), but only 0.16 for EqR on Sudoku (whose selected $\gamma$ is 0.99). Persistence therefore explains the strength selected on mazes but not the larger strength selected on Sudoku.

\begin{table}[H]
\centering
\caption{Selected push hyperparameters in shared units, showing median and range across checkpoints.}
\label{tab:defaults}
\small
\setlength{\tabcolsep}{3pt}
\resizebox{\columnwidth}{!}{%
\begin{tabular}{@{}lcccc@{}}
\toprule
Model, task & $\gamma$ & $u$ & $M$ & Start \\
\midrule
EqR, Sudoku & 1.14 [0.95, 1.39] & 0.26 [0.13, 0.46] & 16 [12, 22] & 0.28 \\
EBR, Sudoku & 0.48 [0.30, 1.00] & 0.15 [0.05, 0.25] & 11 [6, 21] & 0.14 \\
FPRM, Sudoku, released & 0.10 & 0.68 & 6,938 & 0.01 \\
EqR, direction labels & 0.14 [0.07, 0.38] & 0.09 [0.02, 0.37] & 20 [11, 40] & 0.20 \\
EBR, direction labels & 0.29 [0.13, 0.48] & 0.09 [0.01, 0.51] & 14 [3, 23] & 0.25 \\
FPRM, direction labels & 1.06 [0.39, 1.78] & 0.04 [0.02, 0.32] & 78 [62, 511] & 0.004 \\
EqR, route labels, released & 1.91 & 0.37 & 21 & 0.52 \\
\bottomrule
\end{tabular}}
\end{table}

\begin{table}[H]
\centering
\caption{Direct evaluation of the default recipe on one training seed per stage: seed 2077 for EqR and EBR on Sudoku and for EBR and FPRM on mazes, seed 0 for EqR on mazes, and the released run for FPRM on Sudoku. Only $\gamma$ is swept, with $u = 0.15$, $M = 24$, start at 5\% of plain's attempt length, and pushing through the end of the attempt. Exact test accuracy (\%) over five inference seeds, read as in Table~\ref{tab:main}. Searched: the configuration chosen by the 60-trial search, tested on the same seeds. Differences are in points with paired 95\% bootstrap intervals over puzzles.}
\label{tab:defaults-run}
\small
\setlength{\tabcolsep}{3pt}
\resizebox{\columnwidth}{!}{%
\begin{tabular}{@{}llcccccc@{}}
\toprule
Model, task & Step & $\gamma$ & Plain & Default & Searched & Default $-$ plain & Default $-$ searched \\
\midrule
EqR, Sudoku & 15k & 1.0 & 68.59 & 86.04 & 87.52 & $+17.45\ [+16.81, +18.09]$ & $-1.48\ [-1.81, -1.15]$ \\
 & 20k & 1.0 & 74.86 & 88.65 & 88.84 & $+13.79\ [+13.21, +14.39]$ & $-0.19\ [-0.50, +0.12]$ \\
 & 50k & 1.0 & 90.47 & 94.59 & 94.00 & $+4.12\ [+3.76, +4.48]$ & $+0.59\ [+0.38, +0.80]$ \\
EBR, Sudoku & 10k & 0.5 & 47.19 & 71.61 & 70.64 & $+24.42\ [+23.70, +25.15]$ & $+0.97\ [+0.49, +1.43]$ \\
 & 15k & 0.2 & 89.53 & 93.58 & 94.81 & $+4.05\ [+3.74, +4.37]$ & $-1.23\ [-1.49, -0.97]$ \\
 & 20k & 0.2 & 96.66 & 97.98 & 98.27 & $+1.32\ [+1.13, +1.52]$ & $-0.29\ [-0.42, -0.15]$ \\
EqR, direction labels & 10k & 0.1 & 31.84 & 69.38 & 72.82 & $+37.54\ [+34.74, +40.28]$ & $-3.44\ [-5.14, -1.78]$ \\
 & 15k & 0.1 & 86.84 & 89.42 & 90.82 & $+2.58\ [+1.20, +3.96]$ & $-1.40\ [-2.30, -0.54]$ \\
 & 20k & 0.1 & 95.38 & 96.54 & 96.30 & $+1.16\ [+0.34, +2.02]$ & $+0.24\ [-0.46, +0.94]$ \\
EBR, direction labels & 5k & 0.2 & 68.40 & 78.00 & 84.74 & $+9.60\ [+8.06, +11.14]$ & $-6.74\ [-8.00, -5.52]$ \\
 & 7.5k & 0.2 & 96.34 & 98.56 & 98.38 & $+2.22\ [+1.54, +2.96]$ & $+0.18\ [-0.22, +0.58]$ \\
 & 10k & 0.1 & 97.10 & 97.60 & 97.40 & $+0.50\ [+0.02, +0.98]$ & $+0.20\ [-0.26, +0.64]$ \\
FPRM, direction labels & 3,255 & 0.05 & 51.30 & 46.34 & 64.52 & $-4.96\ [-7.24, -2.64]$ & $-18.18\ [-20.50, -15.90]$ \\
 & 6,510 & 0.2 & 89.44 & 95.72 & 95.34 & $+6.28\ [+4.90, +7.72]$ & $+0.38\ [-0.22, +0.98]$ \\
 & 9,765 & 0.05 & 96.40 & 96.50 & 97.00 & $+0.10\ [-0.28, +0.46]$ & $-0.50\ [-1.04, -0.02]$ \\
FPRM, Sudoku & 6,510 & 0.5 & 24.21 & 36.73 & 41.81 & $+12.51\ [+11.99, +13.05]$ & $-5.08\ [-5.53, -4.62]$ \\
 & 19,530 & 0.2 & 71.66 & 88.74 & 94.98 & $+17.09\ [+16.42, +17.77]$ & $-6.24\ [-6.63, -5.87]$ \\
 & 78,120 & 0.2 & 91.72 & 99.56 & 99.15 & $+7.84\ [+7.36, +8.33]$ & $+0.41\ [+0.29, +0.54]$ \\
\bottomrule
\end{tabular}}
\end{table}

\begin{table}[H]
\centering
\caption{The second threshold rule on FPRM, one training seed per stage (seed 2077 on mazes, the released run on Sudoku). Rule: $T$ at the 2nd percentile of the margins of all right positions, which sets $u$ per checkpoint, and $\gamma$ swept as in Table~\ref{tab:defaults-run}. First default: $u = 0.15$ (Table~\ref{tab:defaults-run}). Exact test accuracy (\%) over five inference seeds, at halting with a cap of 1,600 steps on mazes and at step 6,000 on Sudoku for every method. Differences in points with paired 95\% bootstrap intervals over puzzles.}
\label{tab:defaults-fprm}
\small
\setlength{\tabcolsep}{3pt}
\resizebox{\columnwidth}{!}{%
\begin{tabular}{@{}llccccccc@{}}
\toprule
Task & Step & $u$ & $\gamma$ & Plain & First default & Rule & Searched & Rule $-$ plain \\
\midrule
Mazes & 3,255 & 0.022 & 0.5 & 51.30 & 46.34 & 57.28 & 64.52 & $+5.98\ [+4.30, +7.72]$ \\
 & 6,510 & 0.061 & 0.5 & 89.44 & 95.72 & 96.18 & 95.34 & $+6.74\ [+5.30, +8.24]$ \\
 & 9,765 & 0.103 & 0.05 & 96.40 & 96.50 & 96.28 & 97.00 & $-0.12\ [-0.58, +0.30]$ \\
Sudoku & 6,510 & 0.048 & 1.0 & 24.21 & 36.73 & 33.26 & 41.79 & $+9.05\ [+8.61, +9.50]$ \\
 & 19,530 & 0.077 & 0.5 & 71.66 & 88.74 & 90.06 & 94.98 & $+18.40\ [+17.70, +19.15]$ \\
 & 78,120 & 0.053 & 0.5 & 91.61 & 99.51 & 99.43 & 99.15 & $+7.82\ [+7.34, +8.30]$ \\
\bottomrule
\end{tabular}}
\end{table}

\section{Route labels: the representation matters}
\label{app:route}
The released EqR maze checkpoint is trained with route labels, where every open cell carries one of two tokens: on the route or off it. By contrast, our EqR, EBR, and FPRM maze models are trained on the same mazes with direction labels, where each open cell carries the direction of its next step toward the goal. On route labels, the push performs no better than matched-norm noise (Table~\ref{tab:route}): it gains 1.64 points $[1.06, 2.28]$ over plain, but $-0.20$ points $[-0.80, 0.40]$ relative to noise, solving 88.5\% of plain's unsolved attempts versus 88.1\% for noise. On direction labels, EqR gains 10.1 points over plain and 8.2 points over noise (Table~\ref{tab:main}). Knights-and-knaves puzzles, where every slot likewise holds one of two words, similarly show no gain over noise (Appendix~\ref{app:limits}). With only two tokens, pushing a position away from its shown token can only send it toward the other token, leaving no alternative direction to explore. We therefore conjecture that the push requires more than two tokens per position. Because the released checkpoint is also trained substantially longer than ours (135,000 steps), this comparison does not separate label representation from training duration.

\begin{table}[H]
\centering
\caption{The released EqR checkpoint on Maze-Unique with route labels (1,000 test mazes, five inference seeds). Accuracy (\%) at halting, Lyapunov exponents of plain attempts while unsolved and after their first solve, and the share (\%) of plain's unsolved attempts solved by each method, as in Tables~\ref{tab:main} and~\ref{tab:dyn}.}
\label{tab:route}
\small
\setlength{\tabcolsep}{4pt}
\begin{tabular}{@{}lcccc@{}}
\toprule
 & Plain & Push & Noise & RoFB \\
\midrule
Accuracy & 91.52 & 93.16 & \textbf{93.36} & 91.78 \\
Escaped & 82.5 & \textbf{88.5} & 88.1 & 83.1 \\
\midrule
Exponent & \multicolumn{4}{l}{unsolved $+0.060$, after solve $-0.055$} \\
\bottomrule
\end{tabular}
\end{table}

\section{Limitations in numbers}
\label{app:limits}
Table~\ref{tab:limits} lists the settings where the push provides little benefit.

\begin{table}[H]
\centering
\caption{Settings where the push provides little benefit. FPRM Maze-Hard: authors' 1,000 test mazes, five inference seeds, exact match or any shortest route at halting, capped at 1,600 solver steps. EBR Maze-Hard: training seed 2077 at step 50,000 on 4,500 held-out validation mazes (a held-out validation result rather than a test result), five inference seeds, exact match at loop 16. Knights and knaves: 12 people, 10,000 test puzzles, step 30,000 without a halting head read via a margin stopping rule, and its halting fine-tune at step 10,000 read via the halting head, capped at 64 loops.}
\label{tab:limits}
\small
\resizebox{\columnwidth}{!}{%
\begin{tabular}{@{}llcPcP@{}}
\toprule
Model, task & Checkpoint & Plain & Push & Noise & Push $-$ plain \\
\midrule
FPRM, Maze-Hard & 6,510 & 70.20 & 73.40 & 69.98 & $+3.20\ [+1.46, +4.98]$ \\
FPRM, Maze-Hard & 13,020 & 81.72 & 82.06 & 82.18 & $+0.34\ [-1.14, +1.76]$ \\
FPRM, Maze-Hard & 78,120 & 86.80 & 86.26 & 86.82 & $-0.54\ [-1.46, +0.36]$ \\
FPRM, Maze-Hard & pooled & 79.57 & 80.57 & 79.66 & $+1.00\ [+0.16, +1.84]$ \\
FPRM, Maze-Hard, any route & pooled & 85.56 & 87.13 & 85.73 & $+1.57\ [+0.83, +2.33]$ \\
EBR, Maze-Hard, validation & 2077, 50k & 83.71 & 83.84 & 83.68 & $+0.13\ [-0.00, +0.27]$ \\
Knights and knaves & 30k & 94.18 & 93.83 & 94.05 & $-0.35\ [-0.61, -0.09]$ \\
Knights and knaves & halting 10k & 97.06 & 96.79 & 96.80 & $-0.27\ [-0.55, +0.01]$ \\
\bottomrule
\end{tabular}}
\end{table}

\section{Logic grids and the vanilla looped transformer}
\label{app:logic-grid}

\subsection{Task}
A logic-grid puzzle describes $N$ houses in a row and $A$ attributes, such as color, nationality, and pet. Each attribute takes $N$ distinct values, and each value belongs to exactly one house. The solution is the $N \times A$ table assigning every attribute value to its house, containing $N \cdot A$ entries. Clues are English sentences constructed from the seven templates in Table~\ref{tab:lg-clues}. Within a template, $X$ and $Y$ are phrases identifying a single value of an attribute (such as ``the person who keeps the dog'' or ``the swede''), and $H$ is an ordinal (such as ``third'').

\begin{table}[t]
\centering
\small
\caption{Clue templates for the logic-grid puzzles and the sampling weights assigned to each type.}
\label{tab:lg-clues}
\begin{tabular}{@{}lll@{}}
\toprule
Type & Template & Weight \\
\midrule
same & $X$ lives in the same house as $Y$ . & 0.5 \\
diff & $X$ does not live in the same house as $Y$ . & 1 \\
pos & $X$ lives in the $H$ house . & 0 \\
notpos & $X$ does not live in the $H$ house . & 1 \\
left & $X$ lives directly left of $Y$ . & 2 \\
before & $X$ lives somewhere left of $Y$ . & 2 \\
next & $X$ lives next to $Y$ . & 2 \\
\bottomrule
\end{tabular}
\end{table}

Each puzzle is generated from a random target solution. Clues consistent with that solution are sampled at random according to the type weights in Table~\ref{tab:lg-clues} until the target table is the sole assignment satisfying all clues. The clues are then iterated in random order, and any clue whose removal preserves uniqueness is discarded. Every clue in the final puzzle is therefore necessary. The remaining clues are shuffled and concatenated into a single text. Uniqueness is verified with an exact solver. Up to $6 \times 6$, it is a depth-first search with constraint propagation. At $7 \times 7$, it is a SAT solver, which yields identical decisions and therefore produces identical puzzles from a given seed. Puzzle difficulty is measured by the number of search nodes visited by the depth-first solver to prove uniqueness. Training, validation, and test sets are generated from disjoint seeds. Table~\ref{tab:lg-data} summarizes the datasets.

\begin{table}[t]
\centering
\small
\caption{Logic-grid datasets. Train, Valid., and Test give puzzle counts. Words is the mean clue word count, Length is the sequence length $L$, and Nodes is the median search-node count of the depth-first solver, all measured on the training splits.}
\label{tab:lg-data}
\resizebox{\columnwidth}{!}{%
\begin{tabular}{@{}lrrrrrr@{}}
\toprule
Size & Train & Valid. & Test & Words & Length & Nodes \\
\midrule
$4 \times 4$ & 198,000 & 10,000 & 10,000 & 149 & 288 & 3 \\
$5 \times 5$ & 198,000 & 10,000 & 10,000 & 230 & 395 & 6 \\
$6 \times 6$ & 196,900 & 10,000 & 10,000 & 359 & 573 & 15 \\
$7 \times 7$ & 200,000 & 10,000 & 10,000 & 509 & 743 & 48 \\
\bottomrule
\end{tabular}}
\end{table}

\subsection{Input}
The input is a sequence of word tokens beginning with $N \cdot A$ answer slots, one per house-attribute pair, each initialized to the token \texttt{<empty>}. A separator token \texttt{<sep>} follows, succeeded by the words of the clues (treating periods as separate tokens). Padding tokens \texttt{<pad>} extend the sequence to the maximum length $L$ in the dataset. The vocabulary contains the template words, attribute values, ordinals, and three special tokens. Each answer slot's label is the index of its true value among the $N \cdot A$ value words. Using learned token and position embeddings, the input is embedded as
\[ x = E_{\mathrm{tok}}[w_1, \dots, w_L] + E_{\mathrm{pos}}[1, \dots, L], \quad x \in \R^{L \times d}. \]

\subsection{Model}
The model is a looped transformer maintaining a single latent state $s_t \in \R^{L \times d}$ with one vector per sequence position. Each attempt begins from a random initial state, and every loop applies a stack of $K$ transformer layers to the sum of the current state and the input embedding:
\begin{gather*} s_0 \sim \mathcal N(0, I), \\ s_{t+1} = \Phi_\theta(s_t; x) = B_2 \circ B_1 (s_t + x). \end{gather*}
Each layer is a post-norm transformer block:
\begin{gather*} v' = \mathrm{Norm}\big(v + \mathrm{Attn}(v)\big), \\ B(v) = \mathrm{Norm}\big(v' + W_2\, \mathrm{GELU}(W_1 v')\big), \\ \mathrm{Norm}(v) = \frac{v}{\sqrt{\operatorname{mean}(v^2) + \epsilon}}. \end{gather*}
Normalization operates independently on each position without a learned gain, and linear layers omit biases. Attention is bidirectional multi-head self-attention, allowing every token to attend to all non-padding tokens. The read-out head linearly projects each answer slot's state onto the $N \cdot A$ value words:
\begin{gather*} \ell_t[j] = W_{\mathrm{out}}\, s_t[j], \quad \hat y_t[j] = \arg\max \ell_t[j], \\ j = 1, \dots, N \cdot A. \end{gather*}
The board is decoded after every loop, allowing any slot to revise its token at any loop. Following the halting fine-tune described below, a halting head reads the separator state, $q_t = w_q^\top s_t[\mathrm{sep}] + w_0$. Unlike HRM \citep{wang2025hrm}, TRM \citep{jolicoeur2025trm}, and EqR \citep{huang2026eqr}, the model uses a single latent state rather than a $(z_H, z_L)$ pair. Like EqR, and unlike HRM and TRM, it samples a fresh random initial state for every attempt. The same $K = 2$ layers are applied at every loop, with no additional layers. We scale model width with puzzle size while keeping the attention-head dimension fixed at 32 (Table~\ref{tab:lg-model}).

\begin{table*}[t]
\centering
\small
\caption{Model and training settings across puzzle sizes. The MLP width is $4d$. ``Weights of $\Phi_\theta$'' counts the two recurrent layers, and ``All weights'' adds the embeddings, read-out head, and halting head. Learning rate, warm-up, and step counts pertain to the first training stage.}
\label{tab:lg-model}
\begin{tabular}{@{}lrrrrrrrr@{}}
\toprule
Size & Width $d$ & Heads & MLP width & Weights of $\Phi_\theta$ & All weights & Learning rate & Warm-up & Steps \\
\midrule
$4 \times 4$ & 128 & 4 & 512 & 393,216 & -- & -- & -- & 50,000 \\
$5 \times 5$ & 256 & 8 & 1,024 & 1,572,864 & 1,694,209 & $10^{-3}$ & 1,000 & 100,000 \\
$6 \times 6$ & 512 & 16 & 2,048 & 6,291,456 & 6,637,569 & $5 \cdot 10^{-4}$ & 2,000 & 200,000 \\
$7 \times 7$ & 1,024 & 32 & 4,096 & 25,165,824 & -- & $2.5 \cdot 10^{-4}$ & 2,000 & 200,000 \\
\bottomrule
\end{tabular}
\end{table*}

\begin{table*}[t]
\centering
\small
\caption{Checkpoints of the logic-grid size ladder. ``Chosen as'' indicates the accuracy levels (\%) for which the checkpoint is the first to solve at least that share of validation boards at loop 64, or the best overall checkpoint. ``Valid.'' is that loop-64 share (1,000 validation puzzles, one start). Test accuracy (\%) is evaluated on the loop-256 board across 10,000 test puzzles and five inference seeds, and push $-$ plain is reported in points with 95\% bootstrap intervals over puzzles.}
\label{tab:lg-ladder}
\begin{tabular}{@{}lrlrcPcP@{}}
\toprule
Size & Step & Chosen as & Valid. & Plain & Push & Noise & Push $-$ plain \\
\midrule
$4 \times 4$ & 70,000 & 40, 50, 60, 70 & 77.2 & 77.69 & \textbf{80.94} & 78.38 & $+3.25\ [+2.82, +3.68]$ \\
 & 75,000 & 85 & 87.2 & 87.77 & \textbf{90.47} & 90.16 & $+2.70\ [+2.32, +3.08]$ \\
 & 105,000 & best & 95.0 & 94.46 & \textbf{94.98} & 94.95 & $+0.52\ [+0.33, +0.71]$ \\
\midrule
$5 \times 5$ & 32,500 & 40 & 49.8 & 48.54 & \textbf{55.95} & 49.50 & $+7.41\ [+6.90, +7.93]$ \\
 & 35,000 & 50 & 57.8 & 57.81 & \textbf{69.72} & 59.51 & $+11.91\ [+11.32, +12.51]$ \\
 & 37,500 & 60 & 68.1 & 67.11 & \textbf{77.30} & 68.67 & $+10.19\ [+9.63, +10.75]$ \\
 & 42,500 & 70 & 78.0 & 75.98 & \textbf{85.33} & 76.81 & $+9.35\ [+8.83, +9.86]$ \\
 & 57,500 & 85 & 85.6 & 85.32 & \textbf{91.55} & 86.59 & $+6.23\ [+5.79, +6.67]$ \\
 & 137,500 & best & 96.2 & 95.42 & \textbf{96.34} & 95.57 & $+0.92\ [+0.76, +1.08]$ \\
\midrule
$6 \times 6$ & 27,500 & 40, 50 & 50.7 & 52.56 & \textbf{56.82} & 52.74 & $+4.26\ [+3.88, +4.65]$ \\
 & 32,500 & 60 & 65.3 & 69.36 & \textbf{75.89} & 69.97 & $+6.53\ [+6.09, +6.97]$ \\
 & 37,500 & 70 & 72.0 & 74.72 & \textbf{79.21} & 75.49 & $+4.49\ [+4.10, +4.88]$ \\
 & 57,500 & 85 & 85.5 & 89.22 & \textbf{90.90} & 89.83 & $+1.69\ [+1.35, +2.03]$ \\
 & 142,500 & best & 95.6 & 97.06 & \textbf{98.12} & 97.12 & $+1.06\ [+0.89, +1.24]$ \\
\midrule
$7 \times 7$ & 35,000 & 40 & 41.8 & 45.01 & \textbf{51.37} & 45.29 & $+6.36\ [+5.90, +6.84]$ \\
 & 40,000 & 50 & 58.0 & 61.21 & \textbf{70.92} & 61.68 & $+9.71\ [+9.19, +10.24]$ \\
 & 45,000 & 60 & 62.4 & 63.17 & \textbf{68.47} & 63.28 & $+5.30\ [+4.91, +5.69]$ \\
 & 55,000 & 70 & 72.1 & 76.00 & \textbf{83.84} & 76.41 & $+7.84\ [+7.37, +8.31]$ \\
 & 70,000 & 85 & 85.1 & 87.88 & \textbf{92.30} & 88.10 & $+4.42\ [+4.08, +4.77]$ \\
 & 120,000 & best & 92.8 & 94.98 & \textbf{95.69} & 94.99 & $+0.71\ [+0.54, +0.88]$ \\
\bottomrule
\end{tabular}
\end{table*}

\subsection{Training}
Training proceeds in two stages. In the first stage, each step takes a batch of 256 training puzzles, samples a fresh random initial state for each puzzle, and runs 16 loops. The loss is the cross-entropy of the read-out across all answer slots, averaged over the 16 loops. The latent state is detached from the computation graph every 4 loops so that gradients propagate through at most 4 loops. We optimize with AdamW using $\beta = (0.9, 0.95)$ and weight decay 0.1, clip gradient norms at 1, and apply linear warm-up followed by cosine decay to one-tenth of the peak learning rate. Matrix multiplications use bfloat16 during training and float32 during evaluation.

The second stage jointly trains the halting head and the model, starting from the final checkpoint of the first stage. It carries each puzzle's latent state across steps, following the adaptive computation time scheme of HRM and TRM \citep{graves2016adaptive}. Each step runs a segment of 4 loops per puzzle and backpropagates through that segment only. The loss sums the cross-entropy over every loop of the segment plus half the binary cross-entropy between $q$ at the end of the segment and the indicator of whether the board is exact there. A puzzle halts after a segment if $q > 0$ and it has reached its minimum number of segments, or once it completes 16 segments. The minimum is one segment for nine-tenths of puzzles and is drawn uniformly from 2 to 16 for the remainder. Halted puzzles are replaced by new training puzzles with fresh random initial states. The halting head is initialized with zero weights and a bias of $-5$. This stage runs for 20,000 steps in float32 with a peak learning rate of $10^{-4}$ and 500 warm-up steps.

\subsection{Inference}
An attempt executes up to 64 loops from its own random initial state. Its output is the board at the first loop where $q_t \ge q^\ast$, or at loop 64 if $q_t$ stays below $q^\ast$. The cutoff $q^\ast$ is selected from a fixed grid to maximize validation accuracy.

\subsection{Margins of untrained networks}
\label{app:lg-untrained}
An AUROC below 0.5 is typical prior to training. Across the 32 untrained networks in Figure~\ref{fig:teaser}g, the median AUROC at loop 64 is 0.41, and more than three-quarters fall below 0.5. An untrained network shows the right token on only about 2\% to 6\% of slots and at only a few slot positions (5 of 16 for our model), so its AUROC rests on few right reads.

\subsection{Size ladder}
\label{app:lg-ladder}
For each puzzle size, we select the first checkpoints whose loop-64 board solves at least 40\%, 50\%, 60\%, 70\%, and 85\% of the first 1,000 validation puzzles of that size (one start each), along with the highest-scoring checkpoint overall (Table~\ref{tab:lg-ladder}). A single checkpoint may be the first to pass multiple levels. Figure~\ref{fig:main} and Table~\ref{tab:main} report all selected checkpoints. Because the ladder models lack a halting head, every method decodes the board at loop 256. Push hyperparameters are tuned per checkpoint with 60 trials on the first 500 validation puzzles of that size (without pruning; $\gamma \in [0.02, 1.5]$, start loop 1 to 128, memory 1 to 192 reads, active and rest durations of 1 to 128 loops, $u \in [0.02, 0.95]$, and final push loop 16 to 256). Each checkpoint is evaluated on the 10,000 test puzzles of its size across five inference seeds, pairing the push and its matched-norm noise attempt by attempt.

\end{document}